\pdfoutput=1
\documentclass[10pt,twocolumn,letterpaper]{article}

\usepackage[pagenumbers]{cvpr}

\usepackage[utf8]{inputenc}
\usepackage[T1]{fontenc}
\usepackage{nicefrac}
\usepackage{microtype}
\usepackage{siunitx,multirow}
\usepackage{tabularx}

\usepackage{amsmath,amsfonts,bm}

\def\eqref#1{Eq.~\ref{#1}}

\def\1{\bm{1}}

\def\rvf{{\mathbf{f}}}

\def\rvq{{\mathbf{q}}}

\def\rvt{{\mathbf{t}}}

\def\rvv{{\mathbf{v}}}

\def\rvx{{\mathbf{x}}}

\def\rvz{{\mathbf{z}}}

\DeclareMathAlphabet{\mathsfit}{\encodingdefault}{\sfdefault}{m}{sl}
\SetMathAlphabet{\mathsfit}{bold}{\encodingdefault}{\sfdefault}{bx}{n}

\DeclareMathOperator*{\argmax}{arg\,max}
\DeclareMathOperator*{\argmin}{arg\,min}

\usepackage{colortbl}
\usepackage{arydshln}
\usepackage{pgfplots}\pgfplotsset{compat=1.18}\usepgfplotslibrary{groupplots,colormaps}
\definecolor{cnone}{HTML}{6E6E6E}\definecolor{cours}{HTML}{2C6FBB}\definecolor{corac}{HTML}{C62828}
\usetikzlibrary{calc,arrows.meta}
\usepackage{sansmath}
\makeatletter\newcommand{\settabcaptype}{\def\@captype{table}}\makeatother
\usepackage{placeins}
\newcommand{\palerule}{\noalign{\vskip1pt}\hdashline[0.4pt/2pt]\noalign{\vskip1pt}}
\newcommand{\palerulefrom}[1]{\noalign{\vskip1pt}\cdashline{#1}[0.4pt/2pt]\noalign{\vskip1pt}}
\newcommand{\std}[1]{{\scriptsize\color{black!55}$\pm$#1}}
\newcommand{\oraclerow}{\rowcolor{black!8}}
\usepackage[most]{tcolorbox}
\usepackage{xspace}
\newcommand{\ours}{\textsc{Ours}\xspace}

\newif\ifsuppl
\AtBeginDocument{%
  \crefname{appendix}{Suppl.\ Sec.}{Suppl.\ Secs.}\Crefname{appendix}{Suppl.\ Section}{Suppl.\ Sections}%
  \crefname{subappendix}{Suppl.\ Sec.}{Suppl.\ Secs.}\Crefname{subappendix}{Suppl.\ Section}{Suppl.\ Sections}%
  \crefname{subsubappendix}{Suppl.\ Sec.}{Suppl.\ Secs.}\Crefname{subsubappendix}{Suppl.\ Section}{Suppl.\ Sections}}

\newif\ifcomments
\providecolor{darkgreen}{rgb}{0.0,0.45,0.0}
\providecolor{ccorange}{HTML}{E65100}

\suppltrue
\commentsfalse

\ifdefined\buildtogether\suppltrue\fi
\ifdefined\buildpaperonly\supplfalse\fi
\ifdefined\supponly\usepackage{xr}\else
\ifsuppl\else\usepackage{xr}\fi\fi

\definecolor{cvprblue}{rgb}{0.21,0.49,0.74}
\usepackage[pagebackref,breaklinks,colorlinks,allcolors=cvprblue]{hyperref}

\def\confName{CVPR}
\def\confYear{2027}

\title{Judge Before You Train: Selecting Label-Correct Synthetic Data with a VLM}

\author{
    Liav Hen$^{\dagger,1,2}$, 
    Omer Sela$^{\dagger,1,2}$, 
    Avi Ben-Cohen$^1$, 
    Kfir Karmon$^1$, 
    Yochai Zvik$^1$, \\
    Sagie Benaim$^{1,3}$, 
    Inbar Huberman-Spiegelglas$^1$\\
	\\
    $^1$Amazon Prime Video\qquad
    $^2$Tel-Aviv University\qquad
    $^3$Hebrew University of Jerusalem
}

\hypersetup{
pdftitle={Judge Before You Train: Selecting Label-Correct Synthetic Data with a VLM},
pdfkeywords={synthetic data, diffusion models, fine-grained classification, LoRA},
}
\ifdefined\supponly\hypersetup{pdftitle={Supplementary Material: Judge Before You Train: Selecting Label-Correct Synthetic Data with a VLM}}\fi

\begin{document}
\ifdefined\supponly
\appendix
\onecolumn
\begin{center}
{\Large\textbf{\thetitle}\\[0.5em]Supplementary Material}
\end{center}
\vspace{1.0em}
\label{page:suppl-start}

\crefalias{section}{appendix}\crefalias{subsection}{subappendix}\crefalias{subsubsection}{subsubappendix}
\setcounter{table}{0}\renewcommand{\thetable}{S\arabic{table}}
\setcounter{figure}{0}\renewcommand{\thefigure}{S\arabic{figure}}
\setcounter{equation}{0}\renewcommand{\theequation}{S\arabic{equation}}

\section{Measuring label correctness without ground truth} \label{sec:suppl-correct}

Our selection rests on a judge of label correctness, yet synthetic images come with no ground-truth labels, and a classifier reliable enough to provide them is exactly what the few-shot setting lacks. The same circularity applies to evaluating the judge. The score that selects the images cannot also certify them, so neither the committee of~\cref{sec:motivation} nor our proposed judge (\cref{subsec:vlm}) is claimed to recover ground-truth labels for every image. Moreover, human annotation is also challenging, as in fine-grained settings it requires expertise, and judging synthetic images may be even more challenging, since they may exhibit multiple artifacts at the same time.

In this section, we test whether our judge, and alternative judges, assign higher scores to label-correct images, and thus make the selection label-correct. We isolate label correctness from the other components of our method, such as diversity and the selection algorithm.

In~\cref{sec:suppl-cas}, we first establish that the labels of strong classifiers, trained on all real training data, separate images that help training from images that hurt it, independently of diversity. Next, in~\cref{sec:suppl-agree-with-strong}, we benchmark the judges by comparing their scores with the labels of several strong classifiers, and show that our judge agrees with them on label correctness. Then, in~\cref{sec:suppl-swap}, we stress-test these findings by injecting images whose intended label is wrong by construction, and test whether the judges score them lower. Lastly, \cref{sec:suppl-correctness-misc} provides additional statistics of correctness on the generated pools of BOB~\cite{yang2026beyond} and DataDream~\cite{kim2024datadream}.

\subsection{Label correctness via classification accuracy score}
\label{sec:suppl-cas}
\par\noindent\begin{minipage}[t]{0.62\textwidth}
\vspace{0pt}\setlength{\parindent}{1em}
Here, we test the committee as a source of ground-truth labels, to support the conclusion that agreement with the committee indicates label correctness. Following the classification accuracy score of~\citet{ravuri2019classification}, which trains classifiers on synthetic images and tests them on real ones, we use downstream accuracy as a proxy for the label correctness of a set of images, with no selection involved. We draw 50 images per class at random from the images the committee accepts, from those it rejects, or from the whole pool, topping up a class at random where its set has fewer than 50, and train ResNet-50 on these images \emph{alone}: unlike every other result in the paper, these runs use no real images. \Cref{tab:suppl-committee-ds} shows that accepted images train 4.8 points better than random ones and rejected ones 11.2 points worse, with the same order on every dataset, so the committee's labels carry label correctness that matters for training.

\end{minipage}\hfill
\begin{minipage}[t]{0.35\textwidth}
\vspace{0pt}\settabcaptype
	\centering
	\footnotesize
	\setlength{\tabcolsep}{3.5pt}
	\setlength{\tabcolsep}{2.5pt}
	\begin{tabular}{@{}lccccc@{}}
		\toprule
		Synthetic images & Air. & CUB & Cars & Pets & Mean \\
		\midrule
		accepted & \textbf{56.25} & \textbf{69.04} & \textbf{84.91} & \textbf{86.46} & \textbf{74.17} \\
		random & 44.50 & 64.34 & 83.33 & 85.50 & 69.41 \\
		rejected & 36.88 & 56.73 & 68.51 & 70.86 & 58.25 \\
		\bottomrule
	\end{tabular}
	\caption{\textbf{Label correctness via classification accuracy.} Test top-1 (\%), ResNet-50 trained on 50 images per class drawn at random among the pool images that the committee accepts, among those it rejects, or from the whole pool (BOB, 5 shots), mean over three seeds. \textbf{Bold}: best partition.}
	\label{tab:suppl-committee-ds}
\end{minipage}
\par\medskip

\FloatBarrier
\subsection{Agreement of the judges with oracles} \label{sec:suppl-agree-with-strong}

\paragraph{Strong classifiers as oracles.}
We use as strong classifiers the three members of our committee from~\cref{sec:motivation}, an ImageNet-pretrained ResNet-50, MAE ViT-B/16 and CLIP ViT-B/16, each trained on the full training split. In addition, we use Qwen2.5-VL-7B fine-tuned on the training and validation splits, the oracle judge of \cref{subsec:exp-few-shot-results}. Lastly, we use four additional VLMs fine-tuned on 10 shots rather than on the full training split, which we consider stronger peers of our judges. \Cref{tab:suppl-committee-acc} reports the real test accuracy of each strong classifier (left) and of the 5-shot judges (right), as an indication of their discriminative ability.

\begin{table}[!t]
	\centering
	\footnotesize
	\setlength{\tabcolsep}{2.6pt}
	\begin{tabular}{@{}lccccc@{\hspace{12pt}}lccccc@{}}
		\toprule
		Strong classifier & Air. & CUB & Cars & Pets & Mean & Judge, 5 shots & Air. & CUB & Cars & Pets & Mean \\
		\midrule
		\multicolumn{6}{@{}l}{\textit{all real training data}} & \multicolumn{6}{l}{\textit{untrained VLMs}} \\
		ResNet-50 & 86.05 & 78.01 & 91.15 & 93.43 & 87.16 & Qwen2.5-VL-7B (\ours) & 62.80 & 67.17 & 79.85 & 86.97 & 74.20 \\
		MAE ViT-B/16 & 85.60 & 79.05 & 92.58 & 93.81 & 87.76 & Gemma~3 12B & 46.86 & 47.98 & 75.45 & 78.33 & 62.16 \\
		CLIP ViT-B/16 & 79.21 & 81.81 & 91.99 & 94.71 & 86.93 & Ministral~3 8B & 32.97 & 39.99 & 60.64 & 63.64 & 49.31 \\
		Qwen2.5-VL-7B$^\dagger$ & 84.73 & 88.45 & 93.48 & 95.42 & 90.52 & InternVL3-8B & 26.88 & 45.74 & 49.65 & 62.71 & 46.25 \\
		\multicolumn{6}{@{}l}{\textit{10 real shots}} & Idefics3-8B & 16.05 & 15.43 & 53.94 & 45.98 & 32.85 \\
		Gemma~3 12B & 65.89 & 82.81 & 89.98 & 93.81 & 83.12 & CLIP zero-shot & 24.8 & 55.3 & 63.8 & 89.1 & 58.2 \\
		Ministral~3 8B & 70.09 & 81.07 & 87.84 & 90.16 & 82.29 & \multicolumn{6}{l}{\textit{trained on the 5 shots}} \\
		Idefics3-8B & 64.57 & 81.95 & 90.23 & 94.09 & 82.71 & $K$-shot ResNet-50 & 38.2 & 49.2 & 57.3 & 86.2 & 57.7 \\
		InternVL3-8B & 48.00 & 83.03 & 74.65 & 91.25 & 74.23 & & & & & & \\
		\bottomrule
	\end{tabular}
	\caption{\textbf{Strong classifiers and judges.} Test top-1 (\%) on the real test split. $^\dagger$Fine-tuned on the training and validation splits (the oracle judge). Untrained VLMs classify with two label-blind in-context examples, as in \cref{tab:vlm-cls,tab:suppl-morevlms}; as judges they score the intended class with our prompt instead. The $K$-shot ResNet-50 is the \textit{real only} classifier of \cref{tab:main}.}
	\label{tab:suppl-committee-acc}
\end{table}

\paragraph{Judges and agreement tests.}
The judges are the five VLMs used untrained with our prompt (\cref{subsec:vlm}), scored by~\cref{eq:vlmscore}, of which Qwen2.5-VL-7B is ours, and the two other judges of \cref{tab:abl-scorer}, CLIP zero-shot and the $K$-shot ResNet-50. On BOB's 500-image pool of each $K$, we report two measures per class, averaged over the classes and the datasets (\cref{tab:suppl-xagree}).
\begin{itemize}
    \item \textbf{Agreement (AUROC)}. Each oracle labels every image as correct if its top-1 class is the intended one. The AUROC is the probability that the judge scores an image the oracle labels correct above one it labels incorrect (0.5 is chance).
    \item \textbf{Correctness of the top images (P@100)}. The share (\%) of images that the oracle labels correct among the 100 that the judge scores highest, our budget $N$. The VLM judges score by~\cref{eq:vlmscore}; CLIP zero-shot and the $K$-shot ResNet-50 by the probability they assign to the intended class.
\end{itemize}

\Cref{tab:suppl-xagree} shows the agreement tests. For brevity, we combine the three committee members: an image is correct if and only if at least two members predict its intended class, and we measure the AUROC against this consensus label. For the 10-shot VLMs, we compute the AUROC against each VLM and average the results. All numbers are averaged over the four datasets of~\cref{sec:experiments}.

\begin{table}[!htb]
	\centering
	\footnotesize
	\setlength{\tabcolsep}{4pt}
	\begin{tabular}{@{}clcccc@{\hspace{14pt}}cccc@{}}
		\toprule
		& & \multicolumn{4}{c}{AUROC} & \multicolumn{4}{c}{P@100 (\%)} \\
		\cmidrule(lr){3-6} \cmidrule(l){7-10}
		$K$ & Judge & committee & oracle & 10-shot VLMs & mean & committee & oracle & 10-shot VLMs & mean \\
		\midrule
		1 & \textit{random} & \textit{0.500} & \textit{0.500} & \textit{0.500} & \textit{0.500} & \textit{57.4} & \textit{59.1} & \textit{59.9} & \textit{58.8} \\
		& Qwen2.5-VL-7B (\ours) & 0.716 & 0.817 & 0.736 & \textbf{0.756} & 68.5 & 76.1 & 70.7 & \textbf{71.8} \\
		& Gemma~3 12B & 0.670 & 0.690 & 0.697 & 0.686 & 65.9 & 68.2 & 69.7 & 67.9 \\
		& Ministral~3 8B & 0.689 & 0.707 & 0.709 & 0.702 & 66.6 & 69.1 & 70.2 & 68.6 \\
		& InternVL3-8B & 0.674 & 0.694 & 0.674 & 0.681 & 66.4 & 68.6 & 65.0 & 66.7 \\
		& Idefics3-8B & 0.536 & 0.541 & 0.556 & 0.544 & 58.5 & 60.7 & 62.6 & 60.6 \\
		& CLIP zero-shot & 0.731 & 0.724 & 0.722 & 0.726 & 68.5 & 69.0 & 69.3 & 68.9 \\
		\palerule
		& $K$-shot ResNet-50 & 0.697 & 0.645 & 0.651 & 0.664 & 69.8 & 66.6 & 67.2 & 67.9 \\
		\midrule
		2 & \textit{random} & \textit{0.500} & \textit{0.500} & \textit{0.500} & \textit{0.500} & \textit{60.9} & \textit{61.0} & \textit{60.6} & \textit{60.8} \\
		& Qwen2.5-VL-7B (\ours) & 0.715 & 0.807 & 0.723 & \textbf{0.748} & 72.4 & 78.1 & 72.1 & \textbf{74.2} \\
		& Gemma~3 12B & 0.673 & 0.687 & 0.685 & 0.682 & 69.6 & 70.3 & 70.5 & 70.1 \\
		& Ministral~3 8B & 0.691 & 0.703 & 0.700 & 0.698 & 71.0 & 71.4 & 71.5 & 71.3 \\
		& InternVL3-8B & 0.675 & 0.684 & 0.669 & 0.676 & 70.1 & 70.3 & 66.2 & 68.9 \\
		& Idefics3-8B & 0.539 & 0.545 & 0.561 & 0.548 & 62.2 & 62.5 & 63.7 & 62.8 \\
		& CLIP zero-shot & 0.737 & 0.720 & 0.719 & 0.725 & 72.5 & 71.3 & 70.9 & 71.6 \\
		\palerule
		& $K$-shot ResNet-50 & 0.738 & 0.668 & 0.669 & 0.692 & 75.3 & 69.4 & 69.1 & 71.3 \\
		\midrule
		5 & \textit{random} & \textit{0.500} & \textit{0.500} & \textit{0.500} & \textit{0.500} & \textit{71.0} & \textit{69.6} & \textit{67.4} & \textit{69.3} \\
		& Qwen2.5-VL-7B (\ours) & 0.728 & 0.758 & 0.723 & \textbf{0.736} & 80.9 & 81.8 & 77.1 & 79.9 \\
		& Gemma~3 12B & 0.686 & 0.660 & 0.692 & 0.679 & 78.8 & 76.2 & 76.6 & 77.2 \\
		& Ministral~3 8B & 0.712 & 0.678 & 0.707 & 0.699 & 80.0 & 77.1 & 76.9 & 78.0 \\
		& InternVL3-8B & 0.689 & 0.659 & 0.674 & 0.674 & 79.1 & 76.4 & 72.2 & 75.9 \\
		& Idefics3-8B & 0.535 & 0.532 & 0.547 & 0.538 & 71.3 & 70.4 & 69.2 & 70.3 \\
		& CLIP zero-shot & 0.749 & 0.688 & 0.728 & 0.722 & 81.1 & 77.1 & 76.8 & 78.3 \\
		\palerule
		& $K$-shot ResNet-50 & 0.809 & 0.680 & 0.715 & 0.735 & 86.9 & 77.0 & 76.5 & \textbf{80.1} \\
		\midrule
		10 & \textit{random} & \textit{0.500} & \textit{0.500} & \textit{0.500} & \textit{0.500} & \textit{74.6} & \textit{71.0} & \textit{70.9} & \textit{72.2} \\
		& Qwen2.5-VL-7B (\ours) & 0.731 & 0.729 & 0.740 & 0.733 & 83.5 & 81.7 & 80.6 & 81.9 \\
		& Gemma~3 12B & 0.695 & 0.639 & 0.708 & 0.681 & 81.6 & 76.7 & 79.8 & 79.4 \\
		& Ministral~3 8B & 0.714 & 0.654 & 0.719 & 0.696 & 82.7 & 77.8 & 80.4 & 80.3 \\
		& InternVL3-8B & 0.695 & 0.636 & 0.697 & 0.676 & 82.1 & 76.9 & 76.2 & 78.4 \\
		& Idefics3-8B & 0.522 & 0.524 & 0.545 & 0.530 & 74.8 & 71.5 & 72.7 & 73.0 \\
		& CLIP zero-shot & 0.755 & 0.670 & 0.730 & 0.718 & 83.7 & 77.2 & 79.1 & 80.0 \\
		\palerule
		& $K$-shot ResNet-50 & 0.855 & 0.671 & 0.758 & \textbf{0.761} & 91.0 & 78.1 & 81.1 & \textbf{83.4} \\
		\bottomrule
	\end{tabular}
	\caption{\textbf{Agreement of the judges with strong classifiers.} AUROC and P@100 of each judge's score against the labels of strong classifiers on BOB's 500-image pools with $K$ real shots, mean over the classes and the four datasets. Committee: its two-of-three vote. Oracle: Qwen2.5-VL-7B fine-tuned on the training and validation splits. 10-shot VLMs: mean over Gemma~3 12B, Ministral~3 8B, Idefics3-8B and InternVL3-8B (CUB and Pets only), excluding the judge's own family. Mean: over the three references. Ours shares its VLM with the oracle, and CLIP zero-shot and the $K$-shot ResNet-50 share their backbones with the committee. \textbf{Bold}: best mean per metric and $K$.}
	\label{tab:suppl-xagree}
\end{table}

\paragraph{Findings.} 
\Cref{tab:suppl-xagree} shows that for $K\in\{1,2\}$, our judge has the best mean AUROC and P@100 among the judges. For $K=5$, it is on par with the $K$-shot ResNet-50, and for $K=10$ the latter exceeds it in both. However, the $K$-shot ResNet-50 is a weak judge in downstream accuracy (\cref{tab:abl-scorer,tab:suppl-scorer2and10}). Overall, the judges, and ours in particular, detect label-correct images well above random selection. CLIP zero-shot also performs well as a judge downstream (\cref{tab:abl-scorer,tab:suppl-scorer2and10}), making it a cheap proxy for our method.

\paragraph{Judges fine-tuned on the $K$ shots.} A VLM fine-tuned on the $K$ shots could also serve as the judge. We do not use one. The oracle judge, fine-tuned on all real training data, is the strongest fine-tuned judge available, and improves downstream accuracy by only 0.8 points over ours (78.87 against 78.05 with 5 shots, \cref{tab:main}), whereas a fine-tuned judge requires a training run per dataset and shot count.

\FloatBarrier
\subsection{Detecting images of another class} \label{sec:suppl-swap}

The oracles of \cref{sec:suppl-agree-with-strong} are imperfect, so agreement with them bounds how well a judge can appear to detect label errors. In this test, we therefore deliberately inject images of another class $y'$ into the pool of each class $y$, so that their label is known to be wrong, and test how well a subset of the judges separates them. We refer to these images as \emph{intruders} to class $y$, and run the test twice: once with \emph{easy intruders}, images of random other classes, and once with \emph{hard intruders}, images of the class whose real shots are nearest to those of $y$ in DINOv2 features. The committee's two-of-three vote verifies that each intruder shows $y'$, which makes accidentally injecting a correct image of $y$ highly unlikely. We use BOB's pools with $K=5$ real shots, and add 20 intruders to the 500 pool images of each class. \Cref{tab:suppl-swap} gives the AUROC, the probability that a judge scores a pool image of $y$ above an intruder. These results support the earlier finding that the judges, and on average ours in particular, tell label-correct synthetic images apart from label-incorrect ones, here where the label errors are known to exist.

\begin{table}[!htb]
	\centering
	\footnotesize
	\setlength{\tabcolsep}{4pt}
	\begin{tabular}{@{}lccccc@{\hspace{10pt}}ccccc@{}}
		\toprule
		& \multicolumn{5}{c}{hard intruders} & \multicolumn{5}{c}{easy intruders} \\
		\cmidrule(lr){2-6} \cmidrule(l){7-11}
		Judge & Air. & CUB & Cars & Pets & Mean & Air. & CUB & Cars & Pets & Mean \\
		\midrule
		$K$-shot ResNet-50 & \textbf{76.6} & \textbf{79.9} & 86.3 & 94.5 & 84.3 & 91.5 & 96.7 & 96.4 & \textbf{99.6} & 96.0 \\
		CLIP zero-shot & 72.7 & 75.3 & 90.0 & \textbf{95.2} & 83.3 & 92.9 & \textbf{98.3} & \textbf{99.6} & \textbf{99.6} & 97.6 \\
		\palerule
		Qwen2.5-VL-7B (\ours) & 74.0 & 79.6 & \textbf{92.0} & 92.4 & \textbf{84.5} & \textbf{95.0} & 97.9 & 99.4 & 99.5 & \textbf{97.9} \\
		\bottomrule
	\end{tabular}
	\caption{\textbf{Detecting images of another class.} Within-class AUROC (\%) between the scores of the 500 pool images of a class $y$ and of 20 images generated for another class $y'$ and accepted by the committee as $y'$, given as images of $y$; BOB's pools with 5 real shots, mean over the classes (50 is chance). Hard: $y'$ is the class with the nearest real shots; easy: $y'$ is random.}
	\label{tab:suppl-swap}
\end{table}

\FloatBarrier
\subsection{Miscellaneous}
\label{sec:suppl-correctness-misc}
\paragraph{How label-correct are the pools?} The committee accepts 71.2\% of BOB's 5-shot pool and 79.0\% of DataDream's, and 74.6\% and 81.0\% with 10 shots (\cref{tab:suppl-poollabels}). Most rejected images are confusions, on which two of the three classifiers agree on the same other class (17.9\% of BOB's and 12.9\% of DataDream's 5-shot pools), rather than images on which they disagree (10.9\% and 8.2\%). Label errors are thus frequent for both generators, especially on Aircraft and CUB, as \cref{fig:pool-labels} shows for BOB. More shots reduce them, but do not remove them.

\begin{table}[!htb]
	\centering
	\footnotesize
	\setlength{\tabcolsep}{2.6pt}
	\begin{tabular}{@{}cl ccc@{\hspace{6pt}}ccc@{\hspace{6pt}}ccc@{\hspace{6pt}}ccc@{\hspace{6pt}}ccc@{}}
		\toprule
		& & \multicolumn{3}{c}{Aircraft} & \multicolumn{3}{c}{CUB} & \multicolumn{3}{c}{Cars} & \multicolumn{3}{c}{Pets} & \multicolumn{3}{c}{Mean} \\
		\cmidrule(lr){3-5} \cmidrule(lr){6-8} \cmidrule(lr){9-11} \cmidrule(lr){12-14} \cmidrule(l){15-17}
		$K$ & Pool & cor. & conf. & none & cor. & conf. & none & cor. & conf. & none & cor. & conf. & none & cor. & conf. & none \\
		\midrule
		5 & BOB & 53.2 & 29.1 & 17.7 & 63.7 & 18.9 & 17.4 & 82.5 & 10.8 & 6.7 & 85.2 & 12.8 & 2.0 & 71.2 & 17.9 & 10.9 \\
		  & DataDream & 56.4 & 25.4 & 18.2 & 77.4 & 13.0 & 9.6 & 87.4 & 8.8 & 3.8 & 94.7 & 4.3 & 1.0 & 79.0 & 12.9 & 8.2 \\
		\midrule
		10 & BOB & 59.4 & 25.8 & 14.8 & 67.3 & 17.1 & 15.6 & 86.2 & 8.5 & 5.3 & 85.4 & 12.6 & 2.0 & 74.6 & 16.0 & 9.4 \\
		   & DataDream & 61.9 & 23.8 & 14.3 & 81.9 & 11.1 & 7.0 & 89.0 & 7.4 & 3.6 & 91.1 & 7.4 & 1.5 & 81.0 & 12.4 & 6.6 \\
		\bottomrule
	\end{tabular}
	\caption{\textbf{Committee labels of the pools (\%).} BOB's and DataDream's 500-image pools per class, Stable Diffusion v1.5. Cor.: at least two of the committee's three classifiers predict the intended class (accepted); conf.: at least two agree on the same other class; none: no two agree. The BOB rows are those of \cref{fig:pool-labels}.}
	\label{tab:suppl-poollabels}
\end{table}

\paragraph{Our judge on DataDream's pools.} \label{sec:suppl-ddagree}

\Cref{tab:suppl-ddagree} repeats the AUROC of our judge against the committee on DataDream's pools, which the committee accepts more often than BOB's (\cref{tab:suppl-poollabels}). The AUROC is 0.026 lower with 5 shots and 0.019 lower with 10, and the datasets keep their order, Aircraft the hardest and Pets the easiest. A pool with fewer label errors leaves fewer images to rank below the rest, and our selection still improves DataDream by 1.1--2.0 points on the mean with 5 shots (\cref{tab:main}). This measurement involves no training.

\begin{table}[!htb]
	\centering
	\footnotesize
	\setlength{\tabcolsep}{4pt}
	\begin{tabular}{@{}clccccc@{}}
		\toprule
		$K$ & Pool & Aircraft & CUB & Cars & Pets & Mean \\
		\midrule
		5 & BOB & \textbf{0.605} & \textbf{0.701} & \textbf{0.724} & \textbf{0.881} & \textbf{0.728} \\
		  & DataDream & 0.588 & 0.686 & 0.687 & 0.846 & 0.702 \\
		\midrule
		10 & BOB & \textbf{0.616} & \textbf{0.712} & \textbf{0.744} & \textbf{0.853} & \textbf{0.731} \\
		   & DataDream & 0.595 & 0.683 & 0.720 & 0.852 & 0.712 \\
		\bottomrule
	\end{tabular}
	\caption{\textbf{Our judge on both generators' pools.} Within-class AUROC of our score against the committee's two-of-three vote on the 500-image pools of \cref{tab:suppl-poollabels}, mean over the classes. \textbf{Bold}: higher of the two pools.}
	\label{tab:suppl-ddagree}
\end{table}

\subsection{Summary} \label{sec:suppl-reconcile}

The labels of strong classifiers trained on more real data matter for training, and our judge scores the images they accept above those they reject, against every reference, at every shot count and best among the untrained VLMs. It also separates images of another class. Agreement alone does not rank the judges, as a judge agrees most with references trained like it, so we compare them by downstream accuracy in \cref{tab:abl-scorer}.

\newpage
\section{Training with synthetic data as domain adaptation} \label{sec:suppl-da}

We view training on synthetic images and testing on real ones as domain adaptation~\cite{bendavid2007analysis, bendavid2010theory}, from the generator (source) to the real images (target). The resulting bound motivates both terms of our objective (\cref{eq:objective}): label-incorrect images enter it through its joint error, and narrow synthetic sets through its divergence.

\paragraph{Setting and bound.} The task is $C$-way classification with classifiers $f\in\mathcal{F}$, $f:\mathcal{X}\to\mathcal{Y}$ (\cref{sec:method}). Real pairs $(\rvx, y)$ follow $\mathcal{D}_R$. A synthetic pair $(\hat\rvx, y)\sim\mathcal{D}_G$ is a class $y$ and an image generated for it, which may not show $y$ (\cref{sec:motivation}). The errors are multiclass 0-1 errors against these labels, $\epsilon_R(f)=\Pr_{\mathcal{D}_R}[f(\rvx)\neq y]$ and $\epsilon_G(f)=\Pr_{\mathcal{D}_G}[f(\hat\rvx)\neq y]$. For every $f\in\mathcal{F}$, up to finite-sample terms~\cite[Thm.~2]{bendavid2010theory},
\begin{equation}
\epsilon_R(f) \le \epsilon_G(f) + \tfrac{1}{2}\, d_{\mathcal{F}\Delta\mathcal{F}}\big(\mathcal{D}_G^{\mathcal{X}}, \mathcal{D}_R^{\mathcal{X}}\big) + \lambda,
\label{eq:bendavid}
\end{equation}
where $\mathcal{D}^{\mathcal{X}}$ denotes the marginal of $\mathcal{D}$ over images. The two remaining terms are the divergence
\begin{equation}
d_{\mathcal{F}\Delta\mathcal{F}}\big(\mathcal{D}_G^{\mathcal{X}}, \mathcal{D}_R^{\mathcal{X}}\big) = 2 \sup_{f, f' \in \mathcal{F}} \Big| \Pr_{\mathcal{D}_G^{\mathcal{X}}}\big[f(\hat\rvx) \neq f'(\hat\rvx)\big] - \Pr_{\mathcal{D}_R^{\mathcal{X}}}\big[f(\rvx) \neq f'(\rvx)\big] \Big|
\label{eq:divergence}
\end{equation}
and the joint error
\begin{equation}
\lambda = \min_{f' \in \mathcal{F}} \big[\epsilon_R(f') + \epsilon_G(f')\big].
\label{eq:lambda}
\end{equation}
The divergence (\cref{eq:divergence}) depends on the images only. It is large when two classifiers of $\mathcal{F}$ disagree far more often on one domain than on the other, \ie when the domains can be told apart~\cite[Lemma~2]{bendavid2010theory}. The joint error (\cref{eq:lambda}) is the error of the best single classifier on both domains together, and the only term that depends on the labels. The proof uses only the triangle inequality of $\Pr[f\neq f']$, so the bound holds for any number of classes~\cite{mansour2009domain}.

\paragraph{Label-incorrect images raise $\lambda$.} Let $f_R(\hat\rvx)$ be the class an image shows, as an expert would label it, and $\eta=\Pr_{\mathcal{D}_G}[f_R(\hat\rvx)\neq y]$ the rate of label-incorrect synthetic images, including those with no identifiable instance of their class (\cref{fig:failures}). An error against $y$ is either an error against $f_R$ or falls on a label-incorrect image, so
\begin{equation}
\lambda \le \lambda_0 + \eta, \qquad \lambda_0 = \min_{f'\in\mathcal{F}} \Big[\epsilon_R(f') + \Pr_{\mathcal{D}_G^{\mathcal{X}}}\big[f'(\hat\rvx)\neq f_R(\hat\rvx)\big]\Big],
\label{eq:lambda-eta}
\end{equation}
where $\lambda_0$ is the joint error if every synthetic image were labeled correctly. A classifier avoids this cost only by fitting the wrong labels, which deep networks do, at a cost in generalization~\cite{zhang2017understanding, arpit2017closer, song2022learning}.

\paragraph{Training on $K$ real and $N$ synthetic images.} For the minimizer $\hat f$ of the empirical error on $K$ real and $N$ synthetic images per class, all weighted equally, \citet[Thm.~3]{bendavid2010theory} give
\begin{equation}
\epsilon_R(\hat f) \le \epsilon_R(f_R^{*}) + \frac{2N}{K+N}\Big(\tfrac{1}{2}\, d_{\mathcal{F}\Delta\mathcal{F}}\big(\mathcal{D}_G^{\mathcal{X}}, \mathcal{D}_R^{\mathcal{X}}\big) + \lambda\Big) + \Omega,
\label{eq:bendavid-kn}
\end{equation}
where $f_R^{*}$ is the best classifier in $\mathcal{F}$ on real data and $\Omega$ the finite-sample term. Since $K<N$ throughout this paper, the factor exceeds 1, so the bound is set by the quality of the synthetic images, and more images of the same quality do not remove it. Our recipe (\cref{sec:suppl-clf}) repeats the real shots to $N$ per class and weights the real half by $\beta_r$ (\cref{eq:clfloss}). This is the weighted error of the same theorem with weight $\beta_r$ on the real data, which replaces the factor $2N/(K+N)$ by $2(1-\beta_r)$, 1 or 0.4 for the $\beta_r\in\{0.5, 0.8\}$ that BOB's sweep selects. The price is a finite-sample term larger by $\big(\beta_r^2/\beta + (1-\beta_r)^2/(1-\beta)\big)^{1/2}$, with $\beta = K/(K+N)$, which does not remove the need for label-correct synthetic images.

\paragraph{Diversity enters through the divergence.} Image generation models produce narrower distributions than the real data~\cite{adamkiewicz2026pretty}. If the synthetic images cover only a region $A$ of $\mathcal{X}$, and $\mathcal{F}$ contains two classifiers that agree on $A$ but not elsewhere, then $d_{\mathcal{F}\Delta\mathcal{F}} \ge 2\,\mathcal{D}_R^{\mathcal{X}}(\mathcal{X}\setminus A)$ by \cref{eq:divergence}, whatever the labels. Selecting for label correctness alone can narrow the set further, as a judge is most confident on typical images. Hence the two terms of our objective: $P$ lowers $\eta$, and $D$ counteracts the narrowing. This agrees with the trade-off observed by \citet{fan2024scaling}, and \cref{tab:abl-sel} shows that both terms are needed.

\paragraph{Scope.} Adapting the generator to the $K$ shots~\cite{kim2024datadream, yang2026beyond} reduces both terms but does not remove them. For deep networks the bounds are vacuous, and we estimate neither term. The analysis indicates which properties of the synthetic set matter, and the experiments measure their effect.

\FloatBarrier
\section{Method details} \label{sec:suppl-method}

\subsection{Greedy selection} \label{sec:suppl-greedy}

\paragraph{Cost.} The scores $p$ and the DINOv2 features are computed once per pool. Per class, selection needs the $M \times M$ distance matrix, in $O(M^2 d)$ for features of dimension $d$, and $N$ greedy steps of $O(M)$ each, since every candidate keeps the running sums behind $P$ and $D$. This takes under a minute on CPU for all classes of a dataset with $M = 500$ and $N = 100$ (\cref{sec:suppl-compute}).

\paragraph{Guarantees.} $J$ is neither monotone, since an image with a low score lowers $P$, nor submodular, and the DINOv2 cosine distance is not a metric, so the greedy step has no approximation guarantee. It is nevertheless the standard heuristic for objectives that trade the quality of each item against the diversity of the set, such as maximal marginal relevance~\cite{carbonell1998mmr} and MAP inference in determinantal point processes~\cite{kulesza2012dpp}. Ours differs in its quality term, the mean of a label-correctness score, and in combining the terms as $w \log P + \log D$, so that $w$ trades relative rather than absolute changes (\cref{sec:suppl-weight}).

\FloatBarrier
\subsection{The VLM scorer} \label{sec:suppl-vlm}

\paragraph{Querying the VLM.} We follow the \texttt{choice} protocol of \citet{lawrence2026freely}. Decoding is constrained to the class names, so that every answer is one of them. The question follows their template with our class type per dataset, \eg \emph{``What is the species of bird in this image? Answer with species only.''} The two in-context examples of \cref{subsec:vlm} are interleaved before the query as in Flamingo~\citep{alayrac2022flamingo} and retrieved by image similarity as in RICES~\citep{yang2022empirical,awadalla2023openflamingo}. To classify a real image (\cref{tab:vlm-cls}), the examples are retrieved label-blind and the answer is decoded. To score a synthetic image, the positive example is of the intended class, and the likelihood of the intended name is read instead of decoding (\cref{eq:vlmscore}).

\paragraph{Comparison with the numbers of \citet{lawrence2026freely}.} Our zero-shot accuracy (\cref{tab:vlm-cls}) is close to theirs on CUB-200 (37.2 against 40.1) and higher on Stanford Cars (69.5 against 26.8) and FGVC-Aircraft (60.1 against 45.0). The gap comes from their protocol. Their Cars names put the model year first (\texttt{2000 AM General Hummer SUV}), which constrained decoding must commit to before the make, their questions are worded differently, and their numbers average 15 paraphrases sampled at temperature 1, where we use one question and greedy decoding. With their names and questions, our pipeline comes within 3--4 points of their numbers (Aircraft 48.0, CUB 44.2 and Cars 30.5 on 1,000 test images per dataset), and our question alone moves CUB by 7.7 points.

\paragraph{Free-answer protocols.} \citet{lawrence2026freely} also let the VLM answer freely and map the answer to a class name. In \texttt{nlg2choice}, a second, text-only call with decoding constrained to the class names maps the free answer to a class; \texttt{nlg2choice}$_\text{open}$ also drops ``Answer with \{type\} only.'' from the question. \texttt{nlg2choice}$_\text{open}$ raises the zero-shot accuracy on all four datasets (\cref{tab:suppl-nlg}), so our zero-shot rows are a conservative reference. With the two in-context examples that our scorer uses, \texttt{choice} is ahead of it by 2.0, 4.0 and 4.9 points on the mean from 2, 5 and 10 shots, except on Aircraft, where it is 0.1--1.4 points behind.

\begin{table}[!htb]
	\centering
	\footnotesize
	\setlength{\tabcolsep}{3pt}
	\begin{tabular}{@{}lccccc@{}}
		\toprule
		Protocol & Aircraft & CUB & Cars & Pets & Mean \\
		\midrule
		\multicolumn{6}{@{}l}{\textit{Zero-shot}} \\
		\texttt{choice} (\cref{tab:vlm-cls}) & 60.07 & 37.16 & 69.51 & 75.88 & 60.66 \\
		\texttt{nlg2choice} & 61.84 & 33.88 & 59.61 & 80.49 & 58.96 \\
		\texttt{nlg2choice}$_\text{open}$ & \textbf{63.49} & 60.75 & 72.27 & 84.46 & 70.24 \\
		\midrule
		\multicolumn{6}{@{}l}{\textit{\texttt{choice} $+$ 2 in-context examples (\cref{tab:vlm-cls})}} \\
		from 2 shots & 62.11 & 63.26 & 78.05 & 85.53 & 72.24 \\
		from 5 shots & 62.80 & 67.17 & 79.85 & 86.97 & 74.20 \\
		from 10 shots & 63.40 & \textbf{68.10} & \textbf{80.71} & \textbf{88.42} & \textbf{75.16} \\
		\bottomrule
	\end{tabular}
	\caption{\textbf{Querying the untrained VLM.} Test top-1 (\%) of Qwen2.5-VL-7B, with our
	questions and class names (\cref{sec:suppl-vlm}). Zero-shot rows have no in-context
	examples; the in-context rows retrieve two label-blind examples from the bank of $K$ real
	shots, as in \cref{tab:vlm-cls}.}
	\label{tab:suppl-nlg}
\end{table}

\FloatBarrier
\section{Ablation details} \label{sec:suppl-abl}

\subsection{Different judges (extension of \cref{tab:abl-scorer})} \label{sec:suppl-scorers}

\Cref{tab:abl-scorer} compares sources of the correctness score by the test accuracy of a ResNet-50 trained on the data each selects, with 5 shots. Here we repeat it with 2 and 10 shots and detail each judge.

\paragraph{Judges with 2 and 10 real shots.}
\Cref{tab:suppl-scorer2and10} repeats \cref{tab:abl-scorer} with 2 and 10 real shots, with the same partitions, rules and $w$ per judge. As with 5 shots, our judge has the best mean, Qwen2.5-VL-7B without in-context examples is second, and the $K$-shot classifier is last. 

\begin{table}[!htb]
	\centering
	\footnotesize
	\setlength{\tabcolsep}{3.4pt}
	\begin{tabular}{@{}lccccc@{\hspace{10pt}}ccccc@{}}
		\toprule
		& \multicolumn{5}{c}{2 real shots} & \multicolumn{5}{c}{10 real shots} \\
		\cmidrule(lr){2-6} \cmidrule(l){7-11}
		Selection & Air. & CUB & Cars & Pets & Mean & Air. & CUB & Cars & Pets & Mean \\
		\midrule
		random selection & 37.72 & 53.93 & 81.82 & 83.83 & 64.33 & 72.66 & 79.18 & 91.87 & 88.67 & 83.10 \\
		\midrule
		\multicolumn{11}{@{}l}{\textit{Hard filters: accept, then random}} \\
		$K$-shot classifier & 32.41 & 50.86 & 70.47 & 82.19 & 58.98 & 68.93 & 77.59 & 90.57 & 89.41 & 81.63 \\
		VLM judge: CLIP & 38.04 & 57.36 & 81.53 & 84.98 & 65.47 & 72.92 & \textbf{79.82} & 91.88 & 89.53 & 83.54 \\
		VLM judge: Qwen, top 20\% & 41.44 & 57.41 & 80.56 & \textbf{86.31} & 66.43 & 73.05 & 79.58 & 91.50 & 89.20 & 83.33 \\
		\midrule
		\multicolumn{11}{@{}l}{\textit{Soft filters: score in our objective}} \\
		$K$-shot classifier & 32.68 & 48.18 & 71.26 & 80.33 & 58.12 & 67.29 & 77.72 & 90.30 & 88.74 & 81.01 \\
		DINOv2 margin & 35.07 & 57.85 & 70.95 & 84.23 & 62.03 & 69.76 & 79.52 & 89.91 & 88.92 & 82.03 \\
		VLM judge: CLIP & 38.58 & 57.08 & 81.63 & 86.04 & 65.84 & 72.18 & 79.63 & 91.91 & 89.36 & 83.27 \\
		VLM judge: Gemma, no in-context & 39.16 & 55.04 & 82.47 & 85.04 & 65.43 & 73.12 & 79.12 & 92.26 & 89.09 & 83.39 \\
		VLM judge: Gemma~3 12B & 39.93 & 56.27 & 82.02 & 85.49 & 65.93 & 72.89 & 79.62 & 92.10 & 89.64 & 83.56 \\
		VLM judge: Qwen, no in-context & 41.36 & \textbf{58.32} & \textbf{83.50} & 85.65 & 67.21 & \textbf{73.18} & 79.37 & \textbf{92.57} & 89.64 & 83.69 \\
		VLM judge: Qwen (\ours) & \textbf{42.31} & 58.16 & 83.48 & 85.63 & \textbf{67.39} & 73.14 & 79.76 & 92.49 & \textbf{90.16} & \textbf{83.88} \\
		\bottomrule
	\end{tabular}
	\caption{\textbf{Judges with 2 and 10 real shots.} \Cref{tab:abl-scorer} extended with 2 and with 10 real shots: test top-1 (\%), ResNet-50, 100 of BOB's 500 images per class, mean over three seeds. \textbf{Bold}: best per column.}
	\label{tab:suppl-scorer2and10}
\end{table}

\paragraph{CLIP zero-shot.} OpenAI's CLIP ViT-B/16~\citep{radford2021learning} with its own preprocessing. Each class $c$ has one text prompt, ``a photo of a \textless$c$\textgreater, a type of aircraft.'' (bird and pet for CUB and Pets; ``a photo of a \textless$c$\textgreater.'' for Cars), with text embedding $\rvt_c$. With $\rvv$ the image embedding, $p = \mathrm{softmax}_c\big(100 \cos(\rvv, \rvt_c)\big)_y$: the softmax over the classes of the dataset of the cosine similarities between the image and each class prompt, scaled by CLIP's logit scale of 100, read at the intended class $y$.

\paragraph{$K$-shot classifier.} The \textit{real only} ResNet-50 of \cref{tab:main}, trained on the $K$ shots alone. $p$ is its softmax probability of the intended class over all classes.

\paragraph{DINOv2 margin.} It uses the information of our prompt without the VLM. With $\rvz^+$ and $\rvz^-$ the two real shots retrieved for the image's prompt (\cref{eq:context}), $p = \sigma\big((\cos(\hat\rvx, \rvz^+) - \cos(\hat\rvx, \rvz^-))/\tau\big)$ on the same DINOv2 features. We set $\tau = 0.07$, the temperature of DINOv2's $k$-NN evaluation. 

\paragraph{Hard filters.} CLIP and the $K$-shot classifier keep an image if their top-1 class is the intended one, as in \citet{he2023synthetic} and DISEF~\cite{dacosta2023diversified} for CLIP and ALIA~\cite{dunlap2023diversify} and SaSPA~\cite{michaeli2024advancing} for a classifier trained on the real data. Our score is not normalized across classes, so our hard filter keeps the 20\% of each class with the highest $p$; keeping 50\% instead gives 76.63. Each filter then takes 100 of the kept images at random, and a class with fewer than 100 is topped up with its rejected images by descending score.

\par\noindent\begin{minipage}[t]{0.48\textwidth}
\vspace{0pt}\setlength{\parindent}{1em}

\paragraph{Adjusting $w$ for soft filters.} Each soft filter uses its own $w \in \{2, 4, 8\}$, the one with the best mean validation accuracy with 5 shots, kept at 10 shots (\cref{tab:suppl-scorer-w}, and \cref{tab:suppl-wabl} for our judge): $w = 2$ for the $K$-shot classifier, $w = 4$ for ours and for CLIP. The DINOv2 judges use $w = 4$ without tuning. The ranking of the judges does not depend on $w$: the $K$-shot classifier is below random selection (76.51) at every $w$, CLIP is above it by 0.7--0.8 points and flat in $w$, and ours is best at every $w$ it shares with them.
\end{minipage}\hfill
\begin{minipage}[t]{0.50\textwidth}
\vspace{0pt}\settabcaptype
	\centering
	\footnotesize
	\setlength{\tabcolsep}{2.4pt}
	\begin{tabular}{@{}llcccccc@{}}
		\toprule
		Judge & $w$ & Aircraft & CUB & Cars & Pets & Mean & Val. \\
		\midrule
		$K$-shot & 2 & 53.69 & 66.60 & 82.95 & 86.62 & 72.47 & \textbf{72.16} \\
		                    & 4 & 52.98 & 65.94 & 82.24 & 86.15 & 71.83 & 71.84 \\
		                    & 8 & 52.75 & 66.77 & 81.58 & 86.12 & 71.81 & 71.67 \\
		\midrule
		CLIP & 2 & 59.71 & 71.52 & 89.37 & 88.12 & 77.18 & 77.55 \\
		                    & 4 & 59.53 & 71.55 & 89.20 & 89.02 & 77.33 & \textbf{77.62} \\
		                    & 8 & 59.62 & 72.02 & 88.95 & 88.78 & 77.34 & 77.44 \\
		\bottomrule
	\end{tabular}
	\caption{\textbf{The soft filters at every $w$.} Test top-1 (\%), mean over three seeds. Val.: mean validation top-1.}
	\label{tab:suppl-scorer-w}
\end{minipage}
\par\medskip

\subsection{VLM score variant} \label{sec:suppl-trunc}

Our score (\cref{eq:vlmscore}) is the geometric mean of the probabilities of the intended name's tokens, without normalizing over the other classes. The truncated score of \citet{lawrence2026freely} instead renormalizes each next-token distribution along the intended name over the tokens that continue some class name, until the intended name is the only one left, so that the scores of all classes of a prompt sum to one. Both are read from the same forward pass, but the truncated score also needs the token tree of all class names. With the same prompt, objective, $w = 4$, pool and protocol, the two scores reach the same mean (\cref{tab:suppl-trunc}), so we keep the simpler one. 

\begin{table}[!htb]
	\centering
	\small
	\setlength{\tabcolsep}{6pt}
	\begin{tabular}{@{}lccccc@{}}
		\toprule
		Score & Aircraft & CUB & Cars & Pets & Mean \\
		\midrule
		ours (\cref{eq:vlmscore}) & 60.80 \std{1.17} & 72.13 \std{0.44} & 89.98 \std{0.15} & 87.70 \std{0.81} & 77.65 \\
		truncated~\citep{lawrence2026freely} & 60.86 \std{0.50} & 71.87 \std{0.65} & 89.40 \std{0.45} & 88.52 \std{0.44} & 77.66 \\
		\bottomrule
	\end{tabular}
	\caption{\textbf{Score variant.} Test top-1 (\%), ResNet-50, 5 real shots, 100 of BOB's 500
	images per class selected with $w = 4$, mean $\pm$ s.d.\ over three seeds, both rows from
	the same reimplementation of the protocol.}
	\label{tab:suppl-trunc}
\end{table}

\FloatBarrier
\subsection{Prompt designs} \label{sec:suppl-prompt} \label{sec:suppl-farpos}

\Cref{tab:suppl-prompt} removes two ingredients of our prompt (\cref{subsec:vlm}) in turn, the in-context examples and the real class names, with everything else unchanged.

\paragraph{No in-context examples.} Scoring the intended name alone, the \textit{Qwen, no in-context} row of \cref{tab:abl-scorer}, costs 0.44 points with 5 shots, and 0.18 and 0.19 with 2 and 10 (\cref{tab:suppl-scorer2and10}).

\paragraph{Anonymized class names.} To test whether the judge uses the meaning of the class names, rather than only matching the image to the labeled examples, we replace each name by a code, \texttt{class\_} followed by a 3-digit index under a seeded permutation, in the examples and in the scored answer. Every code is 5 tokens long, so the length normalization of \cref{eq:vlmscore} is unaffected, and the question still names the domain. This costs 1.02 points, the largest drop in \cref{tab:suppl-prompt}: much of the judge's value comes from knowing the names, which pretraining overlap could inflate (\cref{sec:suppl-vlm}), so \cref{sec:suppl-niche} tests two niche domains. Even anonymized, the judge is 0.52 points above random selection and 2.51 above the DINOv2 margin, which uses the same two shots without the VLM.

\begin{table}[!htb]
	\centering
	\small
	\setlength{\tabcolsep}{4pt}
	\begin{tabular}{@{}lccccc@{}}
		\toprule
		Prompt & Aircraft & CUB & Cars & Pets & Mean \\
		\midrule
		two in-context examples, real names (\ours) & \textbf{60.88} \std{0.45} & \textbf{72.51} \std{0.57} & \textbf{89.99} \std{0.16} & \textbf{88.80} \std{0.57} & \textbf{78.05} \\
		no in-context examples & 60.55 \std{1.18} & 72.29 \std{0.33} & 89.51 \std{0.33} & 88.07 \std{0.52} & 77.61 \\
		anonymized class names & 59.80 \std{0.56} & 71.10 \std{0.22} & 89.35 \std{0.23} & 87.89 \std{0.69} & 77.03 \\
		\bottomrule
	\end{tabular}
	\caption{\textbf{Prompt designs.} Test top-1 (\%), ResNet-50, 5 real shots, 100 of BOB's 500 images per class, mean $\pm$ s.d.\ over three seeds, our score and $w = 4$. Anonymized names use one seeded permutation per dataset. \textbf{Bold}: best per column.}
	\label{tab:suppl-prompt}
\end{table}

\FloatBarrier
\subsection{Both terms of the objective} \label{sec:suppl-bothterms}

\par\noindent\begin{minipage}[t]{0.52\textwidth}
\vspace{0pt}\setlength{\parindent}{1em}
Fixing either term of \cref{eq:objective} to 1 removes it from the selection (\cref{tab:abl-sel}). Correctness only, the 100 images with the highest $p$, gains 0.4 points over random selection, and diversity only, the greedy selection with every score set to 1, loses 0.15. Together they gain 1.54 points, more than three times the better of the two alone, so the gain comes from combining label correctness with diversity rather than from either. \Cref{sec:suppl-grids} shows the images that each variant keeps, and \cref{sec:suppl-setstats} the values of both terms on the selected sets.
\end{minipage}\hfill
\begin{minipage}[t]{0.45\textwidth}
\vspace{0pt}\settabcaptype
	\centering
	\footnotesize
	\setlength{\tabcolsep}{2.4pt}
	\begin{tabular}{@{}lccccc@{}}
		\toprule
		Selection & Air. & CUB & Cars & Pets & Mean \\
		\midrule
		random selection & 59.32 & 70.25 & 89.04 & 87.44 & 76.51 \\
		diversity only & 58.59 & 69.58 & 89.69 & 87.57 & 76.36 \\
		correctness only & 60.30 & 71.90 & 87.92 & 87.55 & 76.92 \\
		\palerule
		\ours & \textbf{60.88} & \textbf{72.51} & \textbf{89.99} & \textbf{88.80} & \textbf{78.05} \\
		\bottomrule
	\end{tabular}
	\caption{\textbf{Both terms of the objective are needed.} Test top-1 (\%), mean over three seeds (s.d.\ in \cref{tab:suppl-abl-std}).}
	\label{tab:abl-sel}
\end{minipage}
\par\medskip

\FloatBarrier
\subsection{Correctness and diversity of the selected sets} \label{sec:suppl-setstats}

\par\noindent\begin{minipage}[t]{0.52\textwidth}
\vspace{0pt}\setlength{\parindent}{1em}
\Cref{tab:suppl-setstats} measures the two terms of \cref{eq:objective} on the sets that the BOB rows of \cref{tab:main} train on with 5 shots. \ours raises both on every dataset, $P$ by 0.08--0.16 and $D$ by 0.03--0.12, so the selection trades neither term for the other. $P$ is our own judge's score, so the table does not show that the selected images are label-correct, which \cref{sec:suppl-correct} tests. Rather, it shows that the greedy selection raises both terms through their product instead of trading one for the other.
\end{minipage}\hfill
\begin{minipage}[t]{0.45\textwidth}
\vspace{0pt}\settabcaptype
	\centering
	\footnotesize
	\setlength{\tabcolsep}{2.4pt}
	\begin{tabular}{@{}llccccc@{}}
		\toprule
		& Set & Air. & CUB & Cars & Pets & Mean \\
		\midrule
		\multirow{2}{*}{$P$} & random selection & 0.63 & 0.67 & 0.79 & 0.81 & 0.72 \\
		                     & \ours        & \textbf{0.79} & \textbf{0.82} & \textbf{0.87} & \textbf{0.94} & \textbf{0.86} \\
		\midrule
		\multirow{2}{*}{$D$} & random selection & 0.44 & 0.41 & 0.49 & 0.45 & 0.45 \\
		                     & \ours        & \textbf{0.47} & \textbf{0.47} & \textbf{0.61} & \textbf{0.51} & \textbf{0.51} \\
		\bottomrule
	\end{tabular}
	\caption{\textbf{Correctness and diversity of the selected sets.} $P$ and $D$ of the 100 images per class, averaged over the classes. }
	\label{tab:suppl-setstats}
\end{minipage}
\par\medskip

\subsection{The weight $w$} \label{sec:suppl-wabl} \label{sec:suppl-weight}

\par\noindent\begin{minipage}[t]{0.52\textwidth}
\vspace{0pt}\setlength{\parindent}{1em}
\Cref{tab:suppl-wabl} varies $w$ in \cref{eq:objective} with everything else fixed. Every $w$ improves on random selection, the mean peaks at $w = 4$, and it falls by only 0.4--0.7 points on either side. A single $w$, fixed in advance, serves every dataset, because the multiplicative objective adapts by itself to the dynamic ranges of the two terms.

\paragraph{What $w$ controls.} Let $\mathcal{S}^n$ be the set selected so far, with $|\mathcal{S}^n| = n$, correctness $P$ and diversity $D$, and let a candidate have score $p$ and mean distance $\bar d$ to the images of $\mathcal{S}^n$. Adding it gives $P' = (nP + p)/(n+1)$ and $D' = ((n-1)D + 2\bar d)/(n+1)$. 

\end{minipage}\hfill
\begin{minipage}[t]{0.45\textwidth}
\vspace{0pt}\settabcaptype
	\centering
	\footnotesize
	\setlength{\tabcolsep}{2.4pt}
	\begin{tabular}{@{}lcccccc@{}}
		\toprule
		$w$ & Air. & CUB & Cars & Pets & Mean & Val. \\
		\midrule
		random & 59.32 & 70.25 & 89.04 & 87.44 & 76.51 & \\
		\midrule
		1 & 59.47 & 71.39 & 89.77 & 88.75 & 77.35 & 77.50 \\
		2 & 60.18 & 71.87 & 89.77 & 88.68 & 77.62 & 77.55 \\
		4 (\ours) & 60.88 & 72.51 & 89.99 & 88.80 & 78.05 & \textbf{77.88} \\
		8 & 60.60 & 72.21 & 89.16 & 88.52 & 77.62 & 77.84 \\
		\bottomrule
	\end{tabular}
	\caption{\textbf{The weight $w$.} Test top-1 (\%), our score, mean over three seeds. Val.: mean validation top-1, by which $w$ is chosen.}
	\label{tab:suppl-wabl}
\end{minipage}
\par\medskip

The greedy step prefers candidate $a$ over $b$ when $w \log (P'_a / P'_b) > \log (D'_b / D'_a)$, which to first order reads

\begin{equation}
p_a - p_b \;>\; \frac{2P}{wD}\,\big(\bar d_b - \bar d_a\big).
\label{eq:exchange}
\end{equation}
A candidate closer to the selected set by $\delta$ must thus score higher by $\tfrac{2P}{wD}\,\delta$. Raising $w$ shrinks this margin and lets correctness decide more often; this is its only effect.

\paragraph{The objective adapts to each dataset.} The margin of \cref{eq:exchange} scales with $P/D$. Where the generator is weak and $P$ is low, a smaller score advantage suffices for correctness to decide, and where the set is already diverse, so does a smaller one, as further diversity matters less. The per-dataset balance one would otherwise tune by hand is supplied by the logarithms of the two means, so the scores need no calibration across datasets, judges or generators.

\FloatBarrier
\subsection{Diversity measure $D$} \label{sec:suppl-divabl}

\Cref{tab:suppl-divabl} replaces our diversity term with four alternatives, all computed on the same L2-normalized DINOv2 features of the selected images, with our score, the greedy selection and $N = 100$ of $M = 500$ unchanged. The first three measure the set alone; the last two measure how well the set covers a reference set, the class's pool together with its 5 real shots. Since the best $w$ may differ between measures, each is run at $w = 1, 2, 4, 8$ and keeps the $w$ with the best mean validation accuracy, as we did for ours (\cref{sec:suppl-wabl}).

With $\rvf_i$ the L2-normalized DINOv2 feature of image $i$, $s_{ij} = \rvf_i^{\top}\rvf_j$, $n = |\mathcal{S}|$, $\mathbf{K}_{\mathcal{S}} = [s_{ij}]_{i,j \in \mathcal{S}}$ with eigenvalues $n\lambda_1, \dots, n\lambda_n$, and $\mathcal{R}$ the reference set, the five terms are
\begin{align*}
D_{\mathrm{pair}}(\mathcal{S}) &= \tfrac{2}{n(n-1)} \textstyle\sum_{i < j} \big(1 - s_{ij}\big) && \text{pairwise distance (ours), \cref{eq:D}}, \\
D_{\mathrm{Vendi}}(\mathcal{S}) &= \exp\big(-\textstyle\sum_{i=1}^{n} \lambda_i \log \lambda_i\big) && \text{Vendi score~\cite{friedman2023vendi}}, \\
D_{\mathrm{vol}}(\mathcal{S}) &= \det\big(\mathbf{K}_{\mathcal{S}} + 10^{-3} \mathbf{I}\big)^{1/n} && \text{DPP volume~\cite{kulesza2012dpp}}, \\
D_{\mathrm{FL}}(\mathcal{S}) &= \tfrac{1}{|\mathcal{R}|} \textstyle\sum_{r \in \mathcal{R}} \max_{j \in \mathcal{S}} s_{rj} && \text{facility location~\cite{mirzasoleiman2020craig}}, \\
D_{\mathrm{cov}}(\mathcal{S}) &= \tfrac{1}{|\mathcal{R}|} \textstyle\sum_{r \in \mathcal{R}} \mathbb{1}\big[\min_{j \in \mathcal{S}} \|\rvf_r - \rvf_j\| \le \rho_3(r)\big] && \text{coverage~\cite{naeem2020reliable}},
\end{align*}
where $\rho_3(r)$ is the distance from $r$ to its third nearest neighbor in $\mathcal{R}$. The Vendi score is the effective number of distinct images in the set, the DPP volume the volume that the selected features span, facility location the mean similarity of each reference image to its nearest selected image, and coverage the share of reference images with a selected image inside their 3-NN ball.

\newcommand{\sel}[1]{\underline{#1}}
\begin{table}[!htb]
\centering\footnotesize
\begin{minipage}[t]{0.40\textwidth}
	\vspace{0pt}\centering
	\setlength{\tabcolsep}{3.2pt}
	\begin{tabular}{@{}lcccc@{}}
		\toprule
		& \multicolumn{4}{c}{mean test top-1 (\%)} \\
		\cmidrule(l){2-5}
		Diversity $D$ & $w = 1$ & $w = 2$ & $w = 4$ & $w = 8$ \\
		\midrule
		pairwise (\ours) & 77.35 & 77.62 & \sel{\textbf{78.05}} & 77.62 \\
		Vendi score & 76.74 & 77.36 & \sel{77.54} & 77.85 \\
		DPP volume & 77.09 & 77.15 & \sel{77.49} & 77.47 \\
		facility location & 77.66 & \sel{77.57} & 77.24 & 77.41 \\
		coverage & \sel{77.07} & 77.14 & 77.19 & 77.32 \\
		\bottomrule
	\end{tabular}
	\caption{\textbf{Sweep of $w$ per diversity measure.} Test top-1 (\%), our score, mean over the four datasets and three seeds. \underline{Underlined}: the $w$ with the best mean validation accuracy for each measure, used in \cref{tab:suppl-divabl}.}
	\label{tab:suppl-divabl-w}
\end{minipage}\hfill
\begin{minipage}[t]{0.57\textwidth}
	\vspace{0pt}\centering
	\setlength{\tabcolsep}{3.2pt}
	\begin{tabular}{@{}lcccccc@{}}
		\toprule
		Diversity $D$ & $w$ & Aircraft & CUB & Cars & Pets & Mean \\
		\midrule
		random selection & -- & 59.32 & 70.25 & 89.04 & 87.44 & 76.51 \\
		\midrule
		pairwise (\ours) & 4 & 60.88 \std{0.45} & \textbf{72.51} \std{0.57} & 89.99 \std{0.16} & \textbf{88.80} \std{0.57} & \textbf{78.05} \\
		Vendi score & 4 & 59.72 \std{1.07} & 71.70 \std{0.63} & 
        \textbf{90.03} \std{0.08} & 88.69 \std{0.25} & 77.54 \\
		DPP volume & 4 & 60.20 \std{0.29} & 72.01 \std{0.78} & 90.02 \std{0.22} & 87.70 \std{1.32} & 77.49 \\
		facility location & 2 & \textbf{61.13} \std{0.42} & 71.79 \std{0.65} & 88.96 \std{0.22} & 88.40 \std{0.11} & 77.57 \\
		coverage & 1 & 60.33 \std{0.33} & 71.38 \std{0.07} & 88.94 \std{0.19} & 87.62 \std{0.88} & 77.07 \\
		\bottomrule
	\end{tabular}
	\caption{\textbf{Diversity measure.} Test top-1 (\%), our score, mean $\pm$ s.d.\ over three seeds, each measure at its own $w$ (\cref{tab:suppl-divabl-w}). \textbf{Bold}: best per column.}
	\label{tab:suppl-divabl}
\end{minipage}
\end{table}

\paragraph{Results.} Our pairwise distance at $w = 4$ has the best test mean, 78.05, of all 20 settings (\cref{tab:suppl-divabl-w}), and validation selects $w = 4$ for it as well. With each measure at the $w$ chosen on validation (\cref{tab:suppl-divabl}), the alternatives reach 77.07--77.57, 0.48--0.98 points below ours, and the best of them at any $w$, the Vendi score at $w = 8$, reaches 77.85. 

\FloatBarrier
\subsection{Alternative selection objectives} \label{sec:suppl-objectives}

We replace our objective by five rules from the literature that trade the scores of the selected images against their diversity in other functional forms. All use the scores $p_i$ of our judge and the DINOv2 features $\rvf_i$ with $s_{ij} = \rvf_i^{\top}\rvf_j$ (\cref{sec:suppl-divabl}), so the only change is the rule itself: the budget ($N = 100$ of $M = 500$) is the same, and the scores are those of our main runs, with no further VLM calls. Each rule is greedy, and each family keeps the point of its grid with the best mean validation accuracy ($^{\dagger}$ in \cref{tab:suppl-objectives}). With $\tilde{\cdot}$ a min--max normalization over the pool of a class, each rule adds, at each step, the following candidate.

\paragraph{\emph{MMR}~\cite{carbonell1998mmr}.} The candidate $i$ that maximizes $\lambda \tilde p_i - (1-\lambda)\max_{j \in \mathcal{S}} \tilde s_{ij}$, its score minus its similarity to the nearest selected image. MMR scores each candidate on its own, so it uses $p_i$ rather than the set mean $P$.

\paragraph{\emph{Additive}.} The candidate that maximizes $\lambda P + (1-\lambda) D$ of the enlarged set, our two terms (\cref{eq:P,eq:D}) added rather than multiplied.

\paragraph{\emph{QDIT}~\cite{bukharin2023data}.} The candidate that maximizes $\alpha \tilde p_i + (1-\alpha)\widetilde{\Delta\mathrm{FL}}_i$, its score plus the gain in facility location (\cref{sec:suppl-divabl}) from adding it.

\paragraph{\emph{DEITA}~\cite{liu2024what}.} The highest-scoring candidate whose similarity to every selected image is below the 90th percentile of the pairwise similarities in its class.

\paragraph{\emph{Quality-weighted DPP}~\cite{kulesza2012dpp}.} The candidate that maximizes $\det \mathbf{L}_{\mathcal{S}}$ of the enlarged set, with $\mathbf{L} = \mathrm{diag}(\rvq)\,\mathbf{K}\,\mathrm{diag}(\rvq)$, $\mathbf{K} = [s_{ij}]$ and the quality of image $i$, its weight in the kernel, $q_i = p_i^{\alpha}$. Since $(\det \mathbf{L}_{\mathcal{S}})^{1/n} = \big(\prod_{i \in \mathcal{S}} p_i\big)^{2\alpha/n} (\det \mathbf{K}_{\mathcal{S}})^{1/n}$, this is our product with the geometric rather than the arithmetic mean of the scores, $w = 2\alpha$, and the DPP volume of \cref{sec:suppl-divabl} as $D$.

\paragraph{Results.} Ours has the best test mean, 78.05, but the quality-weighted DPP ($\alpha = 2$, 77.76) and MMR (77.64) are within seed noise of it (Welch $t \approx 1.5$ and 2.2), and on validation MMR is above ours (78.02 against 77.88). We keep our multiplicative objective (\cref{eq:objective}) for its robustness, analyzed in \cref{sec:suppl-wabl}. Naively adding the two terms instead of multiplying them reaches 77.47--77.66 over three weights, 0.39--0.58 points below ours. The rules closest to ours also select sets with $P$ and $D$ close to ours (0.85--0.86 and 0.48--0.50, against 0.856 and 0.512), while DEITA and QDIT, 0.87 and 0.78 points below, select sets with a lower $P$ (0.797 and 0.818).

\begin{table}[!htb]
	\centering
	\footnotesize
	\setlength{\tabcolsep}{4pt}
	\begin{tabular}{@{}lccccc@{\hspace{10pt}}c@{\hspace{10pt}}cc@{}}
		\toprule
		& \multicolumn{5}{c}{test top-1 (\%)} & Val. & \multicolumn{2}{c}{selected set} \\
		\cmidrule(lr){2-6} \cmidrule(lr){7-7} \cmidrule(l){8-9}
		Objective & Aircraft & CUB & Cars & Pets & Mean & Mean & $P$ & $D$ \\
		\midrule
		MMR, $\lambda = 0.5$ $^{\dagger}$ & 60.72 \std{0.31} & 72.28 \std{0.84} & 89.34 \std{0.25} & 88.20 \std{0.81} & 77.64 & 78.02 & 0.857 & 0.483 \\
		\palerule
		additive, $\lambda = 0.50$ & 59.59 \std{1.24} & 72.07 \std{0.34} & 89.70 \std{0.26} & \textbf{89.29} \std{0.15} & 77.66 & 77.43 & 0.809 & 0.583 \\
		\quad $\lambda = 0.80$ $^{\dagger}$ & 60.83 \std{0.30} & 72.03 \std{0.60} & 89.58 \std{0.36} & 87.86 \std{1.52} & 77.57 & 77.65 & 0.867 & 0.482 \\
		\quad $\lambda = 0.95$ & \textbf{61.24} \std{0.31} & 72.13 \std{0.30} & 88.50 \std{0.28} & 87.99 \std{0.74} & 77.47 & 77.43 & 0.875 & 0.420 \\
		\palerule
		QDIT, $\alpha = 0.5$ $^{\dagger}$ & 59.40 \std{0.55} & 71.51 \std{0.24} & 89.72 \std{0.15} & 88.43 \std{1.09} & 77.27 & 77.43 & 0.818 & 0.496 \\
		DEITA, $\tau_{90}$ $^{\dagger}$ & 59.12 \std{0.62} & 71.69 \std{0.65} & 89.98 \std{0.22} & 87.93 \std{1.24} & 77.18 & 77.23 & 0.797 & 0.502 \\
		\palerule
		quality-weighted DPP, $\alpha = 1$ & 59.83 \std{0.71} & 72.33 \std{0.72} & 89.74 \std{0.21} & 88.69 \std{1.02} & 77.65 & 77.25 & 0.823 & 0.529 \\
		\quad $\alpha = 2$ $^{\dagger}$ & 60.49 \std{0.12} & 71.97 \std{0.57} & \textbf{90.22} \std{0.11} & 88.36 \std{0.56} & 77.76 & 77.79 & 0.850 & 0.497 \\
		\quad $\alpha = 4$ & 60.28 \std{0.49} & \textbf{72.61} \std{0.37} & 89.64 \std{0.19} & 87.97 \std{0.85} & 77.63 & 77.58 & 0.864 & 0.466 \\
		\midrule
		$P^4 \cdot D$, $w = 4$ (\ours) & 60.88 \std{0.45} & 72.51 \std{0.57} & 89.99 \std{0.16} & 88.80 \std{0.57} & \textbf{78.05} & 77.88 & 0.856 & 0.512 \\
		\bottomrule
	\end{tabular}
	\caption{\textbf{Alternative selection objectives.} Five rules that trade the scores of the selected images against their diversity, on our scores and features, $N = 100$ of $M = 500$. Test top-1 (\%), ResNet-50, 5 real shots, mean $\pm$ s.d.\ over three seeds. Val.: mean validation top-1, by which $^{\dagger}$, the point kept for each family, is chosen. $P$ and $D$: the two terms of \cref{eq:objective} on the selected sets, with our judge's scores, as in \cref{tab:suppl-setstats}. \textbf{Bold}: best test top-1 per column.}
	\label{tab:suppl-objectives}
\end{table}

\FloatBarrier
\subsection{Pool size $M$} \label{sec:suppl-pool}

\Cref{tab:suppl-pool} keeps $N = 100$ and shrinks the pool that \ours selects from to the
first $M$ images of each class of the 500-image pool, with the scores, features and
objective of the paper unchanged. $M = 100$ leaves no choice and is BOB's set; $M = 500$ is
the BOB $+$ \ours row of \cref{tab:main}. The mean gain over random selection grows with the
pool, $+0.72$, $+0.85$, $+1.26$ and $+1.54$ points at $M = 200$, 300, 400 and 500, so about
half of the full gain already comes from a pool twice the training budget. Aircraft and CUB
improve at every step; Cars and Pets vary within the seed spread. The curve has not
flattened at $M = 500$, so a larger pool may help further.

\begin{table}[!htb]
	\centering
	\small
	\setlength{\tabcolsep}{2.5pt}
	\begin{tabular}{@{}lccccc@{}}
		\toprule
		$M$ & Aircraft & CUB & Cars & Pets & Mean \\
		\midrule
		100 (none) & 59.32 \std{0.74} & 70.25 \std{0.44} & 89.04 \std{0.14} & 87.44 \std{0.73} & 76.51 \\
		200 & 60.23 \std{1.28} & 71.39 \std{0.31} & 89.55 \std{0.49} & 87.74 \std{0.70} & 77.23 \\
		300 & 60.30 \std{0.73} & 71.73 \std{0.29} & 89.71 \std{0.20} & 87.71 \std{0.24} & 77.36 \\
		400 & 60.45 \std{0.89} & 72.31 \std{0.15} & \textbf{90.00} \std{0.17} & 88.31 \std{0.48} & 77.77 \\
		500 (\ours) & \textbf{60.88} \std{0.45} & \textbf{72.51} \std{0.57} & 89.99 \std{0.16} & \textbf{88.80} \std{0.57} & \textbf{78.05} \\
		\bottomrule
	\end{tabular}
	\caption{\textbf{Pool size.} \ours selects $N = 100$ images per class from the first $M$
	of BOB's pool. Test top-1 (\%), ResNet-50, 5 real shots, mean $\pm$ s.d.\ over three
	seeds.}
	\label{tab:suppl-pool}
\end{table}

\FloatBarrier
\subsection{Guidance scale of the generator} \label{sec:suppl-cfg}

All our pools are sampled with classifier-free guidance (CFG) 2 (\cref{tab:suppl-gen}), a common choice for training data~\cite{azizi2023synthetic, sariyildiz2023fake, kim2024datadream, yang2026beyond, wang2025inversion}. Stronger guidance makes every image follow its prompt more closely, at the cost of diversity. We regenerate BOB's 5-shot pools (Stable Diffusion v1.5) with CFG 5, with the same prompt and initial noise for every image. CFG 5 raises label correctness and lowers diversity on every dataset (\cref{tab:suppl-cfg-pool}). The committee accepts 76.7\% of the images, against 71.2\% with CFG 2, while the within-class spread of DINOv2 features falls from 0.446 to 0.390, below the 0.431 of the real images. The images of a class move towards its most typical appearance, \eg the Painted Buntings towards bright males (\cref{fig:suppl-cfg-grid}, top). Trained on random pool images, the cleaner pool helps only with 5 and 10 images per class, by 0.6 and 0.8 points on the mean, and from 20 images on, CFG 2 is better, by 0.7 and 1.3 points with 100 and 200 (\cref{fig:suppl-cfg-grid}, bottom). Selection cannot restore diversity that the pool lacks, so we keep CFG 2 and obtain label correctness by selection.

\par\medskip\noindent\begin{minipage}{\textwidth}
	\settabcaptype
	\centering
	\footnotesize
	\setlength{\tabcolsep}{3.5pt}
	\begin{tabular}{@{}lccccc@{\hspace{10pt}}ccccc@{}}
		\toprule
		& \multicolumn{5}{c}{accepted by the committee (\%)} & \multicolumn{5}{c}{within-class spread} \\
		\cmidrule(lr){2-6} \cmidrule(l){7-11}
		Guidance & Aircraft & CUB & Cars & Pets & Mean & Aircraft & CUB & Cars & Pets & Mean \\
		\midrule
		CFG 2 (ours) & 53.2 & 63.7 & 82.5 & 85.2 & 71.2 & 0.433 & 0.421 & 0.487 & 0.441 & 0.446 \\
		CFG 5 & 62.8 & 68.1 & 86.3 & 89.6 & 76.7 & 0.389 & 0.340 & 0.468 & 0.363 & 0.390 \\
		\palerule
		\textit{real images} & -- & -- & -- & -- & -- & \textit{0.426} & \textit{0.358} & \textit{0.497} & \textit{0.445} & \textit{0.431} \\
		\bottomrule
	\end{tabular}
	\caption{\textbf{Guidance trades diversity for label correctness in the pool.} BOB's 500-image 5-shot pools. Left: share of the images that the committee of \cref{sec:suppl-agree-with-strong} accepts, by its two-of-three vote. Right: mean pairwise DINOv2 cosine distance between the images of a class, averaged over the classes.}
	\label{tab:suppl-cfg-pool}
\end{minipage}
\par\medskip

\begin{figure}[!p]
	\centering
	\setlength{\tabcolsep}{0pt}
	\begin{tabular}{@{}c@{\hspace{2pt}}c@{\hspace{1pt}}c@{\hspace{1pt}}c@{\hspace{1pt}}c@{\hspace{1pt}}c@{\hspace{1pt}}c@{\hspace{1pt}}c@{\hspace{1pt}}c@{\hspace{1pt}}c@{\hspace{1pt}}c@{}}
\multicolumn{11}{c}{\footnotesize FGVC-Aircraft: Cessna 172} \\
\rotatebox{90}{\scriptsize\hspace{4pt}CFG 2} & \includegraphics[width=0.092\textwidth]{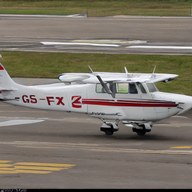} & \includegraphics[width=0.092\textwidth]{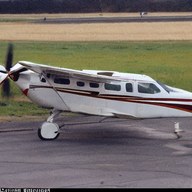} & \includegraphics[width=0.092\textwidth]{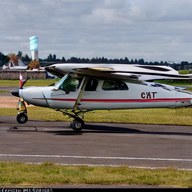} & \includegraphics[width=0.092\textwidth]{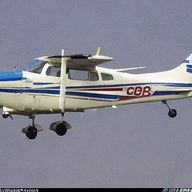} & \includegraphics[width=0.092\textwidth]{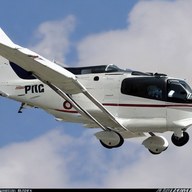} & \includegraphics[width=0.092\textwidth]{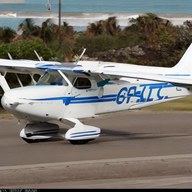} & \includegraphics[width=0.092\textwidth]{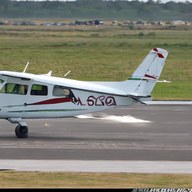} & \includegraphics[width=0.092\textwidth]{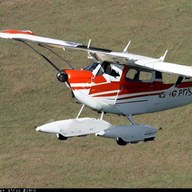} & \includegraphics[width=0.092\textwidth]{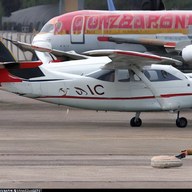} & \includegraphics[width=0.092\textwidth]{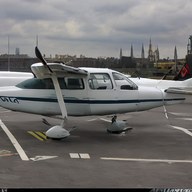} \\
\rotatebox{90}{\scriptsize\hspace{4pt}CFG 5} & \includegraphics[width=0.092\textwidth]{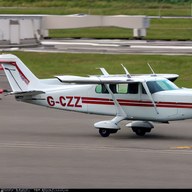} & \includegraphics[width=0.092\textwidth]{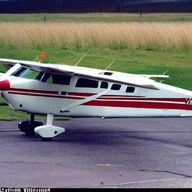} & \includegraphics[width=0.092\textwidth]{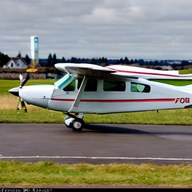} & \includegraphics[width=0.092\textwidth]{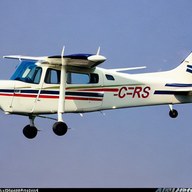} & \includegraphics[width=0.092\textwidth]{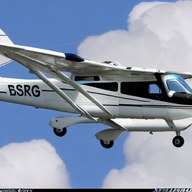} & \includegraphics[width=0.092\textwidth]{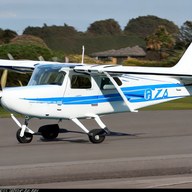} & \includegraphics[width=0.092\textwidth]{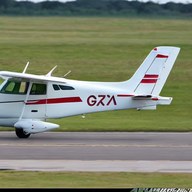} & \includegraphics[width=0.092\textwidth]{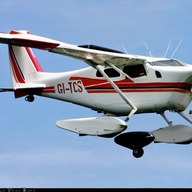} & \includegraphics[width=0.092\textwidth]{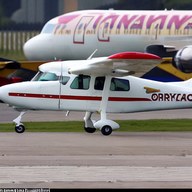} & \includegraphics[width=0.092\textwidth]{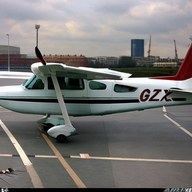} \\
[2pt]
\multicolumn{11}{c}{\footnotesize CUB-200: Painted Bunting} \\
\rotatebox{90}{\scriptsize\hspace{4pt}CFG 2} & \includegraphics[width=0.092\textwidth]{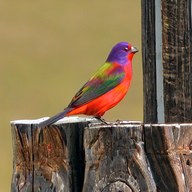} & \includegraphics[width=0.092\textwidth]{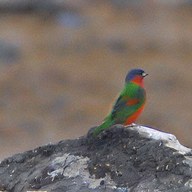} & \includegraphics[width=0.092\textwidth]{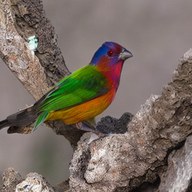} & \includegraphics[width=0.092\textwidth]{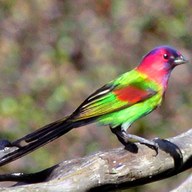} & \includegraphics[width=0.092\textwidth]{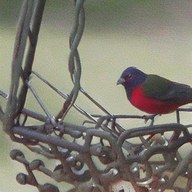} & \includegraphics[width=0.092\textwidth]{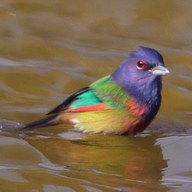} & \includegraphics[width=0.092\textwidth]{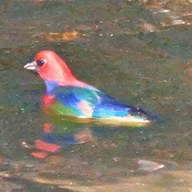} & \includegraphics[width=0.092\textwidth]{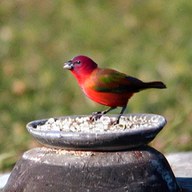} & \includegraphics[width=0.092\textwidth]{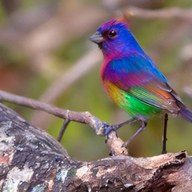} & \includegraphics[width=0.092\textwidth]{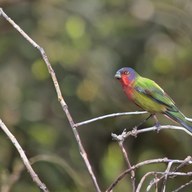} \\
\rotatebox{90}{\scriptsize\hspace{4pt}CFG 5} & \includegraphics[width=0.092\textwidth]{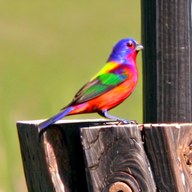} & \includegraphics[width=0.092\textwidth]{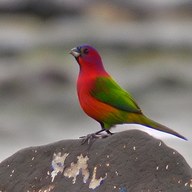} & \includegraphics[width=0.092\textwidth]{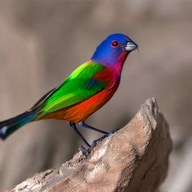} & \includegraphics[width=0.092\textwidth]{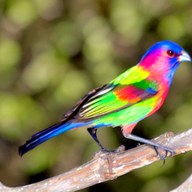} & \includegraphics[width=0.092\textwidth]{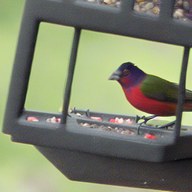} & \includegraphics[width=0.092\textwidth]{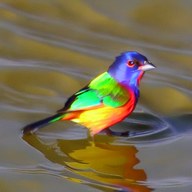} & \includegraphics[width=0.092\textwidth]{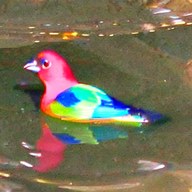} & \includegraphics[width=0.092\textwidth]{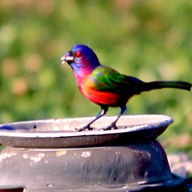} & \includegraphics[width=0.092\textwidth]{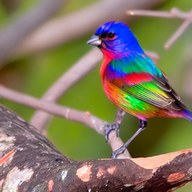} & \includegraphics[width=0.092\textwidth]{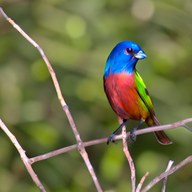} \\
[2pt]
\multicolumn{11}{c}{\footnotesize Stanford Cars: AM General Hummer SUV 2000} \\
\rotatebox{90}{\scriptsize\hspace{4pt}CFG 2} & \includegraphics[width=0.092\textwidth]{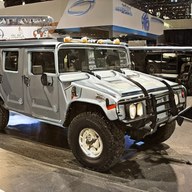} & \includegraphics[width=0.092\textwidth]{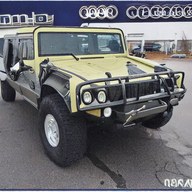} & \includegraphics[width=0.092\textwidth]{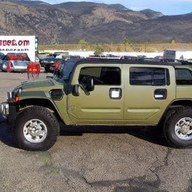} & \includegraphics[width=0.092\textwidth]{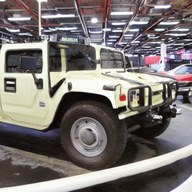} & \includegraphics[width=0.092\textwidth]{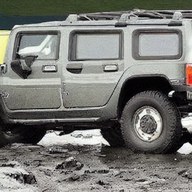} & \includegraphics[width=0.092\textwidth]{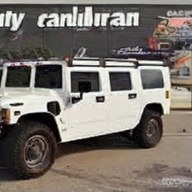} & \includegraphics[width=0.092\textwidth]{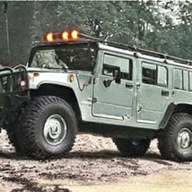} & \includegraphics[width=0.092\textwidth]{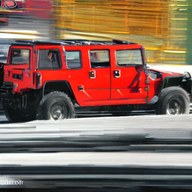} & \includegraphics[width=0.092\textwidth]{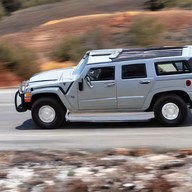} & \includegraphics[width=0.092\textwidth]{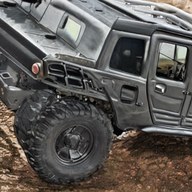} \\
\rotatebox{90}{\scriptsize\hspace{4pt}CFG 5} & \includegraphics[width=0.092\textwidth]{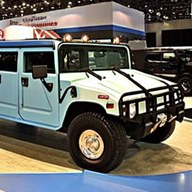} & \includegraphics[width=0.092\textwidth]{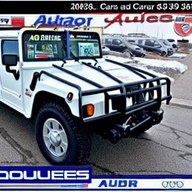} & \includegraphics[width=0.092\textwidth]{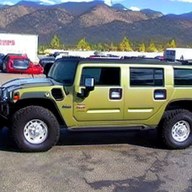} & \includegraphics[width=0.092\textwidth]{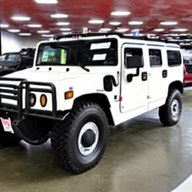} & \includegraphics[width=0.092\textwidth]{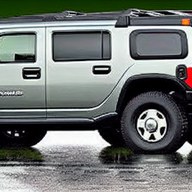} & \includegraphics[width=0.092\textwidth]{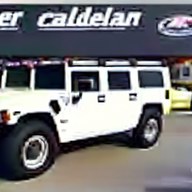} & \includegraphics[width=0.092\textwidth]{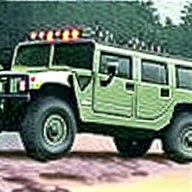} & \includegraphics[width=0.092\textwidth]{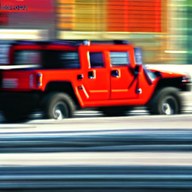} & \includegraphics[width=0.092\textwidth]{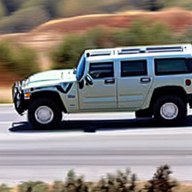} & \includegraphics[width=0.092\textwidth]{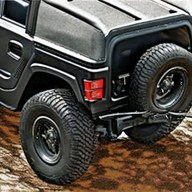} \\
[2pt]
\multicolumn{11}{c}{\footnotesize Oxford-IIIT Pet: Siamese} \\
\rotatebox{90}{\scriptsize\hspace{4pt}CFG 2} & \includegraphics[width=0.092\textwidth]{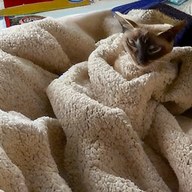} & \includegraphics[width=0.092\textwidth]{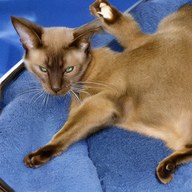} & \includegraphics[width=0.092\textwidth]{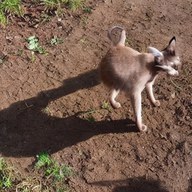} & \includegraphics[width=0.092\textwidth]{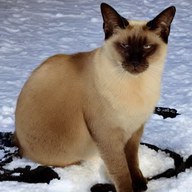} & \includegraphics[width=0.092\textwidth]{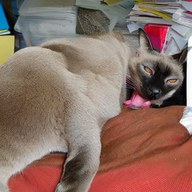} & \includegraphics[width=0.092\textwidth]{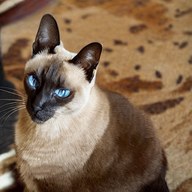} & \includegraphics[width=0.092\textwidth]{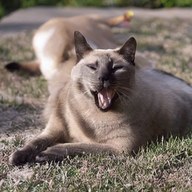} & \includegraphics[width=0.092\textwidth]{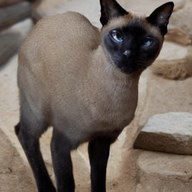} & \includegraphics[width=0.092\textwidth]{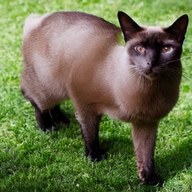} & \includegraphics[width=0.092\textwidth]{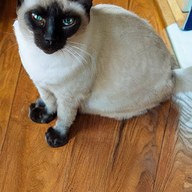} \\
\rotatebox{90}{\scriptsize\hspace{4pt}CFG 5} & \includegraphics[width=0.092\textwidth]{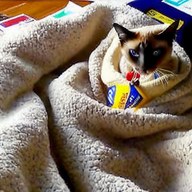} & \includegraphics[width=0.092\textwidth]{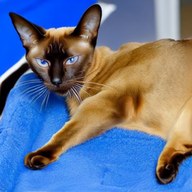} & \includegraphics[width=0.092\textwidth]{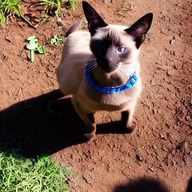} & \includegraphics[width=0.092\textwidth]{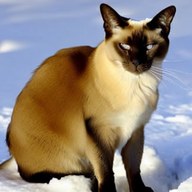} & \includegraphics[width=0.092\textwidth]{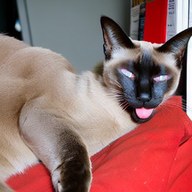} & \includegraphics[width=0.092\textwidth]{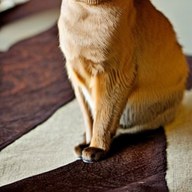} & \includegraphics[width=0.092\textwidth]{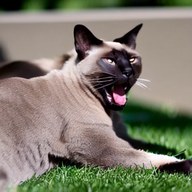} & \includegraphics[width=0.092\textwidth]{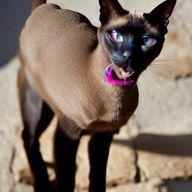} & \includegraphics[width=0.092\textwidth]{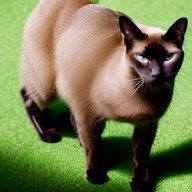} & \includegraphics[width=0.092\textwidth]{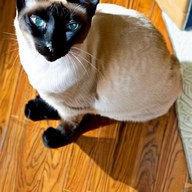} \\
\end{tabular}

	\vspace{6pt}
	\includegraphics[width=\textwidth]{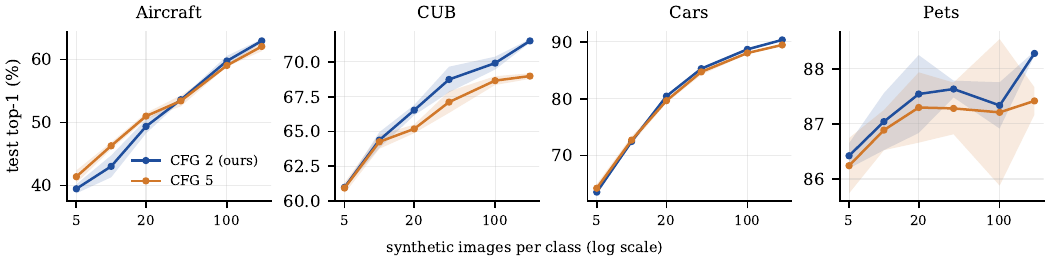}
	\caption{\textbf{Guidance scale.} Top: ten images of one class per dataset from BOB's 5-shot pools, sampled with CFG 2 (ours) and CFG 5, with the same prompt and initial noise in each column. Bottom: test top-1 (\%) of ResNet-50 trained on 5 real shots and $N$ images per class drawn at random from each pool, mean over three seeds (band: $\pm$ s.d.).}
	\label{fig:suppl-cfg-grid} \label{fig:suppl-cfg-curves}
\end{figure}

\subsection{Relabeling the pool instead of selecting} \label{sec:suppl-relabel}

Instead of filtering out images that do not depict their intended class, the judge could be used to relabel them by their highest-scoring class, and then train on the whole relabeled pool. This is worse than random selection on every dataset with 5 and with 2 shots, by 7.28 and 5.22 points on the mean, and worse than ours by 8.82 and 8.28, although it trains on five times as many synthetic images (\cref{tab:suppl-relabel}). The loss grows with the share of relabeled images, from 0.42 points on Pets (21.2\% relabeled) to 15.66 on Aircraft (65.6\%). The untrained VLM thus ranks the images of a given class well enough to select from them, but its $C$-way argmax is not a reliable label. 

\begin{table}[!htb]
	\centering
	\footnotesize
	\setlength{\tabcolsep}{4pt}
	\begin{tabular}{@{}lcccccc@{}}
		\toprule
		Synthetic images & Aircraft & CUB & Cars & Pets & Mean & relabeled \\
		\midrule
		\multicolumn{7}{@{}l}{\textit{5 real shots}} \\
		random selection, 100 per class & 59.32 & 70.25 & 89.04 & 87.44 & 76.51 & \\
		\ours, 100 per class & \textbf{60.88} & \textbf{72.51} & \textbf{89.99} & \textbf{88.80} & \textbf{78.05} & \\
		relabeled by the judge, whole pool & 43.66 & 64.70 & 81.54 & 87.02 & 69.23 & 39.4\% \\
		\midrule
		\multicolumn{7}{@{}l}{\textit{2 real shots}} \\
		random selection, 100 per class & 37.72 & 53.93 & 81.82 & 83.83 & 64.33 & \\
		\ours, 100 per class & \textbf{42.31} & \textbf{58.16} & \textbf{83.48} & \textbf{85.63} & \textbf{67.39} & \\
		relabeled by the judge, whole pool & 30.43 & 50.59 & 72.17 & 83.24 & 59.11 & 44.9\% \\
		\bottomrule
	\end{tabular}
	\caption{\textbf{Relabeling the pool instead of selecting.} Test top-1 (\%), ResNet-50, mean over three seeds. The relabeled rows train on all 500 images per class of BOB's pool with the judge's argmax over the class names as the label; the other rows train on 100 images per class of the same pool. \textit{Relabeled}: share of pool images whose argmax differs from the intended class, mean over the datasets. \textbf{Bold}: best per column.}
	\label{tab:suppl-relabel}
\end{table}

\clearpage
\section{Additional results} \label{sec:suppl-results}

This section extends \cref{sec:experiments} with more experimental results. \Cref{sec:suppl-morevlms} benchmarks two more VLMs as classifiers. \Cref{sec:suppl-k12} extends \cref{tab:main} to $K = 1$ and 2. \Cref{sec:suppl-diffii} applies our selection to another generator, Diff-II~\cite{wang2025inversion}. \Cref{sec:suppl-niche} applies it to two niche domains, satellite scenes and skin conditions. Finally, \cref{sec:suppl-statistical-sig} reports statistical significance and standard deviations.

\subsection{Additional VLMs as classifiers} \label{sec:suppl-morevlms}

\Cref{tab:suppl-morevlms} repeats \cref{tab:vlm-cls} for InternVL3-8B~\citep{zhu2025internvl3} and
Idefics3-8B~\citep{laurencon2024building}, with the protocol of \cref{tab:vlm-cls} and Qwen2.5-VL-7B as the judge. As for the
VLMs of \cref{tab:vlm-cls}, our selection improves the fine-tuned VLM over random synthetic images on the mean in
every setting, by 1.7, 1.0, 1.2 and 0.5 points for InternVL3-8B with 1, 2, 5 and 10 shots, and by 3.7, 1.7, 1.1
and 0.3 for Idefics3-8B with 1, 2, 5 and 10 shots.

\begin{table}[!htb]
	\centering
	\footnotesize
	\setlength{\tabcolsep}{2.4pt}
	\begin{tabular}{@{}clccccc@{\hspace{6pt}}ccccc@{}}
		\toprule
		& & \multicolumn{5}{c}{InternVL3-8B~\citep{zhu2025internvl3}} & \multicolumn{5}{c}{Idefics3-8B~\citep{laurencon2024building}} \\
		\cmidrule(lr){3-7} \cmidrule(l){8-12}
		$K$ & Training data & Aircraft & CUB & Cars & Pets & Mean & Aircraft & CUB & Cars & Pets & Mean \\
		\midrule
		0 & \textit{none (zero-shot)} & \textit{18.30} & \textit{11.51} & \textit{27.98} & \textit{45.24} & \textit{25.76} & \textit{9.00} & \textit{10.89} & \textit{47.20} & \textit{42.33} & \textit{27.36} \\
		\midrule
		\multirow{4}{*}{1} & \textit{none, in-context examples} & \textit{24.99} & \textit{36.18} & \textit{45.80} & \textit{56.53} & \textit{40.87} & \textit{15.66} & \textit{15.17} & \textit{52.57} & \textit{46.36} & \textit{32.44} \\
		\palerulefrom{2-12}
		 & $K$ real shots & 30.27 & 13.88 & 45.96 & 60.89 & 37.75 & 35.55 & 15.24 & 71.84 & 64.10 & 46.69 \\
		 & $K$ real shots $+$ BOB & 34.47 & 63.72 & \textbf{79.36} & 83.95 & 65.37 & 45.18 & 62.24 & 90.87 & 87.57 & 71.47 \\
		 & $K$ real shots $+$ BOB $+$ \ours & \textbf{37.92} & \textbf{65.98} & 79.04 & \textbf{85.28} & \textbf{67.06} & \textbf{52.24} & \textbf{67.24} & \textbf{91.31} & \textbf{89.97} & \textbf{75.19} \\
		\midrule
		\multirow{4}{*}{2} & \textit{none, in-context examples} & \textit{24.75} & \textit{40.40} & \textit{47.02} & \textit{58.08} & \textit{42.56} & \textit{15.84} & \textit{15.36} & \textit{53.49} & \textit{45.90} & \textit{32.65} \\
		\palerulefrom{2-12}
		 & $K$ real shots & 36.90 & 72.94 & 57.68 & 84.19 & 62.93 & 45.09 & 71.90 & 80.23 & 90.16 & 71.85 \\
		 & $K$ real shots $+$ BOB & 44.49 & 73.09 & \textbf{84.48} & \textbf{89.53} & 72.90 & 55.81 & 74.15 & \textbf{92.64} & 92.91 & 78.88 \\
		 & $K$ real shots $+$ BOB $+$ \ours & \textbf{46.50} & \textbf{75.42} & 84.42 & 89.37 & \textbf{73.93} & \textbf{60.31} & \textbf{77.06} & 90.96 & \textbf{94.03} & \textbf{80.59} \\
		\midrule
		\multirow{4}{*}{5} & \textit{none, in-context examples} & \textit{26.88} & \textit{45.74} & \textit{49.65} & \textit{62.71} & \textit{46.25} & \textit{16.05} & \textit{15.43} & \textit{53.94} & \textit{45.98} & \textit{32.85} \\
		\palerulefrom{2-12}
		 & $K$ real shots & 40.77 & 79.79 & 65.92 & 88.93 & 68.85 & 57.13 & 80.03 & 87.14 & 92.26 & 79.14 \\
		 & $K$ real shots $+$ BOB & 59.98 & 82.10 & 88.10 & 91.31 & 80.37 & 70.90 & 82.81 & \textbf{94.64} & 92.56 & 85.23 \\
		 & $K$ real shots $+$ BOB $+$ \ours & \textbf{61.42} & \textbf{83.41} & \textbf{88.60} & \textbf{92.67} & \textbf{81.53} & \textbf{73.33} & \textbf{83.74} & 94.50 & \textbf{93.57} & \textbf{86.29} \\
		\midrule
		\multirow{4}{*}{10} & \textit{none, in-context examples} & \textit{28.23} & \textit{48.21} & \textit{52.84} & \textit{65.52} & \textit{48.70} & \textit{18.00} & \textit{15.90} & \textit{54.94} & \textit{45.93} & \textit{33.69} \\
		\palerulefrom{2-12}
		 & $K$ real shots & 48.00 & 83.03 & 74.65 & 91.25 & 74.23 & 64.57 & 81.95 & 90.23 & 94.09 & 82.71 \\
		 & $K$ real shots $+$ BOB & 68.05 & 84.98 & 90.13 & \textbf{92.70} & 83.97 & 76.72 & 85.35 & 94.81 & 95.04 & 87.98 \\
		 & $K$ real shots $+$ BOB $+$ \ours & \textbf{69.10} & \textbf{85.86} & \textbf{90.30} & 92.56 & \textbf{84.46} & \textbf{76.81} & \textbf{86.16} & \textbf{94.83} & \textbf{95.26} & \textbf{88.27} \\
		\bottomrule
	\end{tabular}
	\caption{\textbf{Additional VLMs as classifiers.} \Cref{tab:vlm-cls} for InternVL3-8B and Idefics3-8B, with the same protocol. Test top-1 accuracy (\%). \textbf{Bold}: best fine-tuned row per VLM, $K$ and column.}
	\label{tab:suppl-morevlms}
\end{table}

\FloatBarrier
\subsection{Extending \cref{tab:main} to 1 and 2 shots} \label{sec:suppl-k12}

\Cref{tab:suppl-k12} repeats \cref{tab:main} with $K = 1$ and $K = 2$ real shots, for both generators and all three backbones. The generator is adapted to the same $K$ shots, the judge retrieves its examples from them, and the hyper-parameters of the classifier are swept at that $K$. Our selection improves 21 of the 24 cells with one shot and 23 of 24 with two. All four exceptions are CLIP. The mean gain is 2.6--3.3 points for ResNet-50 and MAE, and 0.1--1.3 for CLIP, whose real-only accuracy is already high (61.09 and 64.45 on the mean, against 22.44 and 35.18 for ResNet-50): on Pets with one shot, CLIP trained on real images only reaches 92.24, above every synthetic row. On BOB with ResNet-50, our gain is 2.60, 3.07, 1.54 and 0.78 points with 1, 2, 5 and 10 shots, largest where the shots are fewest. BOB $+$ \ours is above DataDream $+$ \ours in 10 of 12 cells with one shot and 11 of 12 with two. Oracle selection is above ours in 18 and 19 of the 24 cells, by at most 1.6 points on a backbone mean.

\begin{table}[!htb]
	\centering
	\small
	\setlength{\tabcolsep}{3.2pt}
	\begin{tabular}{@{}c@{\hspace{6pt}}lccccc@{\hspace{8pt}}ccccc@{}}
		\toprule
		& & \multicolumn{5}{c}{$K = 1$ real shot} & \multicolumn{5}{c}{$K = 2$ real shots} \\
		\cmidrule(lr){3-7} \cmidrule(l){8-12}
		& Method & Aircraft & CUB & Cars & Pets & Mean & Aircraft & CUB & Cars & Pets & Mean \\
		\midrule
		  & \textit{real only} & \textit{10.08} & \textit{13.46} & \textit{10.66} & \textit{55.55} & \textit{22.44} & \textit{20.05} & \textit{25.24} & \textit{22.94} & \textit{72.49} & \textit{35.18} \\
		\palerulefrom{2-12}
		  & DataDream~\citep{kim2024datadream} & 19.81 & 32.47 & 59.99 & 63.60 & 43.97 & 28.60 & 47.58 & 76.53 & 79.08 & 57.95 \\
		  & DataDream $+$ \ours & 20.99 & 35.09 & 64.64 & 65.71 & 46.61 & 31.01 & 50.27 & 79.90 & 81.29 & 60.62 \\
		\oraclerow \cellcolor{white} & \quad \textit{oracle selection} & \textit{22.74} & \textit{36.62} & \textit{65.63} & \textit{65.77} & \textit{47.69} & \textit{33.21} & \textit{52.06} & \textit{81.40} & \textit{80.58} & \textit{61.81} \\
		\palerulefrom{2-12}
		  & BOB~\citep{yang2026beyond} & 27.84 & 40.90 & 75.14 & 79.95 & 55.96 & 37.72 & 53.93 & 81.82 & 83.83 & 64.33 \\
		  & BOB $+$ \ours & \textbf{30.48} & \textbf{44.87} & \textbf{77.36} & \textbf{81.53} & \textbf{58.56} & \textbf{42.31} & \textbf{58.16} & \textbf{83.48} & \textbf{85.63} & \textbf{67.39} \\
		\oraclerow \cellcolor{white}\multirow{-7}{*}{\rotatebox[origin=c]{90}{\scriptsize\textit{ResNet-50}}} & \quad \textit{oracle selection} & \textit{32.83} & \textit{46.43} & \textit{79.21} & \textit{81.48} & \textit{59.99} & \textit{42.18} & \textit{59.98} & \textit{85.21} & \textit{85.91} & \textit{68.32} \\
		\midrule
		  & \textit{real only} & \textit{29.13} & \textit{55.69} & \textit{67.32} & \textit{92.24} & \textit{61.09} & \textit{33.87} & \textit{59.74} & \textit{72.21} & \textit{92.00} & \textit{64.45} \\
		\palerulefrom{2-12}
		  & DataDream~\citep{kim2024datadream} & 31.53 & 56.83 & 69.77 & 91.85 & 62.49 & 32.02 & 59.25 & 75.59 & 92.09 & 64.74 \\
		  & DataDream $+$ \ours & 32.36 & 57.13 & 69.60 & 92.04 & 62.78 & 32.17 & 60.33 & 77.36 & \textbf{92.14} & 65.50 \\
		\oraclerow \cellcolor{white} & \quad \textit{oracle selection} & \textit{32.87} & \textit{57.02} & \textit{70.29} & \textit{92.05} & \textit{63.06} & \textit{33.39} & \textit{60.17} & \textit{78.07} & \textit{92.33} & \textit{65.99} \\
		\palerulefrom{2-12}
		  & BOB~\citep{yang2026beyond} & \textbf{32.41} & 58.43 & 75.81 & \textbf{92.11} & 64.69 & 38.06 & 63.25 & 81.44 & 91.89 & 68.66 \\
		  & BOB $+$ \ours & 31.48 & \textbf{59.08} & \textbf{76.61} & 91.94 & \textbf{64.78} & \textbf{40.58} & \textbf{65.24} & \textbf{82.25} & 91.75 & \textbf{69.95} \\
		\oraclerow \cellcolor{white}\multirow{-7}{*}{\rotatebox[origin=c]{90}{\scriptsize\shortstack{\textit{CLIP}\\\textit{ViT-B/16}}}} & \quad \textit{oracle selection} & \textit{33.24} & \textit{58.10} & \textit{78.54} & \textit{91.98} & \textit{65.47} & \textit{42.62} & \textit{67.19} & \textit{84.28} & \textit{92.05} & \textit{71.53} \\
		\midrule
		  & \textit{real only} & \textit{7.89} & \textit{5.87} & \textit{7.18} & \textit{24.78} & \textit{11.43} & \textit{17.70} & \textit{12.96} & \textit{17.60} & \textit{44.34} & \textit{23.15} \\
		\palerulefrom{2-12}
		  & DataDream~\citep{kim2024datadream} & 18.67 & 26.34 & 41.32 & 42.24 & 32.14 & 30.98 & 44.33 & 68.03 & 70.63 & 53.49 \\
		  & DataDream $+$ \ours & 21.56 & 28.45 & 44.84 & 45.54 & 35.10 & 33.59 & 47.43 & 71.48 & 74.73 & 56.81 \\
		\oraclerow \cellcolor{white} & \quad \textit{oracle selection} & \textit{21.69} & \textit{28.90} & \textit{43.61} & \textit{45.93} & \textit{35.03} & \textit{35.08} & \textit{47.69} & \textit{72.13} & \textit{74.09} & \textit{57.25} \\
		\palerulefrom{2-12}
		  & BOB~\citep{yang2026beyond} & 27.91 & 33.74 & 51.36 & 76.50 & 47.38 & 40.14 & 50.31 & 73.54 & 83.71 & 61.92 \\
		  & BOB $+$ \ours & \textbf{31.98} & \textbf{37.37} & \textbf{52.51} & \textbf{79.16} & \textbf{50.25} & \textbf{43.88} & \textbf{55.30} & \textbf{74.71} & \textbf{85.81} & \textbf{64.92} \\
		\oraclerow \cellcolor{white}\multirow{-7}{*}{\rotatebox[origin=c]{90}{\scriptsize\shortstack{\textit{MAE}\\\textit{ViT-B/16}}}} & \quad \textit{oracle selection} & \textit{33.03} & \textit{37.87} & \textit{52.09} & \textit{77.82} & \textit{50.20} & \textit{44.57} & \textit{56.54} & \textit{76.37} & \textit{85.01} & \textit{65.62} \\
		\bottomrule
	\end{tabular}
	\caption{\textbf{\Cref{tab:main} with one and two real shots.} Test top-1 (\%), Stable Diffusion v1.5, $N = 100$ of $M = 500$ images per class, mean over three seeds (s.d.\ at most 2.2 points per cell and 0.6 on the means). The generator, the judge and the classifier each see only the $K$ shots, and the classifier hyper-parameters are swept at that $K$. \textit{Real only}: one run, no synthetic images. \textit{Oracle selection}: the judge fine-tuned on all real training data, an upper bound. \textbf{Bold}: best of the four practical rows per backbone and column.}
	\label{tab:suppl-k12}
\end{table}

\FloatBarrier
\subsection{Diff-II as the base generator} \label{sec:suppl-diffii}

\Cref{tab:suppl-diffii} applies our selection to Diff-II~\citep{wang2025inversion} with the protocol of \cref{tab:main}, on Stable Diffusion v1.5 and v2.1. On v1.5 we use Diff-II's released per-class weights fitted to the $K$ shots, a textual-inversion token and a LoRA of rank 10. Diff-II releases no v2.1 weights, so on v2.1 we fit the same token and LoRA with the fine-tuning script of Diff-Mix~\citep{wang2024enhance}, for 35k steps at $512$ pixels with batch size 8. Both versions use Diff-II's sampler: it inverts the $K$ shots with 200 DDIM steps, interpolates spherically between the inverted latents and denoises with 25 DDIM steps at guidance 7.5, prompted with the concept prompt and a random scene. We draw $M = 500$ images per class.

\begin{table}[!htb]
	\centering
	\footnotesize
	\setlength{\tabcolsep}{2.9pt}
	\begin{tabular}{@{}c@{\hspace{6pt}}lcccccccccc@{\hspace{6pt}}cccccccccc@{}}
		\toprule
		& & \multicolumn{10}{c}{5 shots} & \multicolumn{10}{c}{10 shots} \\
		\cmidrule(lr){3-12} \cmidrule(l){13-22}
		& & \multicolumn{2}{c}{Aircraft} & \multicolumn{2}{c}{CUB} & \multicolumn{2}{c}{Cars} & \multicolumn{2}{c}{Pets} & \multicolumn{2}{c}{Mean} & \multicolumn{2}{c}{Aircraft} & \multicolumn{2}{c}{CUB} & \multicolumn{2}{c}{Cars} & \multicolumn{2}{c}{Pets} & \multicolumn{2}{c}{Mean} \\
		\cmidrule(lr){3-4} \cmidrule(lr){5-6} \cmidrule(lr){7-8} \cmidrule(lr){9-10} \cmidrule(lr){11-12} \cmidrule(lr){13-14} \cmidrule(lr){15-16} \cmidrule(lr){17-18} \cmidrule(lr){19-20} \cmidrule(lr){21-22}
		& Method & 1.5 & 2.1 & 1.5 & 2.1 & 1.5 & 2.1 & 1.5 & 2.1 & 1.5 & 2.1 & 1.5 & 2.1 & 1.5 & 2.1 & 1.5 & 2.1 & 1.5 & 2.1 & 1.5 & 2.1 \\
		\midrule
		 & \textit{real only} & \multicolumn{2}{c}{\textit{38.2}} & \multicolumn{2}{c}{\textit{49.2}} & \multicolumn{2}{c}{\textit{57.3}} & \multicolumn{2}{c}{\textit{86.2}} & \multicolumn{2}{c}{\textit{57.7}} & \multicolumn{2}{c}{\textit{54.4}} & \multicolumn{2}{c}{\textit{65.3}} & \multicolumn{2}{c}{\textit{80.1}} & \multicolumn{2}{c}{\textit{89.3}} & \multicolumn{2}{c}{\textit{72.3}} \\
		\palerulefrom{2-22}
		 & Diff-II~\citep{wang2025inversion} & 51.4 & 59.6 & 62.9 & 67.1 & 82.3 & \textbf{85.3} & \textbf{88.4} & \textbf{86.8} & 71.3 & 74.7 & 62.8 & \textbf{68.6} & 72.4 & 75.2 & 89.4 & 90.2 & 88.8 & 88.3 & 78.3 & \textbf{80.6} \\
		 & Diff-II $+$ \ours & \textbf{51.5} & \textbf{60.0} & \textbf{63.9} & \textbf{67.8} & \textbf{82.8} & \textbf{85.3} & 88.0 & 86.0 & \textbf{71.5} & \textbf{74.8} & \textbf{63.5} & 67.7 & \textbf{73.0} & \textbf{75.6} & \textbf{89.5} & \textbf{90.7} & \textbf{89.8} & \textbf{88.4} & \textbf{79.0} & \textbf{80.6} \\
		\oraclerow \cellcolor{white}\multirow{-4}{*}{\rotatebox[origin=c]{90}{\scriptsize\textit{ResNet-50}}} & \quad \textit{oracle selection} & \textit{52.2} & \textit{59.8} & \textit{64.8} & \textit{68.0} & \textit{83.5} & \textit{85.9} & \textit{89.2} & \textit{85.6} & \textit{72.4} & \textit{74.8} & \textit{63.8} & \textit{68.2} & \textit{73.9} & \textit{76.6} & \textit{89.8} & \textit{91.0} & \textit{89.8} & \textit{88.1} & \textit{79.3} & \textit{81.0} \\
		\midrule
		 & \textit{real only} & \multicolumn{2}{c}{\textit{41.7}} & \multicolumn{2}{c}{\textit{68.0}} & \multicolumn{2}{c}{\textit{79.9}} & \multicolumn{2}{c}{\textit{92.8}} & \multicolumn{2}{c}{\textit{70.6}} & \multicolumn{2}{c}{\textit{54.9}} & \multicolumn{2}{c}{\textit{72.5}} & \multicolumn{2}{c}{\textit{83.7}} & \multicolumn{2}{c}{\textit{93.3}} & \multicolumn{2}{c}{\textit{76.1}} \\
		\palerulefrom{2-22}
		 & Diff-II~\citep{wang2025inversion} & 47.8 & 51.4 & 71.0 & \textbf{72.5} & 82.5 & 83.6 & \textbf{92.8} & \textbf{92.1} & 73.5 & 74.9 & \textbf{60.6} & \textbf{64.0} & 75.9 & 77.5 & 88.5 & 88.8 & \textbf{93.6} & 91.6 & 79.7 & 80.5 \\
		 & Diff-II $+$ \ours & \textbf{49.8} & \textbf{52.2} & \textbf{72.0} & 72.3 & \textbf{83.1} & \textbf{83.8} & 92.6 & 92.0 & \textbf{74.4} & \textbf{75.1} & \textbf{60.6} & 63.9 & \textbf{76.8} & \textbf{78.0} & \textbf{88.8} & \textbf{89.6} & \textbf{93.6} & \textbf{92.9} & \textbf{79.9} & \textbf{81.1} \\
		\oraclerow \cellcolor{white}\multirow{-4}{*}{\rotatebox[origin=c]{90}{\scriptsize\shortstack{\textit{CLIP}\\\textit{ViT-B/16}}}} & \quad \textit{oracle selection} & \textit{49.8} & \textit{53.2} & \textit{72.2} & \textit{72.8} & \textit{84.0} & \textit{84.6} & \textit{93.1} & \textit{92.1} & \textit{74.8} & \textit{75.7} & \textit{61.8} & \textit{63.6} & \textit{77.0} & \textit{78.2} & \textit{89.5} & \textit{90.0} & \textit{93.6} & \textit{93.0} & \textit{80.5} & \textit{81.2} \\
		\midrule
		 & \textit{real only} & \multicolumn{2}{c}{\textit{40.6}} & \multicolumn{2}{c}{\textit{38.3}} & \multicolumn{2}{c}{\textit{52.2}} & \multicolumn{2}{c}{\textit{77.1}} & \multicolumn{2}{c}{\textit{52.0}} & \multicolumn{2}{c}{\textit{58.8}} & \multicolumn{2}{c}{\textit{64.4}} & \multicolumn{2}{c}{\textit{81.2}} & \multicolumn{2}{c}{\textit{84.6}} & \multicolumn{2}{c}{\textit{72.3}} \\
		\palerulefrom{2-22}
		 & Diff-II~\citep{wang2025inversion} & \textbf{55.1} & 58.4 & 65.7 & 65.3 & 82.2 & 84.4 & \textbf{88.3} & \textbf{79.6} & 72.8 & 71.9 & \textbf{65.9} & \textbf{70.8} & 76.5 & 79.4 & 90.4 & \textbf{91.5} & 87.9 & 84.0 & 80.2 & 81.4 \\
		 & Diff-II $+$ \ours & 54.8 & \textbf{58.5} & \textbf{67.1} & \textbf{65.9} & \textbf{82.4} & \textbf{84.7} & 87.9 & \textbf{79.6} & \textbf{73.1} & \textbf{72.2} & \textbf{65.9} & 70.4 & \textbf{77.3} & \textbf{79.5} & \textbf{90.6} & 91.2 & \textbf{88.0} & \textbf{84.9} & \textbf{80.5} & \textbf{81.5} \\
		\oraclerow \cellcolor{white}\multirow{-4}{*}{\rotatebox[origin=c]{90}{\scriptsize\shortstack{\textit{MAE}\\\textit{ViT-B/16}}}} & \quad \textit{oracle selection} & \textit{56.4} & \textit{58.8} & \textit{67.9} & \textit{65.3} & \textit{83.2} & \textit{85.2} & \textit{88.5} & \textit{80.4} & \textit{74.0} & \textit{72.4} & \textit{66.2} & \textit{70.7} & \textit{78.0} & \textit{79.6} & \textit{90.9} & \textit{91.8} & \textit{87.7} & \textit{83.4} & \textit{80.7} & \textit{81.4} \\
		\bottomrule
	\end{tabular}
	\caption{\textbf{Selection on Diff-II's pools.} Test top-1 (\%),
	$K$ real shots plus $N = 100$ synthetic images per class from Diff-II's 500-image pool,
	mean over three seeds (\textit{real only}: a single run; s.d.\ in
	\cref{tab:suppl-diffii-std-5,tab:suppl-diffii-std-10}). Columns 1.5 and 2.1 denote the
	Stable Diffusion version. Diff-II trains on 100 images per class chosen by random selection, \ours on the 100
	selected by our method, and the oracle row on the 100 selected with the oracle score.
	\textbf{Bold}: the better of Diff-II and Diff-II $+$ \ours. Italic rows are references.}
	\label{tab:suppl-diffii}
\end{table}

\paragraph{Limited headroom.} Diff-II generates by interpolating between inverted real shots, so every image stays close to a pair of shots of its class, and selection has less to correct and less to choose from. The oracle row measures this headroom. Over the three backbones and two shot counts on v1.5, selecting with the oracle score instead of random selection gains 1.0 point on Diff-II, against 1.6 on DataDream and 1.5 on BOB (\cref{tab:main}), and our selection gains 0.4, against 1.2 and 1.0. On v2.1, the oracle gains 0.4 points and our selection 0.2. We did not measure the label shares of \cref{fig:pool-labels} on Diff-II's pools, so we cannot tell how much of the smaller headroom comes from fewer label errors and how much from lower diversity.

\FloatBarrier
\subsection{Niche domains: satellite scenes and skin conditions} \label{sec:suppl-niche}

Our judge relies on knowing what the class names mean, which on the benchmarks of \cref{tab:main} may partly come from pretraining (\cref{sec:suppl-vlm,sec:suppl-prompt}). We therefore test two domains far from those benchmarks: overhead scenes from RESISC45~\cite{cheng2017remote} (45 classes; 18,900 / 6,300 / 6,300 training / validation / test images, TorchGeo's split) and skin conditions from Fitzpatrick17k-C~\cite{groh2021evaluating,abhishek2024investigating}, the cleaned version of Fitzpatrick17k (114 classes; 7,975 / 1,139 / 2,280 images, long-tailed with 14 to 374 training images per class).

\paragraph{Protocol.} We use DataDream's generator only: BOB's captioned prompts are not straightforward to extend to these domains. For each $K \in \{2, 5, 10\}$ (nested shots), we train a LoRA on the $K$ shots of the target dataset, on Stable Diffusion v2.1-base for RESISC45 and v1.5 for Fitzpatrick17k-C, with DataDream's class prompts as in \cref{tab:main}, and sample 500 images per class with guidance scale 2. The judge is Qwen2.5-VL-7B with our prompt and a question for the domain, and the selection is unchanged ($w = 4$, $N = 100$ of $M = 500$). Oracle selection uses the same VLM fine-tuned on the dataset's training and validation splits. The classifier is an ImageNet-pretrained ResNet-50, swept once per $K$, with three seeds.

\paragraph{Results.} Our selection improves on random selection at every $K$ in both domains (\cref{tab:suppl-niche}, left), by 1.8--2.4 points on RESISC45 and 0.6--2.0 on Fitzpatrick17k-C. On RESISC45, which the judge knows well (88.6\% zero-shot test accuracy, against 96.1\% for the oracle), our selection matches oracle selection within 0.6 points. On Fitzpatrick17k-C the judge classifies only 12.8\% of the test images (the oracle 42.9\%), yet our selection still closes 39\%, 71\% and 92\% of the gap between random and oracle selection at $K = 2$, 5 and 10: judging whether an image shows a named class is easier for the VLM than choosing that class among all others.

\paragraph{Domain-adapted starting points.} Starting the $K$-shot LoRAs from checkpoints closer to each domain does not help (\cref{tab:suppl-niche}, right). DiffusionSat~\cite{khanna2024diffusionsat}, trained on satellite imagery disjoint from RESISC45, is 1.1--2.4 points below SDv2.1-base with our selection. For Fitzpatrick17k-C, we fine-tuned SDv1.5 on the dermatology photographs of SCIN~\cite{ward2024scin}, excluding those similar to Fitzpatrick17k images; the fine-tune lost prompt adherence, returning nearly the same image for a seed whatever condition is named. Our selection still improves on random selection from both checkpoints, by 1.4--2.0 points from DiffusionSat and 0.1--1.6 from SCIN, whose images carry little class information to select on.

\begin{table}[!htb]
	\centering
	\small
	\setlength{\tabcolsep}{5pt}
	\begin{tabular}{@{}lcccccc@{}}
		\toprule
		& \multicolumn{3}{c}{generic checkpoint} & \multicolumn{3}{c}{domain-adapted checkpoint} \\
		\cmidrule(lr){2-4} \cmidrule(l{8pt}){5-7}
		Selection & $K = 2$ & $K = 5$ & $K = 10$ & $K = 2$ & $K = 5$ & $K = 10$ \\
		\midrule
		\multicolumn{7}{@{}l}{\textit{RESISC45: Stable Diffusion v2.1-base (left), DiffusionSat (right)}} \\
		\textit{real only} & \textit{52.71} & \textit{70.59} & \textit{79.04} & \textit{52.71} & \textit{70.59} & \textit{79.04} \\
		DataDream & 55.56 \std{0.54} & 72.26 \std{0.36} & 81.01 \std{0.43} & 53.56 \std{0.50} & 71.68 \std{0.19} & 79.32 \std{0.20} \\
		DataDream $+$ \ours & \textbf{57.96} \std{0.60} & \textbf{74.16} \std{0.45} & \textbf{82.85} \std{0.44} & \textbf{55.55} \std{0.09} & \textbf{73.10} \std{0.65} & \textbf{80.88} \std{0.33} \\
		\oraclerow \quad \textit{oracle selection} & \textit{57.70} \std{0.88} & \textit{74.71} \std{0.66} & \textit{82.94} \std{0.39} & \textit{56.84} \std{0.19} & \textit{73.89} \std{0.44} & \textit{81.35} \std{0.66} \\
		\textit{full real data} (18{,}900 images) & \multicolumn{6}{c}{\textit{96.16}} \\
		\midrule
		\multicolumn{7}{@{}l}{\textit{Fitzpatrick17k-C: Stable Diffusion v1.5 (left), SCIN-adapted Stable Diffusion v1.5 (right)}} \\
		\textit{real only} & \textit{8.50} & \textit{12.39} & \textit{16.58} & \textit{8.50} & \textit{12.39} & \textit{16.58} \\
		DataDream & 9.04 \std{0.55} & 14.27 \std{0.40} & 19.92 \std{0.56} & 8.67 \std{0.08} & 13.97 \std{0.77} & 20.27 \std{0.46} \\
		DataDream $+$ \ours & \textbf{9.62} \std{0.37} & \textbf{15.43} \std{0.85} & \textbf{21.94} \std{0.35} & \textbf{9.17} \std{0.92} & \textbf{15.54} \std{0.24} & \textbf{20.34} \std{0.17} \\
		\oraclerow \quad \textit{oracle selection} & \textit{10.52} \std{0.65} & \textit{15.90} \std{0.45} & \textit{22.11} \std{0.22} & \textit{8.76} \std{0.32} & \textit{15.71} \std{0.20} & \textit{21.16} \std{0.22} \\
		\textit{full real data} (7{,}975 images) & \multicolumn{6}{c}{\textit{45.93}} \\
		\bottomrule
	\end{tabular}
	\caption{\textbf{Niche domains.} Test top-1 (\%), ResNet-50, $N = 100$ of $M = 500$ images per class, mean $\pm$ s.d.\ over three seeds. The generator is a LoRA trained on the $K$ shots of each dataset, from a generic (left) or a domain-adapted (right) starting checkpoint. \textit{Real only} and \textit{full real data}: one run each. \textbf{Bold}: best practical row per column.}
	\label{tab:suppl-niche}
\end{table}

\FloatBarrier

\subsection{Statistical significance} \label{sec:suppl-statistical-sig}

\paragraph{Consistency across settings.} \Cref{tab:suppl-signtest} compares each generator with and without our selection, entry by entry, where an entry is one dataset, backbone, shot count and Stable Diffusion version. We report an exact two-sided sign test (ties dropped) and the mean difference with a 95\% bootstrap interval over the four datasets. In \cref{tab:main}, 90 of the 95 non-tied entries improve, as do the entries of each backbone and each shot count separately. The VLM classifiers improve in 22 of the 23 non-tied entries with 1 and 2 shots, but in only 8 of 12 with 5 and with 10 shots, where the test is inconclusive. Entries share datasets and pools, so these tests measure consistency across our settings rather than across independent experiments. Per entry, a Welch $t$-test over the three seeds is significant at 0.05 for 51 of the 96 entries of \cref{tab:main}, all of them gains.

\begin{table}[!htb]
	\centering
	\footnotesize
	\setlength{\tabcolsep}{3pt}
	\begin{tabular}{@{}lccc@{}}
		\toprule
		Entries & $+\,/\,{=}\,/\,-$ & sign test $p$ & mean $\Delta$ [95\% CI] \\
		\midrule
		\cref{tab:main}, all & 90 / 1 / 5 & $3 \cdot 10^{-21}$ & $+1.03$ [$+0.87$, $+1.20$] \\
		\quad ResNet-50 & 31 / 1 / 0 & $9 \cdot 10^{-10}$ & $+1.16$ [$+0.92$, $+1.42$] \\
		\quad CLIP ViT-B/16 & 28 / 0 / 4 & $2 \cdot 10^{-5}$ & $+0.75$ [$+0.36$, $+1.07$] \\
		\quad MAE ViT-B/16 & 31 / 0 / 1 & $2 \cdot 10^{-8}$ & $+1.19$ [$+1.08$, $+1.30$] \\
		\quad 5 shots & 46 / 0 / 2 & $8 \cdot 10^{-12}$ & $+1.25$ [$+0.95$, $+1.52$] \\
		\quad 10 shots & 44 / 1 / 3 & $3 \cdot 10^{-10}$ & $+0.81$ [$+0.75$, $+0.90$] \\
		Diff-II (\cref{tab:suppl-diffii}) & 34 / 1 / 13 & 0.003 & $+0.31$ [$+0.15$, $+0.54$] \\
		\midrule
		\cref{tab:vlm-cls}, all & 38 / 1 / 9 & $3 \cdot 10^{-5}$ & $+1.71$ [$+0.44$, $+3.49$] \\
		\quad 1 shot & 12 / 0 / 0 & $5 \cdot 10^{-4}$ & $+4.01$ [$+1.18$, $+7.14$] \\
		\quad 2 shots & 10 / 1 / 1 & 0.012 & $+2.15$ [$+0.04$, $+4.57$] \\
		\quad 5 shots & 8 / 0 / 4 & 0.39 & $+0.49$ [$-0.54$, $+1.53$] \\
		\quad 10 shots & 8 / 0 / 4 & 0.39 & $+0.18$ [$-0.10$, $+0.45$] \\
		\cref{tab:suppl-morevlms} & 26 / 0 / 6 & $5 \cdot 10^{-4}$ & $+1.39$ [$+0.38$, $+2.40$] \\
		\bottomrule
	\end{tabular}
	\caption{\textbf{Paired tests over the entries.} Per-dataset differences between each generator with and without our selection: improved / tied / dropped entries, exact two-sided sign test with ties dropped, and mean difference (points) with a 95\% bootstrap interval over the four datasets.}
	\label{tab:suppl-signtest}
\end{table}

\paragraph{Variance of random selection.} The training seeds change the classifier's initialization and data order but not the subset of synthetic images. To measure the variance due to the subset, we train BOB with Stable Diffusion v1.5 and ResNet-50 on four more random sets of 100 images per class, disjoint from the first and from each other (\cref{tab:suppl-subsetvar}). The choice of set moves the mean by at most 0.4 points, less than the training variance. Our selection is above all five random sets on every dataset with 5 shots, and with 10 shots on every dataset but Aircraft, where its gain in \cref{tab:main} (0.48 points) is within the variance of random selection.

\begin{table}[!htb]
	\centering
	\scriptsize
	\setlength{\tabcolsep}{4pt}
	\begin{tabular}{@{}l ccccc@{\hspace{8pt}}ccccc@{}}
		\toprule
		& \multicolumn{5}{c}{5 shots} & \multicolumn{5}{c}{10 shots} \\
		\cmidrule(lr){2-6} \cmidrule(l){7-11}
		Synthetic images & Aircraft & CUB & Cars & Pets & Mean & Aircraft & CUB & Cars & Pets & Mean \\
		\midrule
		random set 1 (\cref{tab:main}) & 59.32 & 70.25 & 89.04 & 87.44 & 76.51 & 72.66 & 79.18 & 91.87 & 88.67 & 83.10 \\
		random set 2 & 59.21 & 70.02 & 89.22 & 87.19 & 76.41 & \textbf{74.70} & 78.48 & 91.81 & 88.46 & 83.36 \\
		random set 3 & 59.67 & 69.47 & 88.38 & 87.23 & 76.19 & 72.85 & 78.93 & 91.94 & 89.02 & 83.18 \\
		random set 4 & 59.94 & 70.35 & 88.38 & 87.73 & 76.60 & 73.46 & 79.07 & 91.94 & 89.20 & 83.42 \\
		random set 5 & 59.82 & 69.99 & 88.69 & 87.74 & 76.56 & 73.35 & 79.05 & 92.03 & 89.23 & 83.42 \\
		\palerule
		random sets: mean $\pm$ s.d. & 59.59\,\std{0.32} & 70.02\,\std{0.34} & 88.74\,\std{0.38} & 87.47\,\std{0.26} & 76.45\,\std{0.16} & 73.40\,\std{0.80} & 78.94\,\std{0.27} & 91.92\,\std{0.08} & 88.92\,\std{0.34} & 83.30\,\std{0.15} \\
		\ours & \textbf{60.88} & \textbf{72.51} & \textbf{89.99} & \textbf{88.80} & \textbf{78.05} & 73.14 & \textbf{79.76} & \textbf{92.49} & \textbf{90.16} & \textbf{83.88} \\
		\bottomrule
	\end{tabular}
	\caption{\textbf{Variance of random selection.} Test top-1 (\%), ResNet-50, $K$ real shots plus 100 synthetic images per class from BOB's 500-image pool (Stable Diffusion v1.5), mean over three training seeds. The five random sets of 100 images per class are disjoint and together make up the pool. Set 1 is the random selection of \cref{tab:main}. \textit{Random sets}: mean and s.d.\ of the five set means. \textbf{Bold}: best per column.}
	\label{tab:suppl-subsetvar}
\end{table}

\paragraph{Bottom line.} The gains of \cref{tab:main}, and those of the VLM classifiers (\cref{tab:vlm-cls,tab:suppl-morevlms}) with 1 and 2 shots, are consistent across settings and exceed both the training variance and the variance of random selection. The gains on Diff-II (\cref{tab:suppl-diffii}) are smaller but consistent, with 34 of 47 non-tied entries improving; those of the VLM classifiers with 5 and 10 shots are not significant.

\subsubsection{Standard deviations} \label{sec:suppl-std}

The tables of the main paper report means over three training seeds. \Cref{tab:suppl-main-std-5,tab:suppl-main-std-10} repeat \cref{tab:main} with the standard deviations over the seeds, \cref{tab:suppl-abl-std} repeats the ablations of \cref{subsec:exp-ablations}, and \cref{tab:suppl-diffii-std-5,tab:suppl-diffii-std-10} repeat \cref{tab:suppl-diffii}; \cref{tab:suppl-pool,tab:suppl-trunc,tab:suppl-prompt,tab:suppl-objectives,tab:suppl-niche} report them directly. The VLM classifiers of \cref{tab:vlm-cls,tab:suppl-morevlms} are single training runs: fine-tuning a 7--12B VLM per dataset, shot count and training set is expensive, and single runs are common practice when fine-tuning VLMs for image classification~\cite{li2025think,zhang2024why}.

\begin{table}[!htb]
\centering
\scriptsize
\setlength{\tabcolsep}{2.2pt}
\begin{tabular}{@{}l cc cc cc cc cc@{}}
\toprule
 & \multicolumn{2}{c}{Aircraft} & \multicolumn{2}{c}{CUB} & \multicolumn{2}{c}{Cars} & \multicolumn{2}{c}{Pets} & \multicolumn{2}{c}{Mean} \\
\cmidrule(lr){2-3} \cmidrule(lr){4-5} \cmidrule(lr){6-7} \cmidrule(lr){8-9} \cmidrule(lr){10-11}
Method & SD 1.5 & SD 2.1 & SD 1.5 & SD 2.1 & SD 1.5 & SD 2.1 & SD 1.5 & SD 2.1 & SD 1.5 & SD 2.1 \\
\midrule
\multicolumn{11}{@{}l}{\textit{ResNet-50}} \\
\textit{real only} & \multicolumn{2}{c}{38.24} & \multicolumn{2}{c}{49.18} & \multicolumn{2}{c}{57.27} & \multicolumn{2}{c}{86.21} & \multicolumn{2}{c}{57.72} \\
DataDream & 53.86\,\std{0.42} & 54.36\,\std{0.52} & 65.40\,\std{0.34} & 67.52\,\std{0.60} & 85.38\,\std{0.15} & 86.70\,\std{0.29} & 86.33\,\std{1.15} & 86.35\,\std{0.82} & 72.75\,\std{0.13} & 73.73\,\std{0.14} \\
DataDream $+$ \ours & 55.77\,\std{0.34} & 54.59\,\std{1.28} & 67.89\,\std{0.33} & 69.68\,\std{0.32} & 87.70\,\std{0.22} & 88.47\,\std{0.12} & 86.70\,\std{1.13} & 86.63\,\std{0.87} & 74.51\,\std{0.15} & 74.84\,\std{0.46} \\
\quad\textit{oracle selection} & 56.12\,\std{0.29} & 55.89\,\std{0.45} & 69.10\,\std{0.32} & 71.04\,\std{0.23} & 88.51\,\std{0.33} & 88.80\,\std{0.40} & 87.28\,\std{0.53} & 86.36\,\std{1.22} & 75.25\,\std{0.18} & 75.52\,\std{0.33} \\
BOB & 59.32\,\std{0.74} & 59.10\,\std{0.19} & 70.25\,\std{0.44} & 71.49\,\std{0.44} & 89.04\,\std{0.14} & 89.25\,\std{0.16} & 87.44\,\std{0.73} & 87.20\,\std{0.89} & 76.51\,\std{0.39} & 76.76\,\std{0.22} \\
BOB $+$ \ours & 60.88\,\std{0.45} & 60.32\,\std{0.91} & 72.51\,\std{0.57} & 73.16\,\std{0.40} & 89.99\,\std{0.16} & 90.26\,\std{0.16} & 88.80\,\std{0.57} & 88.66\,\std{0.14} & 78.05\,\std{0.31} & 78.10\,\std{0.31} \\
\quad\textit{oracle selection} & 62.92\,\std{0.41} & 61.02\,\std{0.32} & 73.72\,\std{0.21} & 74.67\,\std{0.68} & 90.56\,\std{0.13} & 90.91\,\std{0.58} & 88.27\,\std{1.17} & 89.09\,\std{0.52} & 78.87\,\std{0.27} & 78.92\,\std{0.13} \\
\midrule
\multicolumn{11}{@{}l}{\textit{CLIP ViT-B/16}} \\
\textit{real only} & \multicolumn{2}{c}{41.67} & \multicolumn{2}{c}{67.97} & \multicolumn{2}{c}{79.87} & \multicolumn{2}{c}{92.81} & \multicolumn{2}{c}{70.58} \\
DataDream & 51.41\,\std{0.52} & 51.21\,\std{0.50} & 70.67\,\std{0.61} & 71.65\,\std{0.70} & 84.70\,\std{0.50} & 84.67\,\std{0.21} & 91.84\,\std{0.21} & 91.97\,\std{0.42} & 74.66\,\std{0.20} & 74.88\,\std{0.35} \\
DataDream $+$ \ours & 53.03\,\std{0.32} & 50.63\,\std{0.64} & 72.08\,\std{0.50} & 72.24\,\std{0.48} & 85.86\,\std{0.44} & 86.12\,\std{0.17} & 92.29\,\std{0.29} & 92.09\,\std{0.20} & 75.82\,\std{0.17} & 75.27\,\std{0.28} \\
\quad\textit{oracle selection} & 53.85\,\std{0.93} & 51.91\,\std{0.38} & 71.88\,\std{1.47} & 73.12\,\std{0.21} & 87.20\,\std{0.14} & 86.77\,\std{0.54} & 92.10\,\std{0.28} & 91.48\,\std{0.35} & 76.26\,\std{0.61} & 75.82\,\std{0.32} \\
BOB & 56.72\,\std{0.44} & 56.23\,\std{0.31} & 75.15\,\std{0.19} & 75.94\,\std{0.41} & 88.39\,\std{0.18} & 88.71\,\std{0.50} & 92.46\,\std{0.38} & 92.58\,\std{0.32} & 78.18\,\std{0.16} & 78.37\,\std{0.10} \\
BOB $+$ \ours & 58.09\,\std{0.43} & 57.56\,\std{0.54} & 76.51\,\std{0.38} & 77.12\,\std{0.82} & 88.75\,\std{0.17} & 89.38\,\std{0.31} & 92.28\,\std{0.16} & 92.72\,\std{0.45} & 78.90\,\std{0.02} & 79.19\,\std{0.22} \\
\quad\textit{oracle selection} & 59.99\,\std{0.23} & 59.76\,\std{0.42} & 77.04\,\std{0.25} & 78.08\,\std{0.22} & 89.59\,\std{0.13} & 89.88\,\std{0.38} & 92.32\,\std{0.21} & 92.87\,\std{0.24} & 79.73\,\std{0.10} & 80.15\,\std{0.19} \\
\midrule
\multicolumn{11}{@{}l}{\textit{MAE ViT-B/16}} \\
\textit{real only} & \multicolumn{2}{c}{40.56} & \multicolumn{2}{c}{38.26} & \multicolumn{2}{c}{52.22} & \multicolumn{2}{c}{77.13} & \multicolumn{2}{c}{52.05} \\
DataDream & 56.72\,\std{0.88} & 53.78\,\std{0.34} & 67.10\,\std{0.03} & 65.97\,\std{0.41} & 85.76\,\std{0.15} & 86.44\,\std{0.24} & 81.97\,\std{0.25} & 78.93\,\std{0.60} & 72.89\,\std{0.26} & 71.28\,\std{0.28} \\
DataDream $+$ \ours & 59.26\,\std{0.34} & 56.00\,\std{0.42} & 68.93\,\std{0.24} & 66.86\,\std{0.36} & 87.75\,\std{0.21} & 88.56\,\std{0.07} & 83.55\,\std{0.28} & 80.10\,\std{1.20} & 74.87\,\std{0.25} & 72.88\,\std{0.27} \\
\quad\textit{oracle selection} & 59.38\,\std{0.33} & 56.49\,\std{0.73} & 69.32\,\std{0.35} & 67.26\,\std{0.45} & 87.89\,\std{0.22} & 88.83\,\std{0.21} & 83.27\,\std{0.33} & 80.31\,\std{0.52} & 74.96\,\std{0.18} & 73.22\,\std{0.23} \\
BOB & 62.03\,\std{0.71} & 61.58\,\std{0.33} & 71.32\,\std{0.51} & 71.06\,\std{0.40} & 88.03\,\std{0.16} & 89.19\,\std{0.20} & 86.58\,\std{0.28} & 86.52\,\std{0.23} & 76.99\,\std{0.13} & 77.09\,\std{0.04} \\
BOB $+$ \ours & 63.07\,\std{0.44} & 62.48\,\std{1.05} & 73.37\,\std{0.36} & 72.37\,\std{0.57} & 89.01\,\std{0.15} & 90.08\,\std{0.27} & 88.48\,\std{0.20} & 87.84\,\std{0.29} & 78.48\,\std{0.14} & 78.19\,\std{0.07} \\
\quad\textit{oracle selection} & 63.84\,\std{1.09} & 63.54\,\std{1.01} & 74.25\,\std{0.77} & 73.08\,\std{0.48} & 89.84\,\std{0.25} & 90.42\,\std{0.21} & 88.29\,\std{0.53} & 88.59\,\std{0.18} & 79.05\,\std{0.29} & 78.91\,\std{0.23} \\
\bottomrule
\end{tabular}
\caption{\textbf{\Cref{tab:main} of the main paper with standard deviations, 5 real shots.} Test top-1 (\%), mean $\pm$ s.d.\ over three training seeds; the \emph{Mean} s.d.\ is that of the per-seed means over the four datasets. \textit{Real only} is a single run.}
\label{tab:suppl-main-std-5}
\end{table}

\begin{table}[!htb]
\centering
\scriptsize
\setlength{\tabcolsep}{2.2pt}
\begin{tabular}{@{}l cc cc cc cc cc@{}}
\toprule
 & \multicolumn{2}{c}{Aircraft} & \multicolumn{2}{c}{CUB} & \multicolumn{2}{c}{Cars} & \multicolumn{2}{c}{Pets} & \multicolumn{2}{c}{Mean} \\
\cmidrule(lr){2-3} \cmidrule(lr){4-5} \cmidrule(lr){6-7} \cmidrule(lr){8-9} \cmidrule(lr){10-11}
Method & SD 1.5 & SD 2.1 & SD 1.5 & SD 2.1 & SD 1.5 & SD 2.1 & SD 1.5 & SD 2.1 & SD 1.5 & SD 2.1 \\
\midrule
\multicolumn{11}{@{}l}{\textit{ResNet-50}} \\
\textit{real only} & \multicolumn{2}{c}{54.41} & \multicolumn{2}{c}{65.35} & \multicolumn{2}{c}{80.14} & \multicolumn{2}{c}{89.28} & \multicolumn{2}{c}{72.29} \\
DataDream & 69.72\,\std{0.61} & 69.39\,\std{0.30} & 76.41\,\std{0.46} & 77.73\,\std{0.37} & 90.71\,\std{0.11} & 91.03\,\std{0.35} & 88.66\,\std{0.34} & 87.95\,\std{1.67} & 81.37\,\std{0.04} & 81.52\,\std{0.50} \\
DataDream $+$ \ours & 69.72\,\std{0.71} & 70.19\,\std{0.33} & 77.93\,\std{0.25} & 78.48\,\std{0.75} & 91.98\,\std{0.31} & 92.11\,\std{0.29} & 89.36\,\std{0.62} & 88.35\,\std{1.18} & 82.25\,\std{0.15} & 82.28\,\std{0.15} \\
\quad\textit{oracle selection} & 69.96\,\std{0.65} & 70.53\,\std{0.12} & 79.07\,\std{0.13} & 79.66\,\std{0.48} & 92.34\,\std{0.15} & 92.38\,\std{0.21} & 88.94\,\std{0.44} & 88.69\,\std{0.69} & 82.58\,\std{0.09} & 82.82\,\std{0.11} \\
BOB & 72.66\,\std{0.30} & 73.10\,\std{0.31} & 79.18\,\std{0.26} & 78.82\,\std{0.32} & 91.87\,\std{0.18} & 92.46\,\std{0.39} & 88.67\,\std{0.34} & 88.75\,\std{0.06} & 83.10\,\std{0.17} & 83.28\,\std{0.15} \\
BOB $+$ \ours & 73.14\,\std{0.02} & 74.53\,\std{0.93} & 79.76\,\std{0.11} & 79.98\,\std{0.19} & 92.49\,\std{0.54} & 93.25\,\std{0.10} & 90.16\,\std{0.57} & 89.79\,\std{0.59} & 83.88\,\std{0.19} & 84.39\,\std{0.12} \\
\quad\textit{oracle selection} & 74.01\,\std{0.30} & 74.00\,\std{0.25} & 80.99\,\std{0.25} & 81.01\,\std{0.52} & 92.81\,\std{0.13} & 93.42\,\std{0.13} & 89.23\,\std{0.29} & 90.08\,\std{0.48} & 84.26\,\std{0.12} & 84.63\,\std{0.05} \\
\midrule
\multicolumn{11}{@{}l}{\textit{CLIP ViT-B/16}} \\
\textit{real only} & \multicolumn{2}{c}{54.85} & \multicolumn{2}{c}{72.49} & \multicolumn{2}{c}{83.69} & \multicolumn{2}{c}{93.29} & \multicolumn{2}{c}{76.08} \\
DataDream & 64.52\,\std{0.43} & 65.49\,\std{0.53} & 78.39\,\std{0.29} & 78.19\,\std{0.42} & 90.12\,\std{0.25} & 90.11\,\std{0.17} & 93.51\,\std{0.14} & 92.43\,\std{0.99} & 81.64\,\std{0.07} & 81.55\,\std{0.26} \\
DataDream $+$ \ours & 65.87\,\std{0.55} & 65.23\,\std{0.61} & 78.90\,\std{0.23} & 79.61\,\std{0.17} & 91.15\,\std{0.11} & 91.08\,\std{0.03} & 93.42\,\std{0.14} & 93.13\,\std{0.28} & 82.34\,\std{0.17} & 82.26\,\std{0.14} \\
\quad\textit{oracle selection} & 66.47\,\std{0.70} & 66.43\,\std{0.90} & 79.99\,\std{0.46} & 79.99\,\std{0.69} & 91.06\,\std{0.12} & 91.12\,\std{0.16} & 93.33\,\std{0.10} & 93.25\,\std{0.25} & 82.71\,\std{0.18} & 82.70\,\std{0.16} \\
BOB & 69.53\,\std{0.43} & 67.75\,\std{0.71} & 80.95\,\std{0.09} & 80.05\,\std{0.55} & 91.45\,\std{0.13} & 91.88\,\std{0.10} & 93.22\,\std{0.04} & 92.78\,\std{0.75} & 83.79\,\std{0.10} & 83.11\,\std{0.36} \\
BOB $+$ \ours & 69.87\,\std{0.43} & 69.04\,\std{0.72} & 82.15\,\std{0.11} & 81.65\,\std{0.35} & 91.68\,\std{0.40} & 92.51\,\std{0.24} & 93.39\,\std{0.04} & 93.15\,\std{0.43} & 84.27\,\std{0.10} & 84.09\,\std{0.22} \\
\quad\textit{oracle selection} & 70.45\,\std{0.41} & 70.79\,\std{0.68} & 82.66\,\std{0.66} & 82.72\,\std{0.25} & 92.24\,\std{0.22} & 92.44\,\std{0.04} & 93.36\,\std{0.25} & 93.28\,\std{0.08} & 84.68\,\std{0.11} & 84.81\,\std{0.11} \\
\midrule
\multicolumn{11}{@{}l}{\textit{MAE ViT-B/16}} \\
\textit{real only} & \multicolumn{2}{c}{58.78} & \multicolumn{2}{c}{64.41} & \multicolumn{2}{c}{81.25} & \multicolumn{2}{c}{84.60} & \multicolumn{2}{c}{72.26} \\
DataDream & 71.29\,\std{0.48} & 70.59\,\std{0.63} & 79.43\,\std{0.11} & 80.28\,\std{0.37} & 91.75\,\std{0.21} & 92.34\,\std{0.23} & 85.15\,\std{1.15} & 85.75\,\std{0.40} & 81.91\,\std{0.46} & 82.24\,\std{0.23} \\
DataDream $+$ \ours & 72.19\,\std{0.66} & 72.05\,\std{0.09} & 80.03\,\std{0.36} & 80.48\,\std{0.23} & 92.85\,\std{0.03} & 92.87\,\std{0.19} & 86.66\,\std{0.25} & 86.35\,\std{0.35} & 82.93\,\std{0.29} & 82.94\,\std{0.06} \\
\quad\textit{oracle selection} & 72.81\,\std{0.42} & 72.10\,\std{0.60} & 80.80\,\std{0.30} & 81.18\,\std{0.41} & 92.89\,\std{0.06} & 92.97\,\std{0.04} & 85.57\,\std{1.42} & 85.89\,\std{0.26} & 83.02\,\std{0.46} & 83.03\,\std{0.32} \\
BOB & 75.55\,\std{0.26} & 74.18\,\std{0.71} & 81.77\,\std{0.13} & 81.24\,\std{0.82} & 92.67\,\std{0.17} & 93.39\,\std{0.13} & 87.41\,\std{0.49} & 89.31\,\std{0.29} & 84.35\,\std{0.17} & 84.53\,\std{0.15} \\
BOB $+$ \ours & 75.12\,\std{0.89} & 75.60\,\std{0.18} & 82.43\,\std{0.19} & 82.25\,\std{0.44} & 93.38\,\std{0.21} & 93.86\,\std{0.03} & 89.47\,\std{0.38} & 89.89\,\std{0.27} & 85.10\,\std{0.15} & 85.40\,\std{0.12} \\
\quad\textit{oracle selection} & 76.53\,\std{0.69} & 76.10\,\std{0.54} & 82.55\,\std{0.36} & 82.69\,\std{0.19} & 93.43\,\std{0.12} & 93.79\,\std{0.26} & 89.53\,\std{0.28} & 90.11\,\std{0.26} & 85.51\,\std{0.13} & 85.67\,\std{0.30} \\
\bottomrule
\end{tabular}
\caption{\textbf{\Cref{tab:main} of the main paper with standard deviations, 10 real shots.} Test top-1 (\%), mean $\pm$ s.d.\ over three training seeds; the \emph{Mean} s.d.\ is that of the per-seed means over the four datasets. \textit{Real only} is a single run.}
\label{tab:suppl-main-std-10}
\end{table}

\begin{table}[!htb]
	\centering
	\footnotesize
	\setlength{\tabcolsep}{1.0pt}
	\begin{tabular}{@{}lccccc@{}}
			\toprule
			Selection & Aircraft & CUB & Cars & Pets & Mean \\
			\midrule
			random selection     & 59.32 \std{0.74} & 70.25 \std{0.44} & 89.04 \std{0.14} & 87.44 \std{0.73} & 76.51 \\
			diversity only   & 58.59 \std{0.50} & 69.58 \std{0.13} & 89.69 \std{0.05} & 87.57 \std{0.91} & 76.36 \\
			correctness only & 60.30 \std{0.72} & 71.90 \std{0.20} & 87.92 \std{0.29} & 87.55 \std{0.60} & 76.92 \\
			\palerule
			\ours            & \textbf{60.88} \std{0.45} & \textbf{72.51} \std{0.57} & \textbf{89.99} \std{0.16} & \textbf{88.80} \std{0.57} & \textbf{78.05} \\
			\bottomrule
		\end{tabular}\\[4pt]
	\begin{tabular}{@{}lccccc@{}}
			\toprule
			Scorer of $p$ & Aircraft & CUB & Cars & Pets & Mean \\
			\midrule
			\multicolumn{6}{@{}l}{\textit{5 real shots}} \\
			random selection           & 59.32 \std{0.74} & 70.25 \std{0.44} & 89.04 \std{0.14} & 87.44 \std{0.73} & 76.51 \\
			$K$-shot classifier    & 53.69 \std{0.23} & 66.60 \std{0.27} & 82.95 \std{0.16} & 86.62 \std{0.21} & 72.47 \\
			CLIP zero-shot         & 59.62 \std{0.60} & 72.02 \std{0.17} & 88.95 \std{0.18} & 88.78 \std{0.13} & 77.34 \\
			\palerule
			VLM judge: Gemma~3 12B & 60.85 \std{0.86} & 71.35 \std{0.33} & 88.76 \std{0.35} & 87.23 \std{0.77} & 77.05 \\
			VLM judge: Gemma, no in-context & 59.40 \std{0.71} & 70.40 \std{0.48} & 89.27 \std{0.10} & 87.31 \std{1.11} & 76.60 \\
			VLM judge: Qwen, no in-context & 60.55 \std{1.18} & 72.29 \std{0.33} & 89.51 \std{0.33} & 88.07 \std{0.52} & 77.61 \\
			VLM judge: Qwen (\ours) & \textbf{60.88} \std{0.45} & \textbf{72.51} \std{0.57} & \textbf{89.99} \std{0.16} & \textbf{88.80} \std{0.57} & \textbf{78.05} \\
			\midrule
			\multicolumn{6}{@{}l}{\textit{10 real shots}} \\
			random selection           & 72.66 \std{0.30} & 79.18 \std{0.26} & 91.87 \std{0.18} & 88.67 \std{0.34} & 83.10 \\
			$K$-shot classifier    & 67.29 \std{0.72} & 77.72 \std{0.07} & 90.30 \std{0.14} & 88.74 \std{0.94} & 81.01 \\
			CLIP zero-shot         & 72.18 \std{0.54} & 79.63 \std{0.29} & 91.91 \std{0.36} & 89.36 \std{0.78} & 83.27 \\
			\palerule
			VLM judge: Gemma~3 12B & 72.89 \std{0.64} & 79.62 \std{0.10} & 92.10 \std{0.08} & 89.64 \std{0.76} & 83.56 \\
			VLM judge: Gemma, no in-context & 73.12 \std{0.16} & 79.12 \std{0.71} & 92.26 \std{0.20} & 89.09 \std{0.68} & 83.39 \\
			VLM judge: Qwen, no in-context & \textbf{73.18} \std{0.16} & 79.37 \std{0.22} & \textbf{92.57} \std{0.20} & 89.64 \std{0.63} & 83.69 \\
			VLM judge: Qwen (\ours) & 73.14 \std{0.02} & \textbf{79.76} \std{0.11} & 92.49 \std{0.54} & \textbf{90.16} \std{0.57} & \textbf{83.88} \\
			\bottomrule
		\end{tabular}
	\caption{\textbf{The ablations of \cref{subsec:exp-ablations} with standard deviations.} Top: \cref{tab:abl-sel}. Bottom: \cref{tab:abl-scorer} of the main paper (5 shots) and \cref{tab:suppl-scorer2and10} (10 shots), soft filters. Test top-1 (\%), mean $\pm$ s.d.\ over three seeds.}
	\label{tab:suppl-abl-std}
\end{table}

\begin{table}[!htb]
\centering
\scriptsize
\setlength{\tabcolsep}{2.2pt}
\begin{tabular}{@{}l cc cc cc cc cc@{}}
\toprule
 & \multicolumn{2}{c}{Aircraft} & \multicolumn{2}{c}{CUB} & \multicolumn{2}{c}{Cars} & \multicolumn{2}{c}{Pets} & \multicolumn{2}{c}{Mean} \\
\cmidrule(lr){2-3} \cmidrule(lr){4-5} \cmidrule(lr){6-7} \cmidrule(lr){8-9} \cmidrule(lr){10-11}
Method & SD 1.5 & SD 2.1 & SD 1.5 & SD 2.1 & SD 1.5 & SD 2.1 & SD 1.5 & SD 2.1 & SD 1.5 & SD 2.1 \\
\midrule
\multicolumn{11}{@{}l}{\textit{ResNet-50}} \\
\textit{real only} & \multicolumn{2}{c}{38.24} & \multicolumn{2}{c}{49.18} & \multicolumn{2}{c}{57.27} & \multicolumn{2}{c}{86.21} & \multicolumn{2}{c}{57.72} \\
Diff-II & 51.35\,\std{0.07} & 59.64\,\std{0.32} & 62.92\,\std{0.54} & 67.06\,\std{0.35} & 82.32\,\std{0.18} & 85.26\,\std{0.09} & 88.41\,\std{0.97} & 86.78\,\std{0.46} & 71.25\,\std{0.38} & 74.68\,\std{0.17} \\
Diff-II $+$ \ours & 51.45\,\std{0.20} & 60.02\,\std{0.52} & 63.86\,\std{0.64} & 67.79\,\std{0.27} & 82.84\,\std{0.37} & 85.26\,\std{0.47} & 87.99\,\std{0.25} & 85.97\,\std{1.59} & 71.54\,\std{0.18} & 74.76\,\std{0.47} \\
\quad\textit{oracle selection} & 52.17\,\std{0.83} & 59.80\,\std{0.37} & 64.79\,\std{0.34} & 68.03\,\std{0.54} & 83.47\,\std{0.22} & 85.93\,\std{0.38} & 89.24\,\std{0.54} & 85.63\,\std{1.44} & 72.42\,\std{0.31} & 74.85\,\std{0.34} \\
\midrule
\multicolumn{11}{@{}l}{\textit{CLIP ViT-B/16}} \\
\textit{real only} & \multicolumn{2}{c}{41.67} & \multicolumn{2}{c}{67.97} & \multicolumn{2}{c}{79.87} & \multicolumn{2}{c}{92.81} & \multicolumn{2}{c}{70.58} \\
Diff-II & 47.81\,\std{0.62} & 51.42\,\std{0.38} & 70.98\,\std{0.41} & 72.48\,\std{0.57} & 82.53\,\std{0.97} & 83.63\,\std{0.35} & 92.77\,\std{0.40} & 92.15\,\std{0.57} & 73.52\,\std{0.43} & 74.92\,\std{0.10} \\
Diff-II $+$ \ours & 49.75\,\std{0.80} & 52.22\,\std{0.72} & 71.99\,\std{0.19} & 72.29\,\std{0.72} & 83.12\,\std{0.50} & 83.80\,\std{0.48} & 92.60\,\std{0.66} & 92.02\,\std{0.07} & 74.36\,\std{0.17} & 75.08\,\std{0.13} \\
\quad\textit{oracle selection} & 49.82\,\std{1.25} & 53.21\,\std{0.59} & 72.25\,\std{0.67} & 72.83\,\std{0.30} & 84.02\,\std{0.40} & 84.56\,\std{0.45} & 93.12\,\std{0.44} & 92.07\,\std{0.11} & 74.80\,\std{0.32} & 75.67\,\std{0.33} \\
\midrule
\multicolumn{11}{@{}l}{\textit{MAE ViT-B/16}} \\
\textit{real only} & \multicolumn{2}{c}{40.56} & \multicolumn{2}{c}{38.26} & \multicolumn{2}{c}{52.22} & \multicolumn{2}{c}{77.13} & \multicolumn{2}{c}{52.05} \\
Diff-II & 55.11\,\std{0.38} & 58.40\,\std{0.54} & 65.68\,\std{0.29} & 65.33\,\std{0.69} & 82.21\,\std{0.12} & 84.35\,\std{0.54} & 88.32\,\std{0.44} & 79.60\,\std{0.69} & 72.83\,\std{0.11} & 71.92\,\std{0.05} \\
Diff-II $+$ \ours & 54.80\,\std{0.43} & 58.50\,\std{0.95} & 67.13\,\std{0.62} & 65.93\,\std{0.51} & 82.43\,\std{0.41} & 84.70\,\std{0.12} & 87.85\,\std{0.39} & 79.58\,\std{1.05} & 73.05\,\std{0.24} & 72.18\,\std{0.19} \\
\quad\textit{oracle selection} & 56.37\,\std{0.50} & 58.78\,\std{0.37} & 67.90\,\std{0.13} & 65.26\,\std{1.46} & 83.20\,\std{0.29} & 85.16\,\std{0.45} & 88.46\,\std{0.33} & 80.39\,\std{1.47} & 73.98\,\std{0.10} & 72.40\,\std{0.49} \\
\bottomrule
\end{tabular}
\caption{\textbf{\Cref{tab:suppl-diffii} with standard deviations, 5 real shots.} Test top-1 (\%), mean $\pm$ s.d.\ over three training seeds; the \emph{Mean} s.d.\ is that of the per-seed means over the four datasets. \textit{Real only} is a single run.}
\label{tab:suppl-diffii-std-5}
\end{table}

\begin{table}[!htb]
\centering
\scriptsize
\setlength{\tabcolsep}{2.2pt}
\begin{tabular}{@{}l cc cc cc cc cc@{}}
\toprule
 & \multicolumn{2}{c}{Aircraft} & \multicolumn{2}{c}{CUB} & \multicolumn{2}{c}{Cars} & \multicolumn{2}{c}{Pets} & \multicolumn{2}{c}{Mean} \\
\cmidrule(lr){2-3} \cmidrule(lr){4-5} \cmidrule(lr){6-7} \cmidrule(lr){8-9} \cmidrule(lr){10-11}
Method & SD 1.5 & SD 2.1 & SD 1.5 & SD 2.1 & SD 1.5 & SD 2.1 & SD 1.5 & SD 2.1 & SD 1.5 & SD 2.1 \\
\midrule
\multicolumn{11}{@{}l}{\textit{ResNet-50}} \\
\textit{real only} & \multicolumn{2}{c}{54.41} & \multicolumn{2}{c}{65.35} & \multicolumn{2}{c}{80.14} & \multicolumn{2}{c}{89.28} & \multicolumn{2}{c}{72.29} \\
Diff-II & 62.83\,\std{0.97} & 68.63\,\std{0.86} & 72.38\,\std{0.35} & 75.17\,\std{0.24} & 89.35\,\std{0.07} & 90.18\,\std{0.16} & 88.79\,\std{1.08} & 88.34\,\std{0.51} & 78.34\,\std{0.56} & 80.58\,\std{0.40} \\
Diff-II $+$ \ours & 63.53\,\std{0.27} & 67.73\,\std{0.35} & 73.04\,\std{0.59} & 75.55\,\std{0.37} & 89.54\,\std{0.14} & 90.69\,\std{0.20} & 89.76\,\std{0.47} & 88.35\,\std{0.65} & 78.97\,\std{0.22} & 80.58\,\std{0.21} \\
\quad\textit{oracle selection} & 63.76\,\std{0.28} & 68.23\,\std{0.91} & 73.93\,\std{0.20} & 76.60\,\std{0.11} & 89.83\,\std{0.32} & 91.00\,\std{0.44} & 89.82\,\std{0.30} & 88.12\,\std{1.38} & 79.34\,\std{0.17} & 80.99\,\std{0.19} \\
\midrule
\multicolumn{11}{@{}l}{\textit{CLIP ViT-B/16}} \\
\textit{real only} & \multicolumn{2}{c}{54.85} & \multicolumn{2}{c}{72.49} & \multicolumn{2}{c}{83.69} & \multicolumn{2}{c}{93.29} & \multicolumn{2}{c}{76.08} \\
Diff-II & 60.58\,\std{0.63} & 63.95\,\std{0.61} & 75.85\,\std{0.48} & 77.52\,\std{0.43} & 88.55\,\std{0.34} & 88.78\,\std{0.41} & 93.63\,\std{0.35} & 91.62\,\std{0.61} & 79.65\,\std{0.17} & 80.47\,\std{0.08} \\
Diff-II $+$ \ours & 60.62\,\std{0.74} & 63.87\,\std{0.26} & 76.77\,\std{0.88} & 78.02\,\std{0.26} & 88.81\,\std{0.16} & 89.56\,\std{0.20} & 93.58\,\std{0.23} & 92.95\,\std{0.25} & 79.94\,\std{0.10} & 81.10\,\std{0.10} \\
\quad\textit{oracle selection} & 61.80\,\std{0.13} & 63.56\,\std{0.96} & 76.99\,\std{0.21} & 78.21\,\std{0.43} & 89.50\,\std{0.08} & 89.96\,\std{0.13} & 93.56\,\std{0.33} & 93.02\,\std{0.47} & 80.46\,\std{0.07} & 81.19\,\std{0.22} \\
\midrule
\multicolumn{11}{@{}l}{\textit{MAE ViT-B/16}} \\
\textit{real only} & \multicolumn{2}{c}{58.78} & \multicolumn{2}{c}{64.41} & \multicolumn{2}{c}{81.25} & \multicolumn{2}{c}{84.60} & \multicolumn{2}{c}{72.26} \\
Diff-II & 65.90\,\std{0.12} & 70.85\,\std{0.41} & 76.47\,\std{0.64} & 79.38\,\std{0.15} & 90.38\,\std{0.38} & 91.47\,\std{0.39} & 87.93\,\std{0.31} & 83.96\,\std{0.61} & 80.17\,\std{0.25} & 81.41\,\std{0.10} \\
Diff-II $+$ \ours & 65.92\,\std{0.21} & 70.36\,\std{0.44} & 77.33\,\std{0.55} & 79.47\,\std{0.47} & 90.64\,\std{0.26} & 91.17\,\std{0.23} & 88.01\,\std{0.56} & 84.92\,\std{0.82} & 80.48\,\std{0.09} & 81.48\,\std{0.18} \\
\quad\textit{oracle selection} & 66.21\,\std{0.17} & 70.71\,\std{0.20} & 78.03\,\std{0.11} & 79.64\,\std{0.20} & 90.88\,\std{0.19} & 91.78\,\std{0.11} & 87.65\,\std{1.19} & 83.44\,\std{0.18} & 80.69\,\std{0.27} & 81.39\,\std{0.01} \\
\bottomrule
\end{tabular}
\caption{\textbf{\Cref{tab:suppl-diffii} with standard deviations, 10 real shots.} Test top-1 (\%), mean $\pm$ s.d.\ over three training seeds; the \emph{Mean} s.d.\ is that of the per-seed means over the four datasets. \textit{Real only} is a single run.}
\label{tab:suppl-diffii-std-10}
\end{table}

\FloatBarrier
\section{Implementation details} \label{sec:suppl-impl}

This section gives the recipes behind every number in the paper, for the generators
(\cref{sec:suppl-gen}), the downstream classifiers of \cref{tab:main}
(\cref{sec:suppl-clf}) and the VLM classifiers of \cref{tab:vlm-cls}
(\cref{sec:suppl-vlmcls}). We build on the public code of
BOB~\citep{yang2026beyond} and
DataDream~\citep{kim2024datadream}.

\FloatBarrier
\subsection{Generators} \label{sec:suppl-gen}

BOB and DataDream share one fine-tuning script, BOB's, and one LoRA recipe; they differ only
in the captions used for fine-tuning and the prompts used for sampling
(\cref{tab:suppl-gen}). We fine-tune both ourselves, on Stable Diffusion v1.5 and v2.1, on
the $K$ shots of each dataset. BOB's captions pair the class name with a background and a
pose described for each shot, and its sampling prompts draw the (background, pose) pair at
random from the captions of the whole dataset. DataDream uses a single class prompt, kept
verbatim from its code, with BOB's domain word for CUB, which DataDream does not cover.

\begin{table}[!htb]
	\centering
	\small
	\setlength{\tabcolsep}{3pt}
	\renewcommand{\arraystretch}{1.2}
	\begin{tabular}{@{}l >{\raggedright\arraybackslash}p{0.43\linewidth} >{\raggedright\arraybackslash}p{0.3\linewidth}@{}}
		\toprule
		& BOB & DataDream \\
		\midrule
		\multicolumn{3}{@{}l}{\textit{Fine-tuning (shared)}} \\
		base model & \multicolumn{2}{l}{SD v1.5 / v2.1-base, trained by us on the $K$ shots} \\
		adapters & \multicolumn{2}{l}{LoRA $r = \alpha = 16$, U-Net and text-encoder attention} \\
		optimizer & \multicolumn{2}{l}{AdamW, lr $10^{-4}$, wd $10^{-2}$, cosine, 100 warm-up steps} \\
		schedule & \multicolumn{2}{l}{400 epochs, batch 80, grad.\ norm 1, fp32, seed 42} \\
		resolution & \multicolumn{2}{l}{512, random crop, no flip} \\
		\midrule
		\multicolumn{3}{@{}l}{\textit{Sampling (shared)}} \\
		sampler & \multicolumn{2}{l}{PNDM, 50 steps, guidance 2, fp16; 500 images per class} \\
		\midrule
		\multicolumn{3}{@{}l}{\textit{Differences}} \\
		caption & ``a(n) \{bird\} photo of a \textless class\textgreater{} in the \textless background\textgreater{} background with the \textless pose\textgreater{} pose'' & ``a \{bird\} photo of a \textless class\textgreater'' \\
		prompt & caption template, (background, pose) drawn from the dataset's captions & the caption \\
		seed & 42 at each class & $42 + i$ for image $i$ \\
		\bottomrule
	\end{tabular}
	\caption{\textbf{Generator recipes.} \{bird\}: the domain word of each dataset
	(aircraft, car, bird, pet). SD v2.1 uses the v1.5 recipe unchanged.}
	\label{tab:suppl-gen}
\end{table}

\FloatBarrier
\subsection{Downstream classifiers} \label{sec:suppl-clf}

The classifier recipe is BOB's, unchanged, in every arm of \cref{tab:main}
(\cref{tab:suppl-clf}). It is restated here because our selection stage is inserted
before it and must not be confused with it. Each run trains on the $K$ real shots plus the
$N$ synthetic images jointly, with the loss split by provenance,
\begin{equation}
\mathcal{L} \;=\; \beta_r\,\mathrm{CE}(\text{real}) \;+\; (1-\beta_r)\,\mathrm{CE}(\text{synthetic}),
\label{eq:clfloss}
\end{equation}
computed within each batch. Batches are drawn from one shuffled set of the $N$ synthetic
images per class and the $K$ shots repeated to $N$ per class, so both halves contribute
equally. Without this oversampling a 5-shot real-only baseline is starved by
20--40$\times$ relative to the synthetic arms and reads 7--29 points low; every
\textit{real only} row in this paper is the oversampled variant. CutMix and MixUp are
applied \emph{separately} within the real and the synthetic half, so the two provenances
are never mixed into one image.

The hyper-parameters of each dataset, shot count and backbone are chosen by BOB's grid
(\cref{tab:suppl-clf}): every point is trained for 10 epochs and ranked on the validation
split, and the winner is retrained from scratch for 100 epochs. We ran these sweeps
ourselves, once per dataset, shot count and backbone, and use the selected configuration
for every generator and arm, so that the arms of \cref{tab:main} differ only in their
synthetic images; the v2.1 columns use their own sweep. DataDream fixes $\beta_r = 0.8$
in its own paper; we sweep it, as BOB does. Every number is the mean over three training
seeds, and each run reports the test top-1 of its best epoch on the validation split, with
ties kept at the earlier epoch.

\paragraph{Random selection.} With random selection, each class trains on the first $N$ images of its pool by file name. BOB's pool generator draws the prompt of every image (background and pose) independently from the caption pool and the noise from one sequential stream per class, and names the images by their generation index. The file order therefore carries no information about the image, and the first $N$ images are a uniform random draw from the pool. Every subset of synthetic images, random or selected, is fixed across the three training seeds. The seeds change the initialization of the new classification layer, the batch order and the augmentations, so the reported standard deviations measure training variance and not the variance of the random subset, which \cref{sec:suppl-statistical-sig} measures.

\begin{table}[!htb]
	\centering
	\footnotesize
	\setlength{\tabcolsep}{5pt}
	\renewcommand{\arraystretch}{1.2}
	\begin{tabular}{@{}l >{\raggedright\arraybackslash}p{0.27\linewidth} >{\raggedright\arraybackslash}p{0.27\linewidth} >{\raggedright\arraybackslash}p{0.27\linewidth}@{}}
		\toprule
		& ResNet-50 & CLIP ViT-B/16 & MAE ViT-B/16 \\
		\midrule
		initialization & torchvision \texttt{IMAGENET1K\_V2}, new linear head & OpenAI CLIP; head from text embeddings of ``a \{bird\} photo of a \textless class\textgreater'' & official MAE pre-training checkpoint, class token \\
		trained parameters & all & LoRA $r = 16$, $\alpha = 32$, dropout 0.1 on both towers & all, layer-wise lr decay \\
		optimizer & \multicolumn{2}{l}{AdamW, cosine, 3 warm-up epochs} & AdamW, cosine, 5 warm-up epochs, wd 0.05, drop path 0.1 \\
		augmentation & \multicolumn{2}{>{\raggedright\arraybackslash}p{0.56\linewidth}}{RandAugment, RandomResizedCrop(224, scale 0.25--1, bicubic), flip, color jitter, grayscale, blur, solarization; CutMix or MixUp on 20\% of the batches} & as ResNet-50, with MixUp ($\alpha = 0.8$) / CutMix ($\alpha = 1$) on every batch \\
		grid & lr $\{10^{-3}, 10^{-4}, 10^{-5}\}$ $\times$ wd $\{0, 10^{-4}, 10^{-2}\}$ $\times$ $\beta_r \{0.5, 0.8\}$ (18) & lr $\{10^{-4}, \ldots, 10^{-7}\}$ $\times$ wd $\{10^{-4}, 5 \cdot 10^{-4}\}$ $\times$ $\beta_r \{0.5, 0.8\}$ (16) & base lr $\{5 \cdot 10^{-4}, 10^{-3}\}$ $\times$ layer decay $\{0.65, 0.75\}$ $\times$ $\beta_r \{0.5, 0.8\}$ (8) \\
		\midrule
		\multicolumn{4}{@{}l}{\textit{All backbones}} \\
		batch & \multicolumn{3}{l}{64, fp16} \\
		final run & \multicolumn{3}{l}{best grid point retrained for 100 epochs, seeds 22, 23, 24} \\
		evaluation & \multicolumn{3}{l}{resize to 224 (bicubic), center crop; test top-1 at the best validation epoch} \\
		\bottomrule
	\end{tabular}
	\caption{\textbf{Downstream classifier recipes} (\cref{tab:main}), BOB's code. \{bird\}:
	the domain word of each dataset. For MAE the learning rate is the base lr $\times$
	batch$/256$.}
	\label{tab:suppl-clf}
\end{table}

\FloatBarrier
\subsection{VLM classifiers} \label{sec:suppl-vlmcls}

All five VLMs of \cref{tab:vlm-cls,tab:suppl-morevlms} follow one recipe (\cref{tab:suppl-vlmcls}), with
LoRA adapters on the language model's attention, the vision encoder and the projector
(Gemma~3's projector is a single matrix and stays frozen).

\begin{table}[!htb]
	\centering
	\small
	\setlength{\tabcolsep}{8pt}
	\renewcommand{\arraystretch}{1.15}
	\begin{tabular}{@{}lll@{}}
		\toprule
		Model & Hugging Face checkpoint & Image input \\
		\midrule
		Qwen2.5-VL-7B & \texttt{Qwen/Qwen2.5-VL-7B-Instruct} & 448$^2$--896$^2$ pixels \\
		Gemma~3 12B & \texttt{google/gemma-3-12b-it} & 896$^2$ \\
		InternVL3-8B & \texttt{OpenGVLab/InternVL3-8B-hf} & up to 2$\times$2 tiles of 448$^2$ \\
		Ministral~3 8B & \texttt{mistralai/Ministral-3-8B-Instruct-2512-BF16} & longest edge 896 \\
		Idefics3-8B & \texttt{HuggingFaceM4/Idefics3-8B-Llama3} & longest edge 728 \\
		\midrule
		\multicolumn{3}{@{}l}{\textit{Fine-tuning, all models}} \\
		adapters & \multicolumn{2}{l}{LoRA $r = 16$, $\alpha = 32$, dropout 0.05 on the LM attention, the vision encoder and the projector} \\
		optimizer & \multicolumn{2}{l}{AdamW, lr $10^{-4}$, no weight decay, 3\% warm-up then cosine, gradient norm clipped at 1} \\
		schedule & \multicolumn{2}{l}{5 epochs, 1 example per step, gradient accumulation 8, bf16} \\
		model selection & \multicolumn{2}{l}{best validation epoch of 1--5, ties to the later one} \\
		\bottomrule
	\end{tabular}
	\caption{\textbf{VLM classifier recipe} (\cref{tab:vlm-cls,tab:suppl-morevlms}).}
	\label{tab:suppl-vlmcls}
\end{table}

\paragraph{Prompt and decoding.}
Every query uses the prompt of \cref{subsec:vlm} (\cref{sec:suppl-vlm}) with two
in-context examples, except in the zero-shot rows, which have none. The examples are
retrieved label-blind from the bank of the $K$ shots by DINOv2 similarity: $\rvz^{+}$ is
the nearest shot of any class, and $\rvz^{-}$ the nearest shot of a class other than that
of $\rvz^{+}$. Decoding is constrained to the class names, so every prediction is one class of the
dataset.

\paragraph{Fine-tuning and evaluation.}
A training example is the same prompt, with its two label-blind examples, and the class
name as the target answer; the loss covers the answer tokens and the end-of-turn token only. The data are the $K$
shots alone, or the $K$ shots plus $N = 100$ synthetic images per class from BOB's pool:
either chosen by random selection or selected by \ours with $w = 4$. For
$K = 2$, BOB's generator is fine-tuned on the 2 shots with the same recipe, and its pool is
scored with the bank of the 2 shots. Each epoch is evaluated on the validation split, and
the reported number is the test top-1 at the epoch of best validation accuracy among
epochs 1--5, with ties going to the later epoch.

\FloatBarrier
\subsection{Compute} \label{sec:suppl-compute}

\Cref{tab:suppl-compute} gives the GPU time of each stage for BOB's 5-shot pools, summed over the four datasets (266.5k pool images in total). Generation runs at about 1.2 images per second on an A100 (SD v1.5 with LoRA, 50 steps), measured on our own pools with BOB's recipe; DataDream costs the same per image. The VLM scores about 4 images per second per A100 with vLLM, including model loading. Greedy selection runs on the CPU in seconds per dataset, on DINOv2 features. Training times are for 100 epochs on one A100, and VLM fine-tuning for 5 epochs on one H100.

\begin{table}[!htb]
	\centering
	\small
	\setlength{\tabcolsep}{10pt}
	\renewcommand{\arraystretch}{1.15}
	\begin{tabular}{@{}lr@{}}
		\toprule
		Stage & GPU-hours \\
		\midrule
		generating $N = 100$ images per class (baseline) & 13 \\
		generating the pool, $M = 500$ per class & 63 \\
		scoring the pool with Qwen2.5-VL-7B & 18 \\
		greedy selection & CPU, $<$1 min \\
		\midrule
		training ResNet-50, one seed & 6.5 \\
		training CLIP ViT-B/16, one seed & 12.1 \\
		training MAE ViT-B/16, one seed & 9.9 \\
		fine-tuning Qwen2.5-VL-7B as the classifier (H100) & 58 \\
		\bottomrule
	\end{tabular}
	\caption{\textbf{GPU time per stage.} A100-80GB hours unless noted, BOB with 5 real shots, summed over Aircraft, CUB, Cars and Pets.}
	\label{tab:suppl-compute}
\end{table}

Selection thus adds about 68 GPU-hours per pool, 50 for the four additional pool images per selected one and 18 for scoring, once per generator and number of shots. The selected set is then shared by every backbone and seed trained on it: \cref{tab:main} alone trains three backbones with three seeds on each set, about 85 GPU-hours. Scoring costs less than a third of generating the pool.

\FloatBarrier
\section{Visual results} \label{sec:suppl-grids}

\Cref{fig:suppl-grid-aircraft,fig:suppl-grid-cub,fig:suppl-grid-car,fig:suppl-grid-pet}
show, for each dataset, five classes and five images per class from the 100 that each arm
of \cref{tab:abl-sel} keeps out of BOB's 5-shot pool. The classes and the images are drawn
at random with fixed seeds, the same classes for all arms, so the panels show typical
members of each set rather than chosen examples. For diversity only, the set of the first
training seed is shown. Each row of a panel shows a single class, named on its left, so that both properties can be inspected per class: label correctness, by whether all five images show that class, and diversity, by how much they differ from one another.

\ifdefined\gpw\else\newlength{\gpw}\fi
\providecommand{\glabs}[5]{\parbox[b][\gpw][s]{1.9cm}{\raggedleft\scriptsize\vspace*{0pt}\vfill #1\vfill\vfill #2\vfill\vfill #3\vfill\vfill #4\vfill\vfill #5\vfill\vspace*{0pt}}\hspace{4pt}}
\begin{figure*}[p]
\centering
\setlength{\gpw}{0.4\textwidth}
\begin{tabular}{@{}c@{}}\hspace{\dimexpr1.9cm+4pt\relax}{\footnotesize Random selection}\\[2pt]\glabs{737-500}{A380}{Cessna 525}{DC-3}{Tu-134}\includegraphics[width=\gpw]{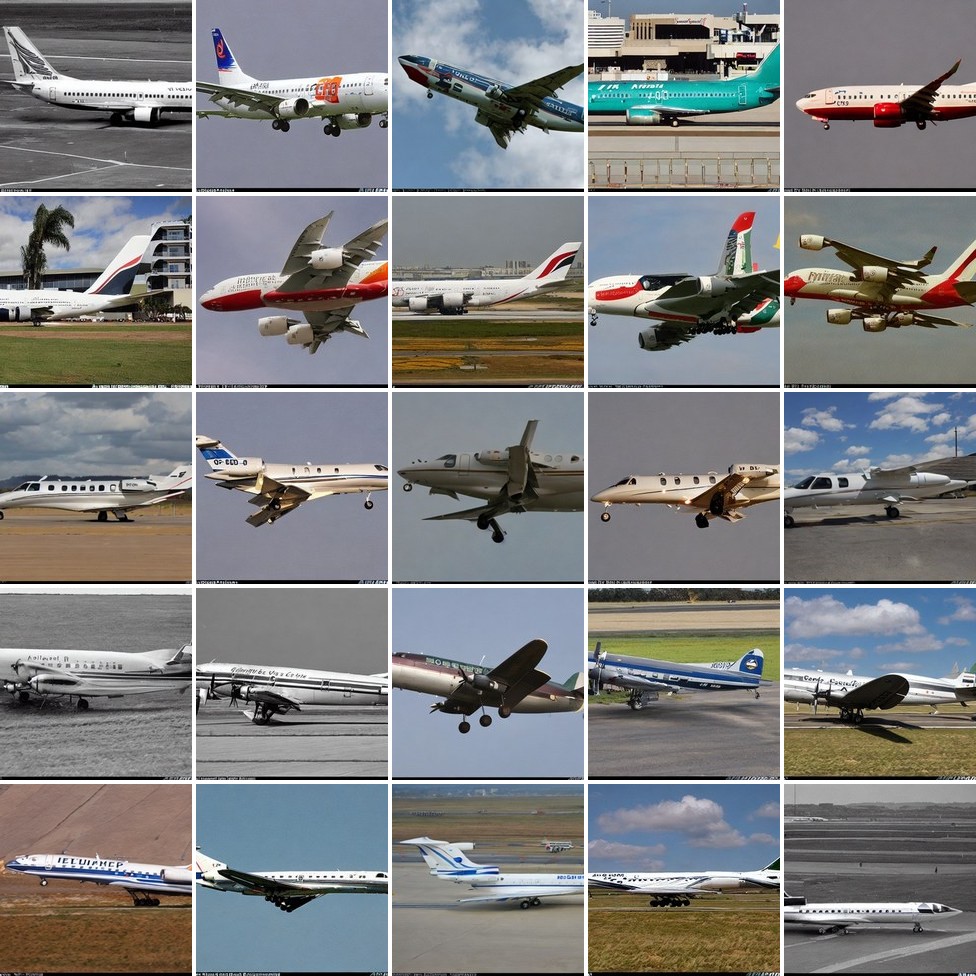}\end{tabular}\hfill\begin{tabular}{@{}c@{}}{\footnotesize Correctness only}\\[2pt]\includegraphics[width=\gpw]{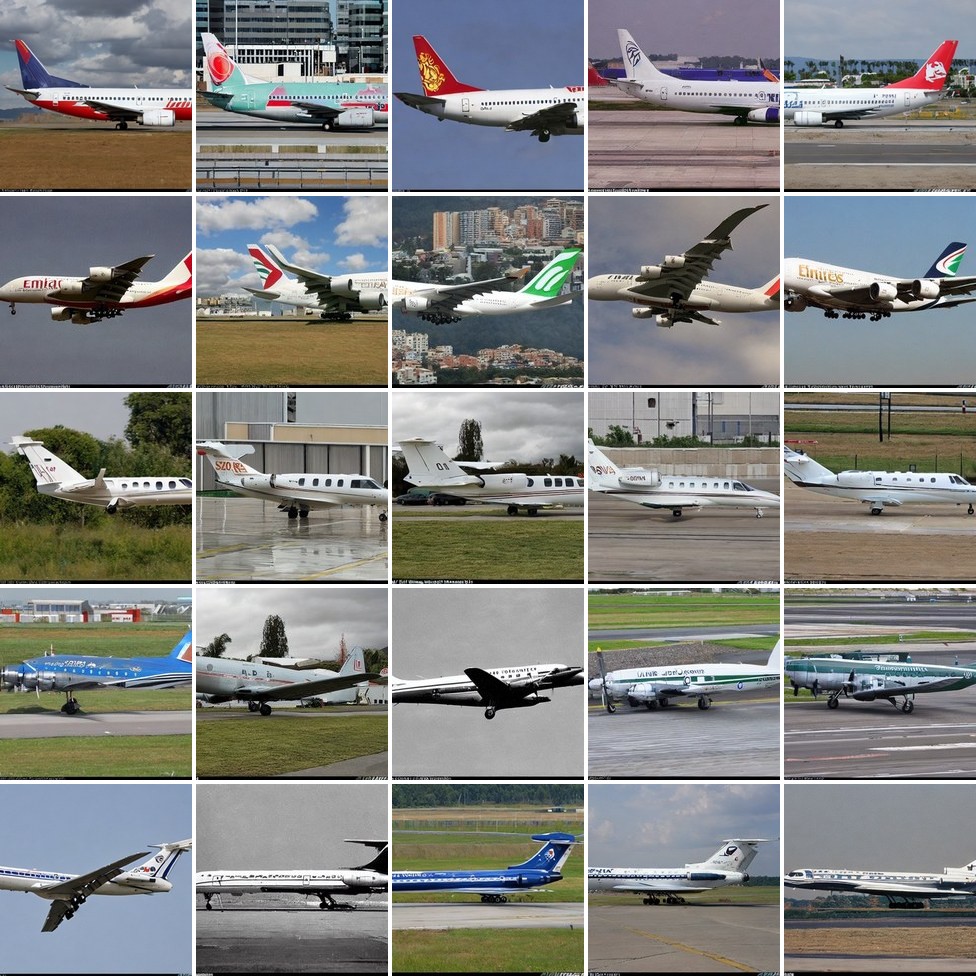}\end{tabular}\\[10pt]
\begin{tabular}{@{}c@{}}\hspace{\dimexpr1.9cm+4pt\relax}{\footnotesize Diversity only}\\[2pt]\glabs{737-500}{A380}{Cessna 525}{DC-3}{Tu-134}\includegraphics[width=\gpw]{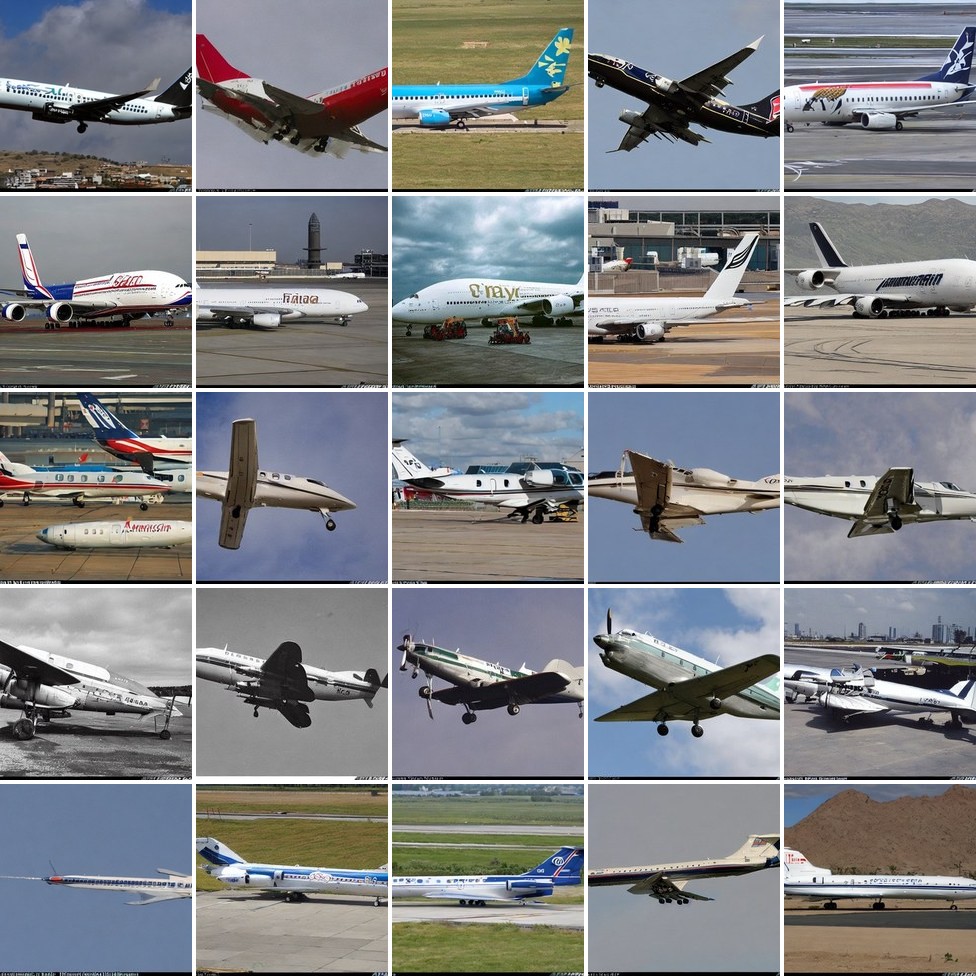}\end{tabular}\hfill\begin{tabular}{@{}c@{}}{\footnotesize \ours}\\[2pt]\includegraphics[width=\gpw]{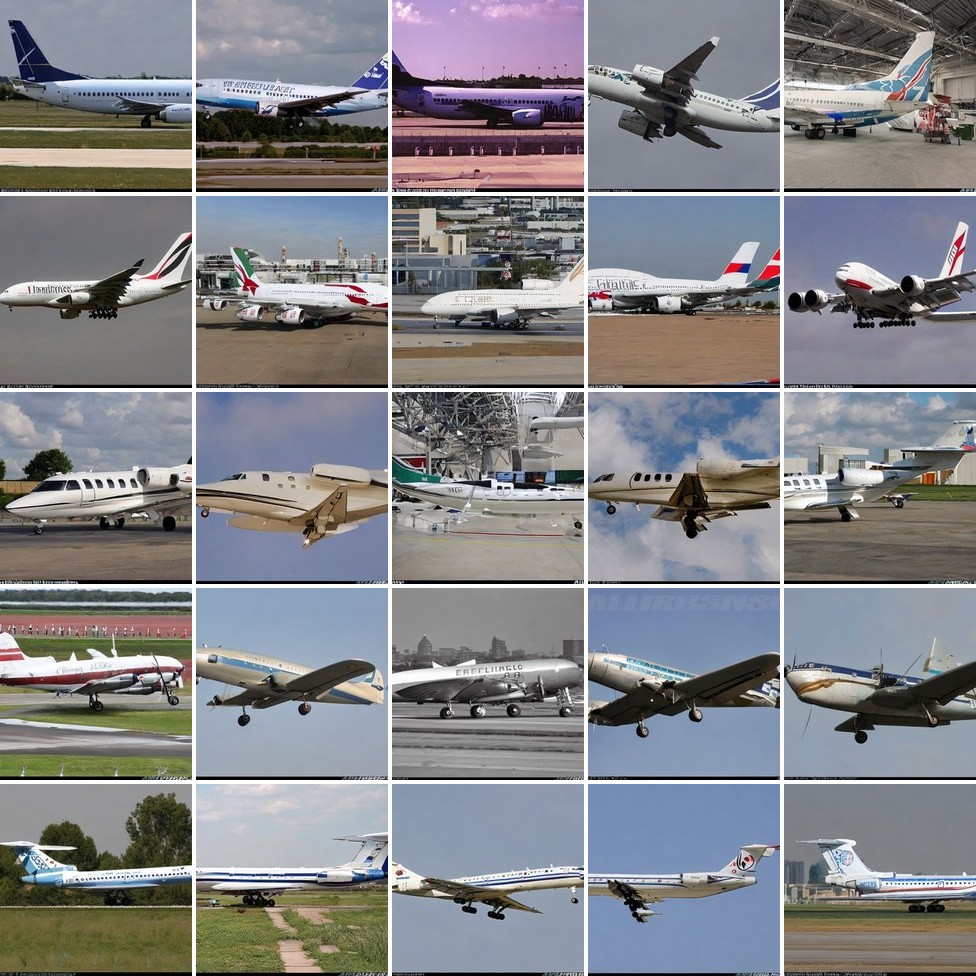}\end{tabular}
\caption{\textbf{FGVC-Aircraft: the images each selection keeps.} Five classes (rows) and five images per class, drawn uniformly at random from the 100 that each selection keeps out of BOB's 500-image 5-shot pool. \emph{Correctness only}: the 100 highest-scoring images; \emph{diversity only}: \cref{eq:objective} with every score set to 1; \ours: \cref{eq:objective} with $w = 4$.}
\label{fig:suppl-grid-aircraft}
\end{figure*}

\begin{figure*}[p]
\centering
\setlength{\gpw}{0.4\textwidth}
\begin{tabular}{@{}c@{}}\hspace{\dimexpr1.9cm+4pt\relax}{\footnotesize Random selection}\\[2pt]\glabs{Rusty Blackbird}{Anna Hummingbird}{Ovenbird}{White necked Raven}{Carolina Wren}\includegraphics[width=\gpw]{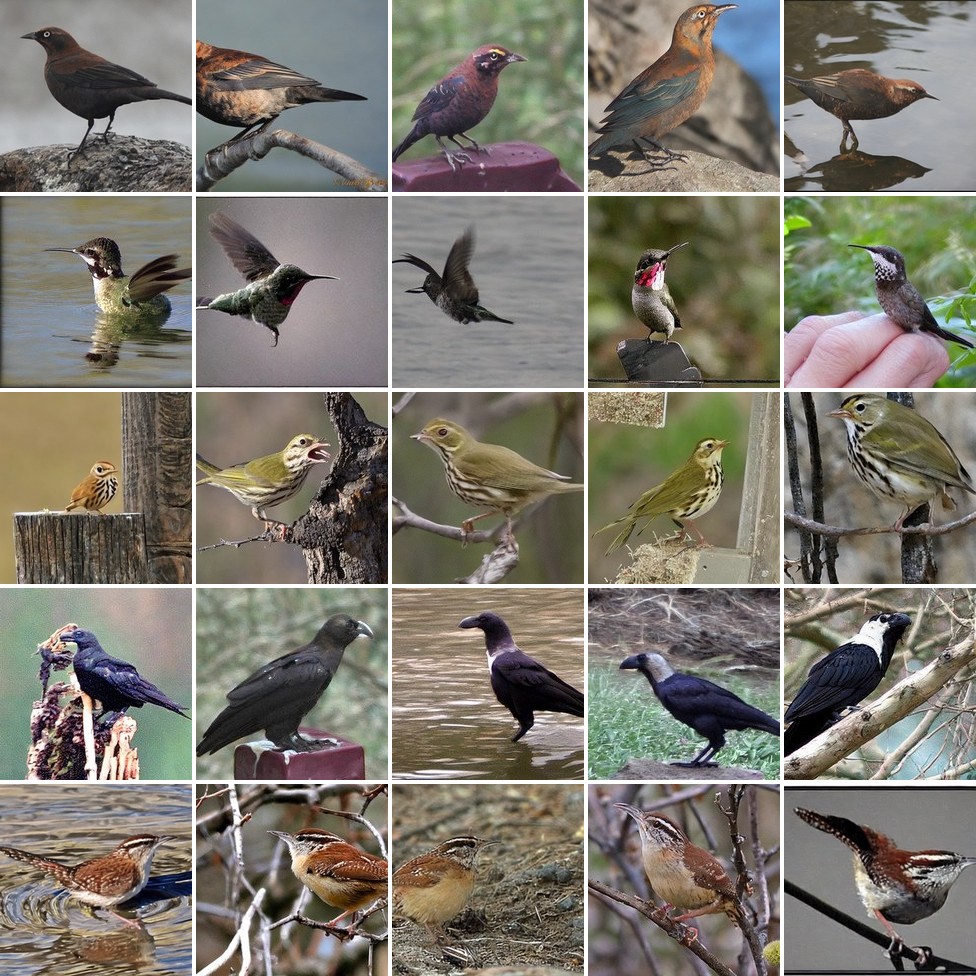}\end{tabular}\hfill\begin{tabular}{@{}c@{}}{\footnotesize Correctness only}\\[2pt]\includegraphics[width=\gpw]{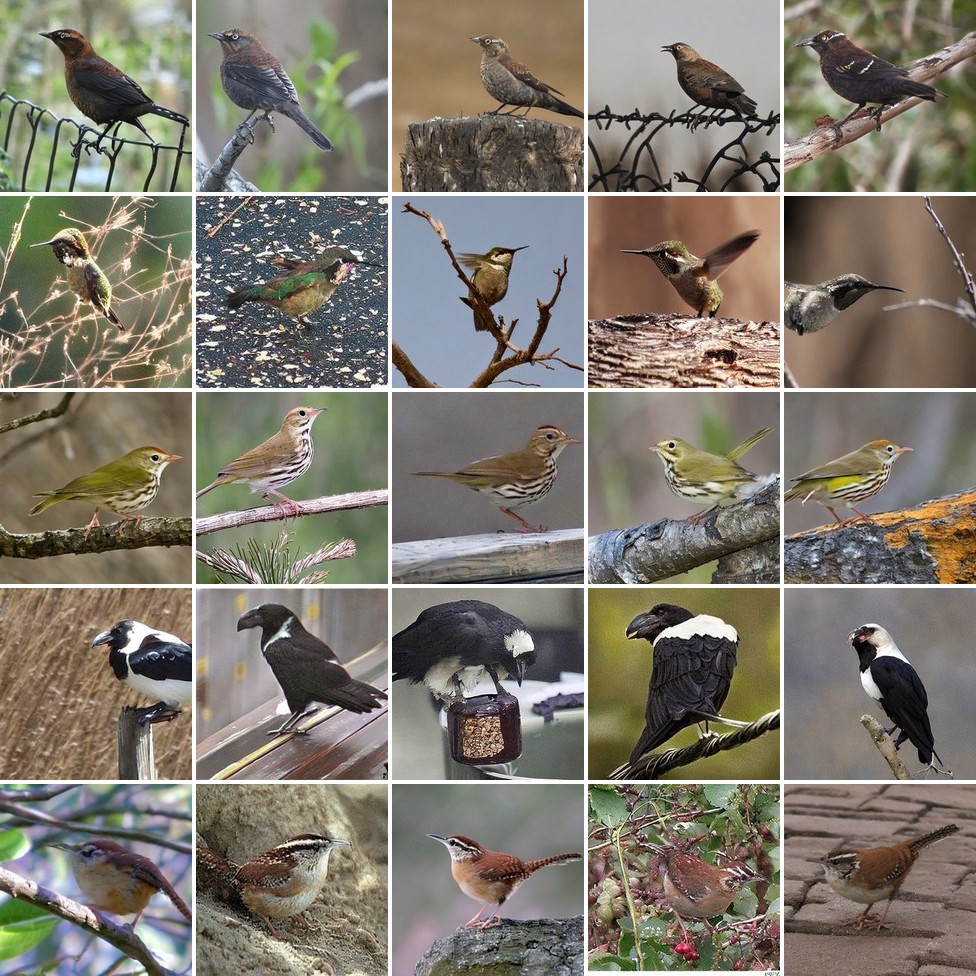}\end{tabular}\\[10pt]
\begin{tabular}{@{}c@{}}\hspace{\dimexpr1.9cm+4pt\relax}{\footnotesize Diversity only}\\[2pt]\glabs{Rusty Blackbird}{Anna Hummingbird}{Ovenbird}{White necked Raven}{Carolina Wren}\includegraphics[width=\gpw]{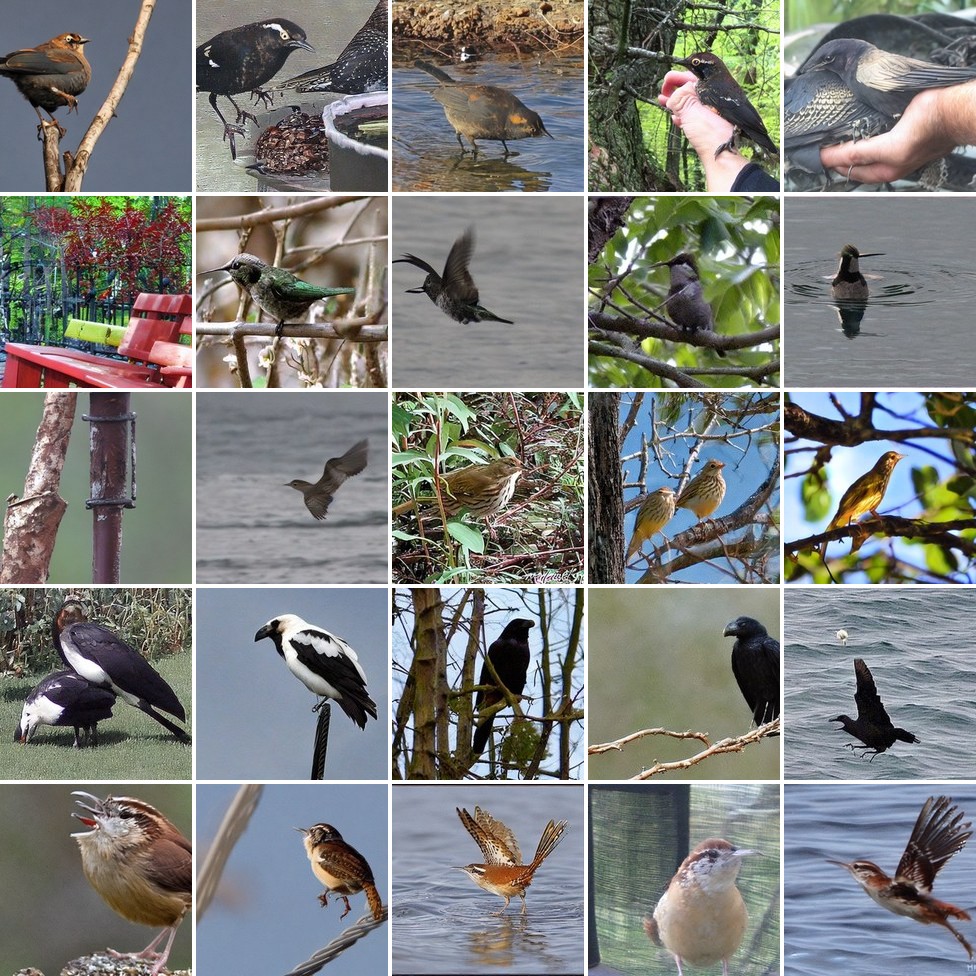}\end{tabular}\hfill\begin{tabular}{@{}c@{}}{\footnotesize \ours}\\[2pt]\includegraphics[width=\gpw]{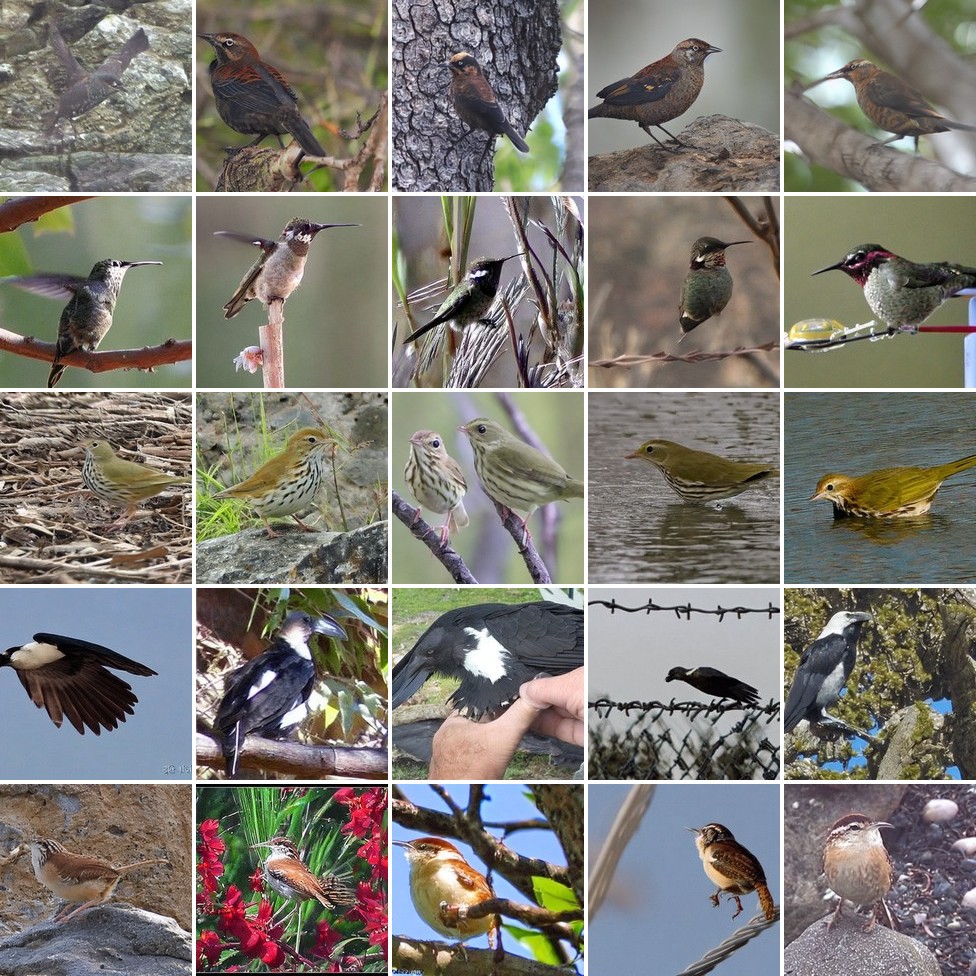}\end{tabular}
\caption{\textbf{CUB-200: the images each selection keeps.} Five classes (rows) and five images per class, drawn uniformly at random from the 100 that each selection keeps out of BOB's 500-image 5-shot pool. \emph{Correctness only}: the 100 highest-scoring images; \emph{diversity only}: \cref{eq:objective} with every score set to 1; \ours: \cref{eq:objective} with $w = 4$.}
\label{fig:suppl-grid-cub}
\end{figure*}

\begin{figure*}[p]
\centering
\setlength{\gpw}{0.4\textwidth}
\begin{tabular}{@{}c@{}}\hspace{\dimexpr1.9cm+4pt\relax}{\footnotesize Random selection}\\[2pt]\glabs{Aston Martin Virage Coupe 2012}{Chevrolet Malibu Hybrid Sedan 2010}{Fiat 500 Abarth 2012}{Ford Freestar Minivan 2007}{Volvo XC90 SUV 2007}\includegraphics[width=\gpw]{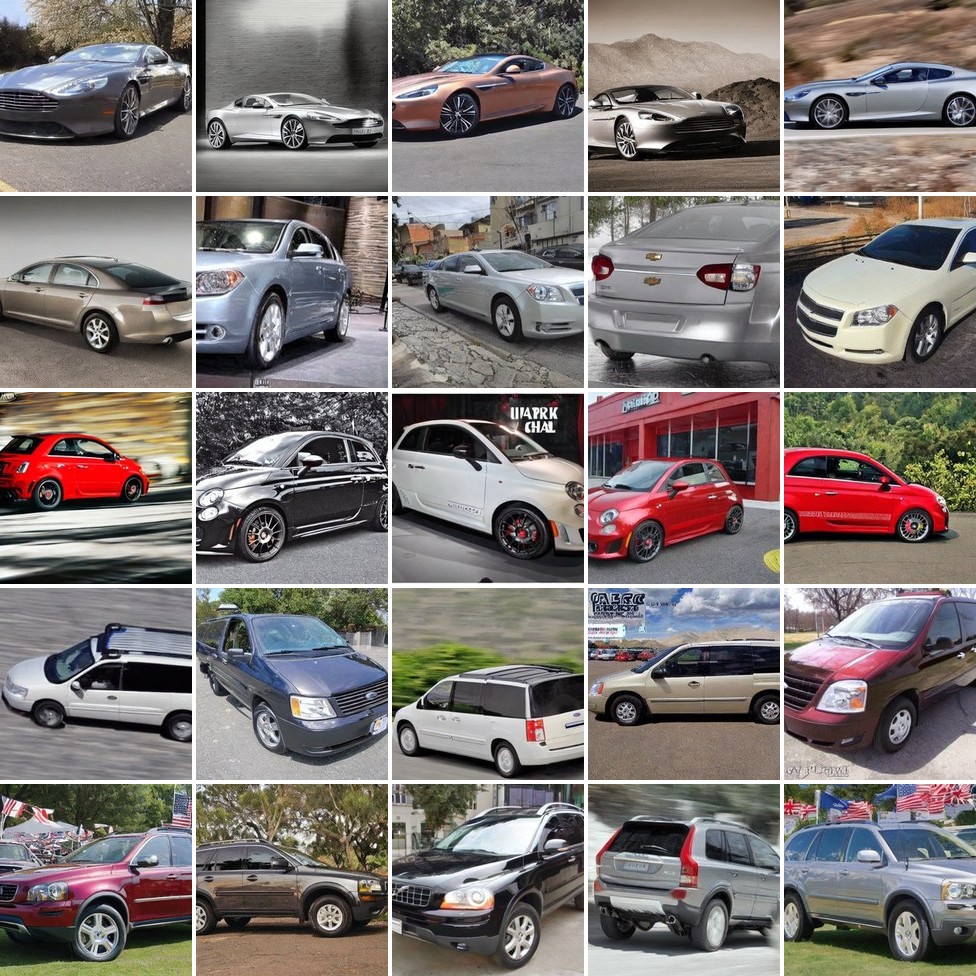}\end{tabular}\hfill\begin{tabular}{@{}c@{}}{\footnotesize Correctness only}\\[2pt]\includegraphics[width=\gpw]{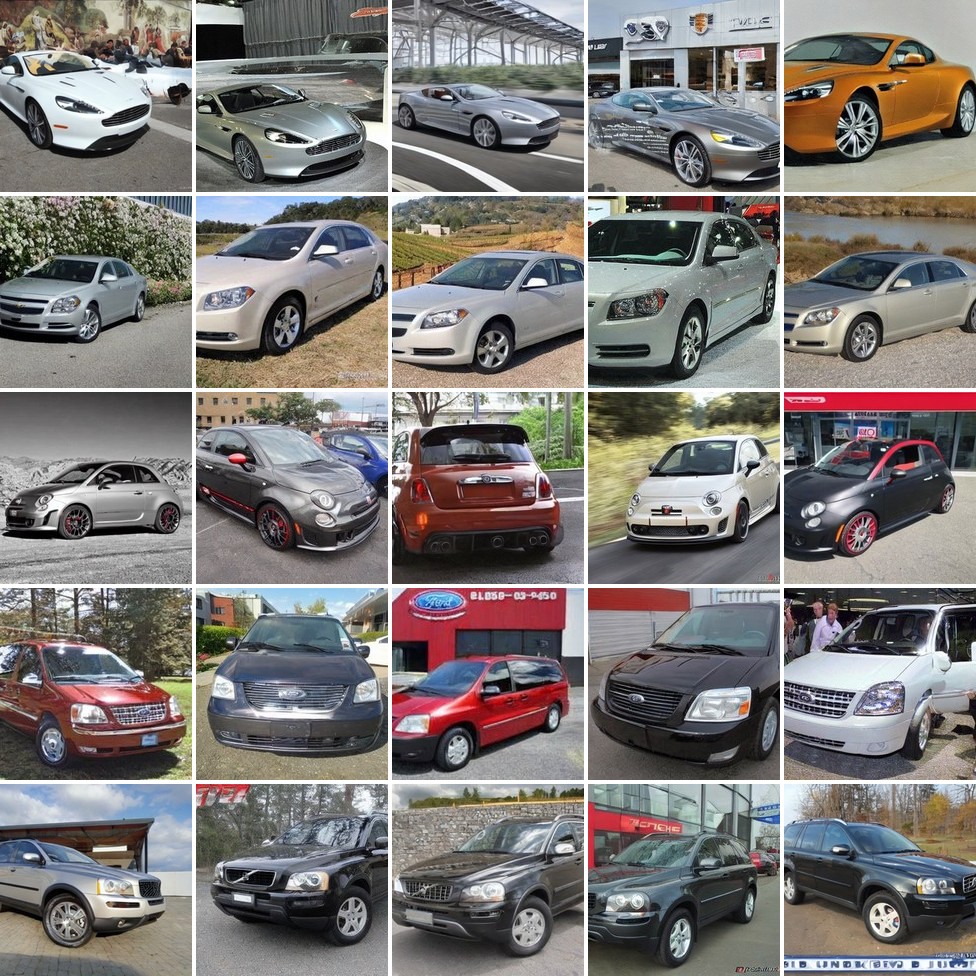}\end{tabular}\\[10pt]
\begin{tabular}{@{}c@{}}\hspace{\dimexpr1.9cm+4pt\relax}{\footnotesize Diversity only}\\[2pt]\glabs{Aston Martin Virage Coupe 2012}{Chevrolet Malibu Hybrid Sedan 2010}{Fiat 500 Abarth 2012}{Ford Freestar Minivan 2007}{Volvo XC90 SUV 2007}\includegraphics[width=\gpw]{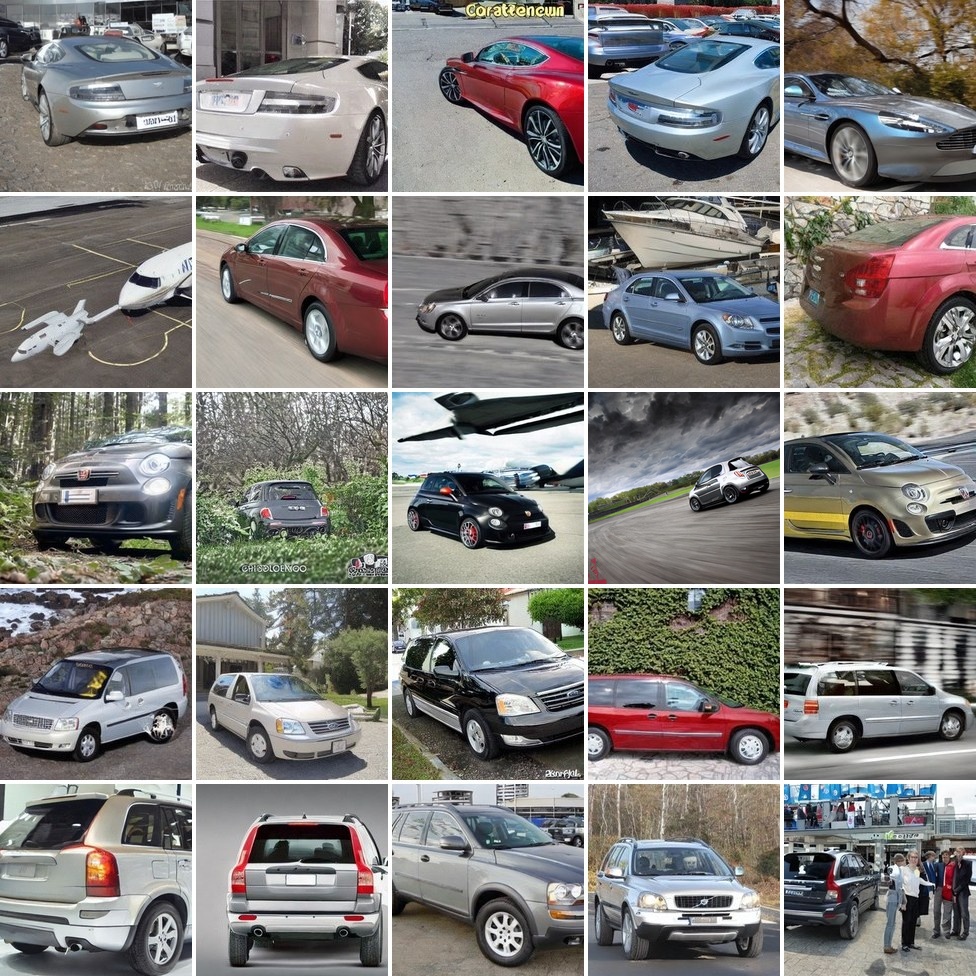}\end{tabular}\hfill\begin{tabular}{@{}c@{}}{\footnotesize \ours}\\[2pt]\includegraphics[width=\gpw]{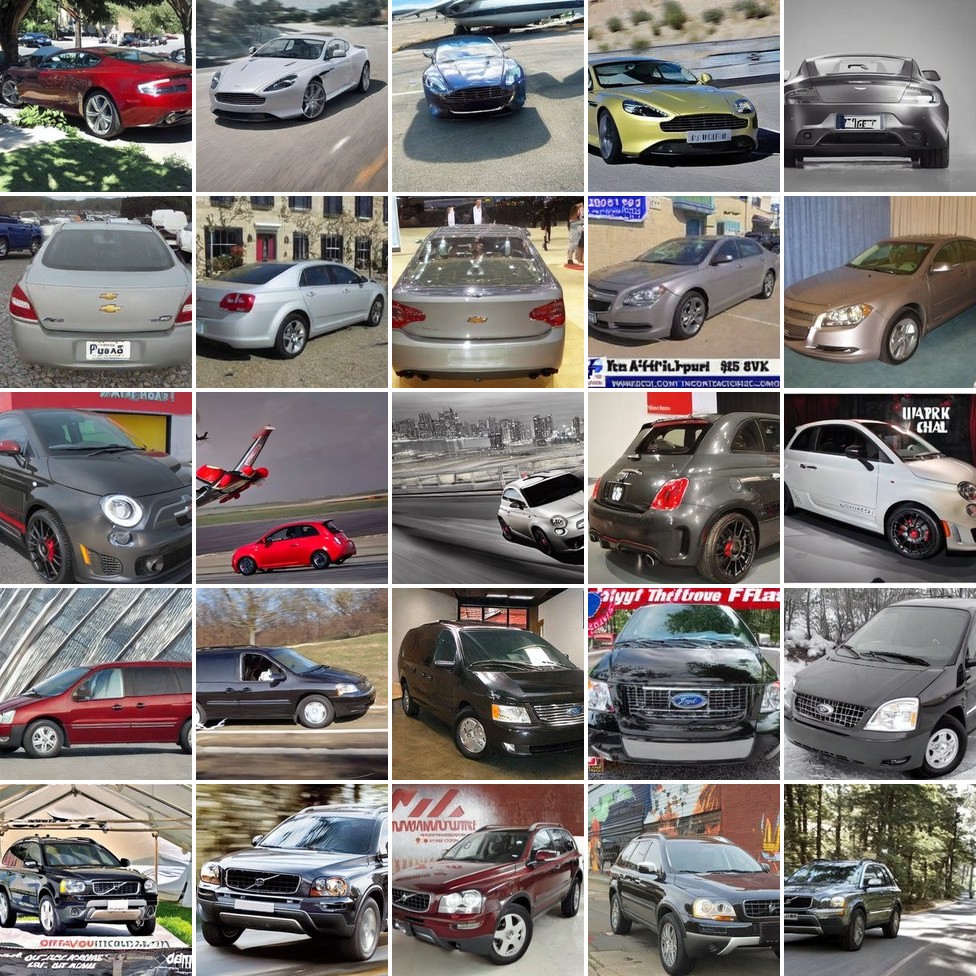}\end{tabular}
\caption{\textbf{Stanford Cars: the images each selection keeps.} Five classes (rows) and five images per class, drawn uniformly at random from the 100 that each selection keeps out of BOB's 500-image 5-shot pool. \emph{Correctness only}: the 100 highest-scoring images; \emph{diversity only}: \cref{eq:objective} with every score set to 1; \ours: \cref{eq:objective} with $w = 4$.}
\label{fig:suppl-grid-car}
\end{figure*}

\begin{figure*}[p]
\centering
\setlength{\gpw}{0.4\textwidth}
\begin{tabular}{@{}c@{}}\hspace{\dimexpr1.9cm+4pt\relax}{\footnotesize Random selection}\\[2pt]\glabs{American Pit Bull Terrier}{Havanese}{Pomeranian}{Ragdoll}{Siamese}\includegraphics[width=\gpw]{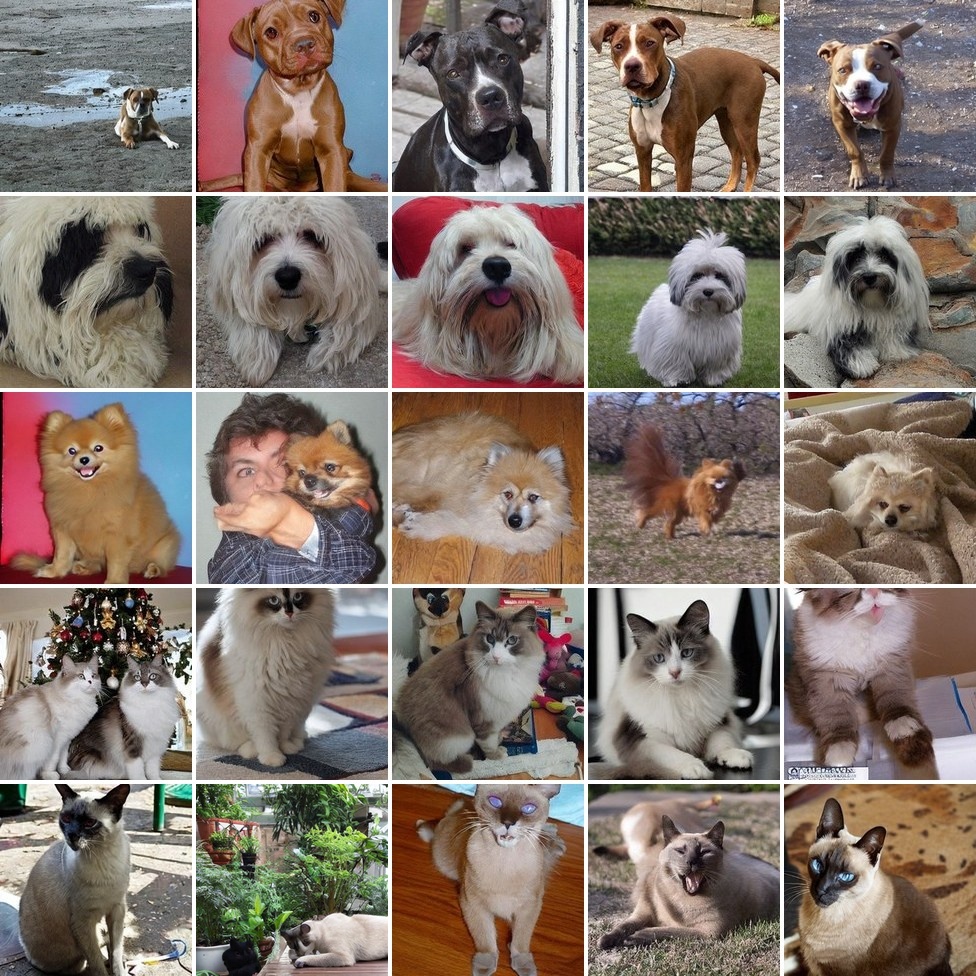}\end{tabular}\hfill\begin{tabular}{@{}c@{}}{\footnotesize Correctness only}\\[2pt]\includegraphics[width=\gpw]{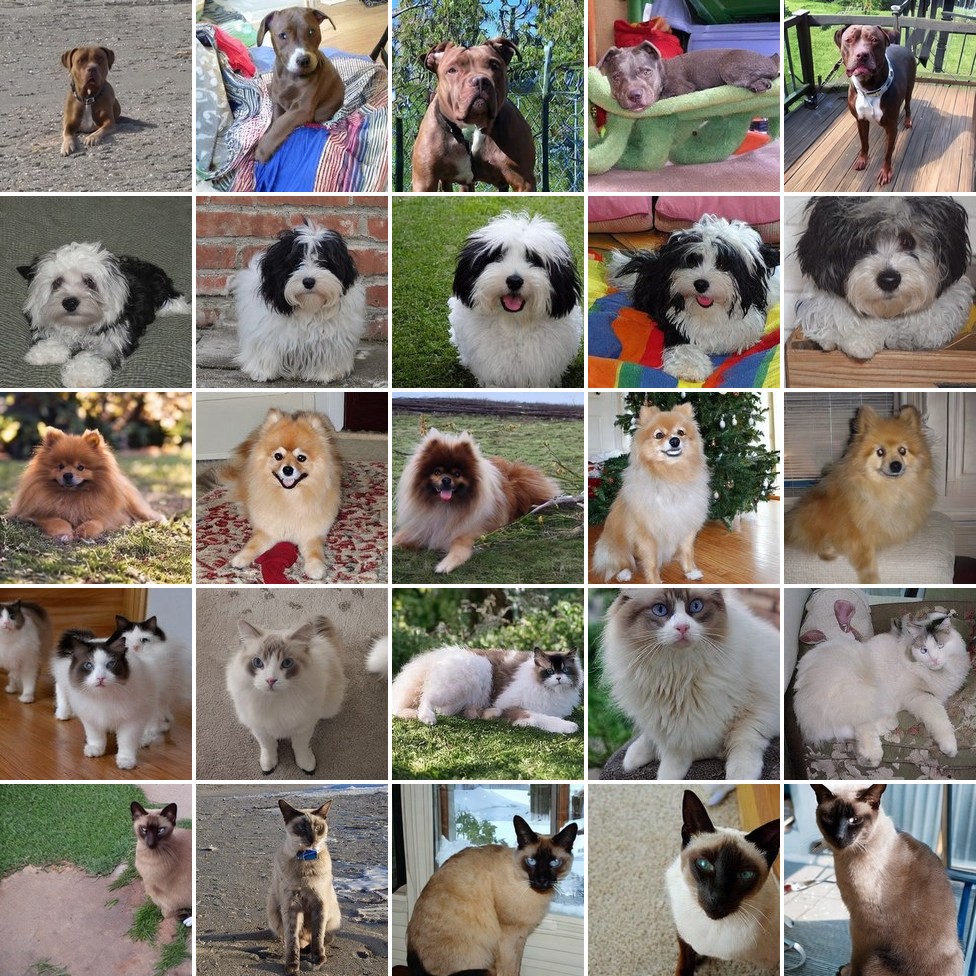}\end{tabular}\\[10pt]
\begin{tabular}{@{}c@{}}\hspace{\dimexpr1.9cm+4pt\relax}{\footnotesize Diversity only}\\[2pt]\glabs{American Pit Bull Terrier}{Havanese}{Pomeranian}{Ragdoll}{Siamese}\includegraphics[width=\gpw]{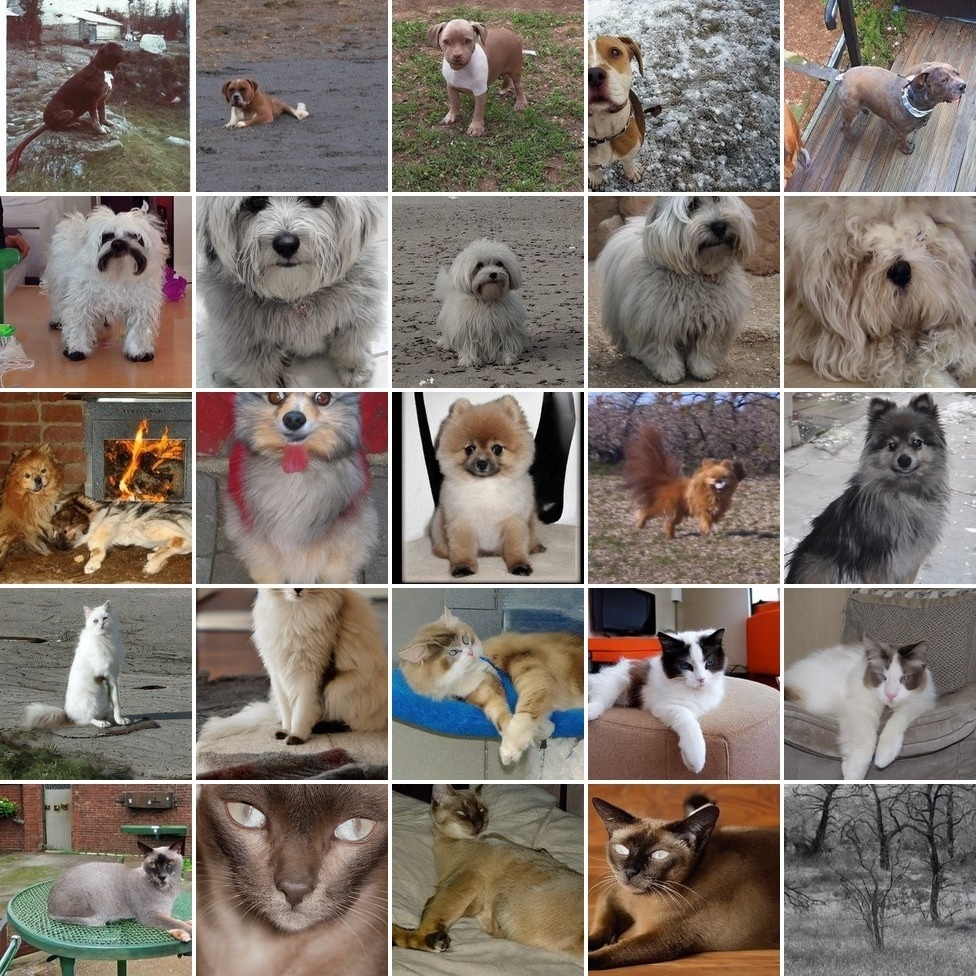}\end{tabular}\hfill\begin{tabular}{@{}c@{}}{\footnotesize \ours}\\[2pt]\includegraphics[width=\gpw]{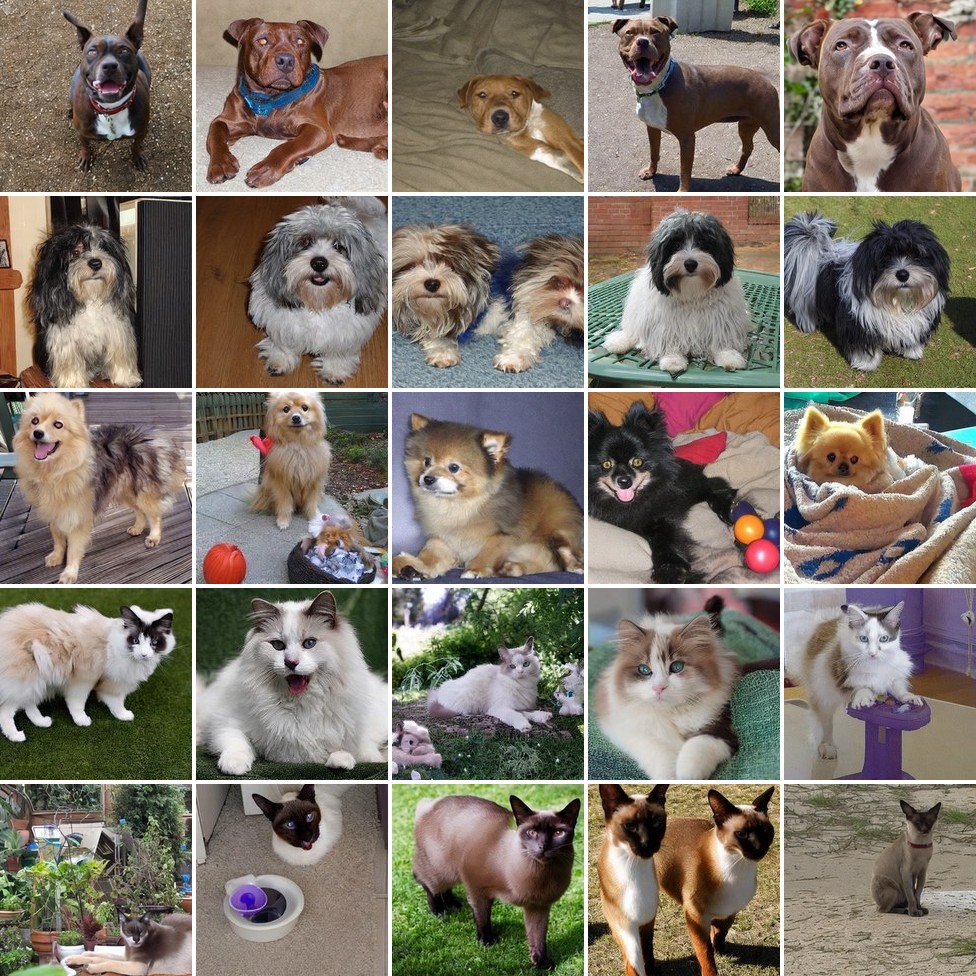}\end{tabular}
\caption{\textbf{Oxford-IIIT Pet: the images each selection keeps.} Five classes (rows) and five images per class, drawn uniformly at random from the 100 that each selection keeps out of BOB's 500-image 5-shot pool. \emph{Correctness only}: the 100 highest-scoring images; \emph{diversity only}: \cref{eq:objective} with every score set to 1; \ours: \cref{eq:objective} with $w = 4$.}
\label{fig:suppl-grid-pet}
\end{figure*}

\clearpage
{
    \small
    \bibliographystyle{ieeenat_fullname}
    \bibliography{references}
}
\else
\twocolumn[{%
\renewcommand\twocolumn[1][]{#1}%
\maketitle
\vspace{-2.2em}%
\begin{center}
\captionsetup{type=figure}
\def\realdir{figs/teaser_real_pinewarbler}%
\providecommand{\realdir}{figs/teaser_real_pinewarbler}%
\definecolor{tzblue}{HTML}{2C6FBB}\definecolor{tzbluel}{HTML}{9DC0E8}\definecolor{tzbluef}{HTML}{EAF1FA}%
\definecolor{tzpurp}{HTML}{7A4EA5}\definecolor{tzpurpf}{HTML}{F1EBF8}%
\definecolor{tzbad}{HTML}{D55E00}\definecolor{tzgood}{HTML}{009E73}\definecolor{tzmid}{RGB}{235,205,110}%
\def\realpool{(0.495,0.346) [0.83] (0.405,0.451) [0.64] (0.420,0.454) [0.61] (0.635,0.325) [0.74] (0.210,0.062) [0.42] (0.133,0.526) [0.62] (0.420,0.694) [0.40] (0.174,0.426) [0.77] (0.562,0.578) [0.95] (0.596,0.552) [0.70] (0.822,0.474) [0.52] (0.829,0.332) [0.90] (0.743,0.504) [0.74] (0.501,0.611) [0.91] (0.776,0.454) [0.96] (0.580,0.510) [0.85] (0.117,0.603) [0.33] (0.443,0.343) [0.92] (0.433,0.411) [0.60] (0.459,0.203) [0.94] (0.221,0.861) [0.35] (0.512,0.653) [0.74] (0.307,0.438) [0.69] (0.414,0.545) [0.56] (0.227,0.531) [0.89] (0.691,0.415) [0.66] (0.514,0.062) [0.21] (0.483,0.843) [0.48] (0.394,0.262) [0.96] (0.322,0.474) [0.34] (0.758,0.327) [0.57] (0.253,0.362) [0.68] (0.167,0.625) [0.83] (0.223,0.327) [0.81] (0.510,0.323) [0.76] (0.619,0.937) [0.42] (0.580,0.299) [0.89] (0.493,0.184) [0.96] (0.331,0.865) [0.46] (0.712,0.793) [0.39] (0.429,0.106) [0.85] (0.378,0.335) [0.51] (0.240,0.502) [0.89] (0.145,0.547) [0.49] (0.281,0.579) [0.40] (0.431,0.096) [0.38] (0.468,0.684) [0.34] (0.356,0.030) [0.52] (0.554,0.218) [0.48] (0.598,0.669) [0.95] (0.233,0.118) [0.41] (0.606,0.081) [0.84] (0.647,0.593) [0.64] (0.738,0.450) [0.83] (0.674,0.671) [0.49] (0.615,0.334) [0.54] (0.134,0.436) [0.78] (0.420,0.858) [0.47] (0.580,0.318) [0.59] (0.195,0.399) [0.85] (0.064,0.315) [0.40] (0.711,0.457) [0.69] (0.461,0.141) [0.83] (0.549,0.244) [0.89] (0.164,0.496) [0.86] (0.199,0.441) [0.87] (0.678,0.156) [0.63] (0.285,0.102) [0.86] (0.572,0.493) [0.93] (0.359,0.554) [0.83] (0.301,0.504) [0.91] (0.274,0.906) [0.45] (0.907,0.427) [0.46] (0.536,0.132) [0.80] (0.414,0.319) [0.90] (0.554,0.237) [0.56] (0.709,0.372) [0.94] (0.789,0.125) [0.86] (0.590,0.777) [0.52] (0.906,0.507) [0.74] (0.500,0.882) [0.53] (0.481,0.253) [0.47] (0.413,0.396) [0.60] (0.686,0.503) [0.45] (0.275,0.529) [0.83] (0.876,0.430) [0.52] (0.822,0.414) [0.67] (0.404,0.507) [0.50] (0.278,0.263) [0.75] (0.727,0.287) [0.60] (0.569,0.936) [0.51] (0.552,0.396) [0.69] (0.562,0.153) [0.72] (0.532,0.970) [0.13] (0.740,0.196) [0.76] (0.415,0.594) [0.50] (0.848,0.343) [0.73] (0.480,0.229) [0.90] (0.464,0.321) [0.64] (0.309,0.605) [0.33] (0.566,0.363) [0.78] (0.521,0.500) [0.56] (0.391,0.234) [0.59] (0.625,0.516) [0.82] (0.515,0.465) [0.71] (0.769,0.732) [0.75] (0.223,0.556) [0.62] (0.586,0.398) [0.85] (0.656,0.486) [0.78] (0.614,0.536) [0.92] (0.474,0.572) [0.87] (0.545,0.309) [0.64] (0.058,0.507) [0.49] (0.697,0.753) [0.76] (0.179,0.576) [0.85] (0.475,0.404) [0.94] (0.954,0.503) [0.77] (0.694,0.602) [0.67] (0.363,0.749) [0.54] (0.874,0.683) [0.28] (0.373,0.467) [0.48] (0.409,0.355) [0.47] (0.313,0.198) [0.87] (0.278,0.873) [0.25] (0.375,0.793) [0.46] (0.476,0.351) [0.92] (0.641,0.231) [0.90] (0.520,0.341) [0.80] (0.906,0.442) [0.55] (0.176,0.594) [0.46] (0.747,0.426) [0.86] (0.330,0.683) [0.55] (0.345,0.289) [0.73] (0.435,0.430) [0.46] (0.358,0.831) [0.31] (0.145,0.359) [0.80] (0.782,0.245) [0.38] (0.887,0.689) [0.36] (0.457,0.831) [0.52] (0.673,0.333) [0.81] (0.591,0.061) [0.45] (0.303,0.173) [0.53] (0.703,0.492) [0.81] (0.586,0.133) [0.89] (0.223,0.800) [0.41] (0.365,0.431) [0.71] (0.396,0.282) [0.94] (0.624,0.435) [0.32] (0.781,0.524) [0.33] (0.293,0.545) [0.44] (0.786,0.513) [0.92] (0.332,0.511) [0.47] (0.357,0.100) [0.79] (0.800,0.594) [0.55] (0.804,0.294) [0.24] (0.273,0.316) [0.96] (0.231,0.632) [0.64] (0.902,0.617) [0.55] (0.355,0.241) [0.72] (0.720,0.737) [0.83] (0.614,0.475) [0.91] (0.665,0.404) [0.69] (0.454,0.535) [0.87] (0.677,0.756) [0.90] (0.311,0.521) [0.45] (0.321,0.571) [0.73] (0.873,0.600) [0.78] (0.373,0.519) [0.71] (0.463,0.876) [0.50] (0.115,0.476) [0.93] (0.514,0.899) [0.69] (0.521,0.079) [0.89] (0.210,0.563) [0.76] (0.651,0.620) [0.27] (0.512,0.708) [0.56] (0.685,0.305) [0.88] (0.319,0.877) [0.42] (0.669,0.261) [0.68] (0.792,0.198) [0.83] (0.361,0.326) [0.42] (0.564,0.675) [0.87] (0.762,0.732) [0.67] (0.174,0.547) [0.63] (0.420,0.470) [0.58] (0.527,0.236) [0.62] (0.777,0.291) [0.72] (0.662,0.457) [0.78] (0.700,0.073) [0.24] (0.218,0.064) [0.86] (0.340,0.656) [0.92] (0.396,0.438) [0.81] (0.359,0.697) [0.42] (0.355,0.260) [0.54] (0.545,0.504) [0.82] (0.210,0.223) [0.32] (0.289,0.502) [0.54] (0.515,0.648) [0.77] (0.676,0.670) [0.49] (0.270,0.407) [0.82] (0.597,0.280) [0.89] (0.394,0.212) [0.54] (0.428,0.163) [0.31] (0.646,0.569) [0.50] (0.450,0.634) [0.49] (0.639,0.292) [0.94] (0.178,0.482) [0.80] (0.668,0.457) [0.79] (0.340,0.440) [0.83] (0.226,0.868) [0.48] (0.186,0.612) [0.89] (0.784,0.685) [0.80] (0.254,0.283) [0.89] (0.234,0.883) [0.51] (0.625,0.405) [0.90] (0.295,0.456) [0.63] (0.360,0.744) [0.43] (0.551,0.363) [0.90] (0.652,0.281) [0.55] (0.281,0.818) [0.31] (0.661,0.767) [0.58] (0.703,0.322) [0.74] (0.655,0.533) [0.91] (0.237,0.579) [0.82] (0.646,0.383) [0.75] (0.548,0.939) [0.60] (0.633,0.318) [0.76] (0.333,0.354) [0.80] (0.150,0.692) [0.72] (0.754,0.278) [0.83] (0.354,0.388) [0.94] (0.740,0.150) [0.62] (0.601,0.421) [0.84] (0.799,0.754) [0.45] (0.623,0.608) [0.58] (0.680,0.170) [0.61] (0.724,0.326) [0.70] (0.566,0.278) [0.76] (0.172,0.688) [0.76] (0.572,0.625) [0.59] (0.886,0.714) [0.19] (0.234,0.093) [0.94] (0.514,0.290) [0.67] (0.871,0.428) [0.83] (0.472,0.832) [0.84] (0.198,0.463) [0.65] (0.481,0.794) [0.54] (0.242,0.884) [0.53] (0.601,0.369) [0.66] (0.260,0.448) [0.94] (0.256,0.236) [0.49] (0.312,0.300) [0.94] (0.777,0.131) [0.76] (0.276,0.186) [0.33] (0.296,0.155) [0.83] (0.250,0.770) [0.78] (0.398,0.666) [0.78] (0.870,0.346) [0.38] (0.223,0.498) [0.70] (0.738,0.583) [0.50] (0.736,0.649) [0.60] (0.128,0.497) [0.29] (0.539,0.410) [0.92] (0.513,0.759) [0.29] (0.911,0.597) [0.52] (0.514,0.438) [0.48] (0.877,0.472) [0.57] (0.531,0.472) [0.54] (0.595,0.745) [0.80] (0.216,0.466) [0.87] (0.222,0.452) [0.72] (0.056,0.531) [0.55] (0.301,0.180) [0.79] (0.322,0.462) [0.37] (0.562,0.331) [0.73] (0.365,0.475) [0.89] (0.413,0.298) [0.93] (0.438,0.405) [0.28] (0.864,0.195) [0.75] (0.086,0.511) [0.29] (0.702,0.709) [0.59] (0.702,0.445) [0.77] (0.089,0.393) [0.65] (0.334,0.452) [0.41] (0.365,0.841) [0.49] (0.713,0.166) [0.75] (0.185,0.675) [0.83] (0.181,0.173) [0.70] (0.427,0.671) [0.82] (0.395,0.412) [0.48] (0.764,0.258) [0.45] (0.349,0.487) [0.91] (0.386,0.310) [0.85] (0.661,0.330) [0.86] (0.364,0.567) [0.80] (0.385,0.354) [0.55] (0.655,0.421) [0.27] (0.042,0.543) [0.64] (0.712,0.228) [0.47] (0.297,0.370) [0.79] (0.592,0.244) [0.93] (0.307,0.492) [0.45] (0.217,0.654) [0.74] (0.548,0.698) [0.62] (0.501,0.158) [0.89] (0.797,0.466) [0.85] (0.362,0.426) [0.52] (0.562,0.952) [0.62] (0.392,0.170) [0.70] (0.628,0.549) [0.56] (0.547,0.954) [0.36] (0.438,0.719) [0.47] (0.430,0.488) [0.36] (0.511,0.187) [0.94] (0.448,0.701) [0.80] (0.594,0.566) [0.72] (0.495,0.821) [0.48] (0.530,0.090) [0.49] (0.629,0.261) [0.78] (0.846,0.511) [0.70] (0.364,0.303) [0.83] (0.499,0.493) [0.42] (0.232,0.089) [0.68] (0.699,0.583) [0.85] (0.600,0.604) [0.67] (0.332,0.536) [0.53] (0.083,0.572) [0.37] (0.674,0.386) [0.83] (0.740,0.414) [0.64] (0.742,0.547) [0.72] (0.181,0.699) [0.34] (0.687,0.220) [0.70] (0.799,0.589) [0.41] (0.372,0.287) [0.88] (0.655,0.556) [0.78] (0.633,0.171) [0.86] (0.440,0.219) [0.45] (0.783,0.439) [0.79] (0.030,0.555) [0.10] (0.378,0.159) [0.56] (0.787,0.566) [0.54] (0.171,0.169) [0.47] (0.226,0.400) [0.91] (0.617,0.090) [0.71] (0.598,0.234) [0.87] (0.502,0.529) [0.57] (0.844,0.226) [0.90] (0.141,0.633) [0.64] (0.328,0.261) [0.28] (0.103,0.374) [0.50] (0.701,0.801) [0.38] (0.579,0.842) [0.52] (0.709,0.265) [0.91] (0.313,0.244) [0.40] (0.487,0.592) [0.82] (0.418,0.788) [0.54] (0.148,0.467) [0.93] (0.453,0.315) [0.89] (0.662,0.225) [0.81] (0.648,0.162) [0.95] (0.868,0.280) [0.48] (0.384,0.374) [0.70] (0.293,0.266) [0.86] (0.617,0.941) [0.57] (0.324,0.372) [0.73] (0.290,0.888) [0.81] (0.146,0.572) [0.72] (0.402,0.841) [0.77] (0.670,0.353) [0.83] (0.087,0.418) [0.63] (0.970,0.353) [0.50] (0.070,0.323) [0.63] (0.127,0.603) [0.50] (0.729,0.736) [0.50] (0.241,0.793) [0.69] (0.672,0.311) [0.54] (0.330,0.723) [0.45] (0.871,0.571) [0.84] (0.557,0.586) [0.97] (0.843,0.393) [0.72] (0.749,0.364) [0.42] (0.174,0.315) [0.93] (0.269,0.317) [0.92] (0.469,0.465) [0.67] (0.422,0.181) [0.84] (0.768,0.630) [0.63] (0.274,0.641) [0.79] (0.330,0.585) [0.67] (0.713,0.618) [0.92] (0.443,0.239) [0.51] (0.562,0.180) [0.64] (0.422,0.559) [0.43] (0.651,0.084) [0.86] (0.831,0.712) [0.84] (0.505,0.273) [0.87] (0.473,0.178) [0.85] (0.341,0.315) [0.83] (0.630,0.213) [0.81] (0.263,0.394) [0.65] (0.739,0.407) [0.70] (0.186,0.305) [0.48] (0.843,0.525) [0.54] (0.125,0.485) [0.89] (0.135,0.364) [0.86] (0.543,0.224) [0.62] (0.748,0.057) [0.51] (0.359,0.611) [0.85] (0.680,0.606) [0.70] (0.196,0.854) [0.39] (0.906,0.567) [0.84] (0.571,0.672) [0.89] (0.886,0.678) [0.30] (0.564,0.453) [0.44] (0.372,0.201) [0.88] (0.788,0.372) [0.88] (0.328,0.428) [0.62] (0.092,0.390) [0.41] (0.238,0.454) [0.55] (0.483,0.298) [0.54] (0.530,0.533) [0.76] (0.568,0.429) [0.49] (0.824,0.450) [0.51] (0.737,0.693) [0.51] (0.367,0.389) [0.58] (0.371,0.793) [0.40] (0.623,0.108) [0.94] (0.549,0.545) [0.91] (0.267,0.638) [0.23] (0.253,0.756) [0.59] (0.547,0.268) [0.64] (0.787,0.351) [0.45] (0.660,0.734) [0.83] (0.394,0.482) [0.75] (0.483,0.510) [0.91] (0.419,0.183) [0.62] (0.633,0.649) [0.51] (0.355,0.030) [0.56] (0.282,0.479) [0.46] (0.479,0.419) [0.62] (0.341,0.707) [0.41] (0.787,0.385) [0.89] (0.801,0.373) [0.95] (0.444,0.375) [0.92] (0.459,0.281) [0.82] (0.521,0.271) [0.53] (0.779,0.682) [0.48] (0.690,0.518) [0.61] (0.464,0.600) [0.60] (0.243,0.230) [0.82] (0.477,0.386) [0.35] (0.507,0.306) [0.79] (0.602,0.344) [0.94] (0.549,0.461) [0.46] (0.557,0.381) [0.80] (0.751,0.686) [0.39] (0.364,0.510) [0.72] (0.700,0.380) [0.90] (0.360,0.612) [0.79] (0.896,0.561) [0.80] (0.286,0.881) [0.83] (0.127,0.250) [0.29] (0.932,0.559) [0.33] (0.616,0.649) [0.82] (0.228,0.634) [0.69] (0.595,0.173) [0.68] (0.629,0.920) [0.42] (0.614,0.283) [0.91] (0.327,0.153) [0.57] (0.512,0.562) [0.72] (0.052,0.467) [0.69] (0.207,0.365) [0.60] (0.302,0.558) [0.53] (0.726,0.567) [0.52] (0.289,0.431) [0.71] (0.288,0.850) [0.77] (0.335,0.379) [0.73] (0.761,0.473) [0.78] (0.569,0.162) [0.92] (0.694,0.112) [0.93] (0.596,0.760) [0.72] (0.197,0.273) [0.78] (0.567,0.852) [0.23] (0.476,0.495) [0.82] (0.812,0.406) [0.75] (0.575,0.523) [0.80] (0.309,0.406) [0.67] (0.499,0.214) [0.91] (0.412,0.267) [0.62] (0.546,0.600) [0.76] (0.277,0.822) [0.65] (0.631,0.352) [0.82] (0.599,0.203) [0.65] (0.305,0.342) [0.89] (0.603,0.318) [0.41] (0.209,0.808) [0.20] (0.510,0.764) [0.45] (0.540,0.490) [0.68] (0.855,0.210) [0.88] (0.574,0.415) [0.77] (0.828,0.596) [0.58] (0.512,0.381) [0.58]}%
\def\realrand{(0.495,0.346) [0.83] (0.405,0.451) [0.64] (0.420,0.454) [0.61] (0.635,0.325) [0.74] (0.210,0.062) [0.42] (0.133,0.526) [0.62] (0.420,0.694) [0.40] (0.174,0.426) [0.77] (0.562,0.578) [0.95] (0.596,0.552) [0.70] (0.822,0.474) [0.52] (0.829,0.332) [0.90] (0.743,0.504) [0.74] (0.501,0.611) [0.91] (0.776,0.454) [0.96] (0.580,0.510) [0.85] (0.117,0.603) [0.33] (0.443,0.343) [0.92] (0.433,0.411) [0.60] (0.459,0.203) [0.94] (0.221,0.861) [0.35] (0.512,0.653) [0.74] (0.307,0.438) [0.69] (0.414,0.545) [0.56] (0.227,0.531) [0.89] (0.691,0.415) [0.66] (0.514,0.062) [0.21] (0.483,0.843) [0.48] (0.394,0.262) [0.96] (0.322,0.474) [0.34] (0.758,0.327) [0.57] (0.253,0.362) [0.68] (0.167,0.625) [0.83] (0.223,0.327) [0.81] (0.510,0.323) [0.76] (0.619,0.937) [0.42] (0.580,0.299) [0.89] (0.493,0.184) [0.96] (0.331,0.865) [0.46] (0.712,0.793) [0.39] (0.429,0.106) [0.85] (0.378,0.335) [0.51] (0.240,0.502) [0.89] (0.145,0.547) [0.49] (0.281,0.579) [0.40] (0.431,0.096) [0.38] (0.468,0.684) [0.34] (0.356,0.030) [0.52] (0.554,0.218) [0.48] (0.598,0.669) [0.95] (0.233,0.118) [0.41] (0.606,0.081) [0.84] (0.647,0.593) [0.64] (0.738,0.450) [0.83] (0.674,0.671) [0.49] (0.615,0.334) [0.54] (0.134,0.436) [0.78] (0.420,0.858) [0.47] (0.580,0.318) [0.59] (0.195,0.399) [0.85] (0.064,0.315) [0.40] (0.711,0.457) [0.69] (0.461,0.141) [0.83] (0.549,0.244) [0.89] (0.164,0.496) [0.86] (0.199,0.441) [0.87] (0.678,0.156) [0.63] (0.285,0.102) [0.86] (0.572,0.493) [0.93] (0.359,0.554) [0.83] (0.301,0.504) [0.91] (0.274,0.906) [0.45] (0.907,0.427) [0.46] (0.536,0.132) [0.80] (0.414,0.319) [0.90] (0.554,0.237) [0.56] (0.709,0.372) [0.94] (0.789,0.125) [0.86] (0.590,0.777) [0.52] (0.906,0.507) [0.74] (0.500,0.882) [0.53] (0.481,0.253) [0.47] (0.413,0.396) [0.60] (0.686,0.503) [0.45] (0.275,0.529) [0.83] (0.876,0.430) [0.52] (0.822,0.414) [0.67] (0.404,0.507) [0.50] (0.278,0.263) [0.75] (0.727,0.287) [0.60] (0.569,0.936) [0.51] (0.552,0.396) [0.69] (0.562,0.153) [0.72] (0.532,0.970) [0.13] (0.740,0.196) [0.76] (0.415,0.594) [0.50] (0.848,0.343) [0.73] (0.480,0.229) [0.90] (0.464,0.321) [0.64] (0.309,0.605) [0.33]}%
\def\realours{(0.174,0.426) [0.77] (0.562,0.578) [0.95] (0.829,0.332) [0.90] (0.501,0.611) [0.91] (0.776,0.454) [0.96] (0.443,0.343) [0.92] (0.459,0.203) [0.94] (0.227,0.531) [0.89] (0.394,0.262) [0.96] (0.167,0.625) [0.83] (0.580,0.299) [0.89] (0.493,0.184) [0.96] (0.240,0.502) [0.89] (0.598,0.669) [0.95] (0.549,0.244) [0.89] (0.199,0.441) [0.87] (0.572,0.493) [0.93] (0.301,0.504) [0.91] (0.274,0.906) [0.45] (0.414,0.319) [0.90] (0.709,0.372) [0.94] (0.500,0.882) [0.53] (0.275,0.529) [0.83] (0.614,0.536) [0.92] (0.474,0.572) [0.87] (0.475,0.404) [0.94] (0.954,0.503) [0.77] (0.476,0.351) [0.92] (0.641,0.231) [0.90] (0.586,0.133) [0.89] (0.396,0.282) [0.94] (0.786,0.513) [0.92] (0.273,0.316) [0.96] (0.720,0.737) [0.83] (0.614,0.475) [0.91] (0.454,0.535) [0.87] (0.677,0.756) [0.90] (0.115,0.476) [0.93] (0.514,0.899) [0.69] (0.521,0.079) [0.89] (0.218,0.064) [0.86] (0.340,0.656) [0.92] (0.639,0.292) [0.94] (0.186,0.612) [0.89] (0.784,0.685) [0.80] (0.625,0.405) [0.90] (0.551,0.363) [0.90] (0.655,0.533) [0.91] (0.237,0.579) [0.82] (0.354,0.388) [0.94] (0.234,0.093) [0.94] (0.871,0.428) [0.83] (0.472,0.832) [0.84] (0.260,0.448) [0.94] (0.312,0.300) [0.94] (0.296,0.155) [0.83] (0.539,0.410) [0.92] (0.413,0.298) [0.93] (0.864,0.195) [0.75] (0.592,0.244) [0.93] (0.501,0.158) [0.89] (0.511,0.187) [0.94] (0.226,0.400) [0.91] (0.844,0.226) [0.90] (0.709,0.265) [0.91] (0.148,0.467) [0.93] (0.648,0.162) [0.95] (0.290,0.888) [0.81] (0.241,0.793) [0.69] (0.871,0.571) [0.84] (0.557,0.586) [0.97] (0.174,0.315) [0.93] (0.269,0.317) [0.92] (0.713,0.618) [0.92] (0.651,0.084) [0.86] (0.831,0.712) [0.84] (0.473,0.178) [0.85] (0.125,0.485) [0.89] (0.135,0.364) [0.86] (0.906,0.567) [0.84] (0.372,0.201) [0.88] (0.788,0.372) [0.88] (0.623,0.108) [0.94] (0.549,0.545) [0.91] (0.660,0.734) [0.83] (0.483,0.510) [0.91] (0.787,0.385) [0.89] (0.801,0.373) [0.95] (0.444,0.375) [0.92] (0.602,0.344) [0.94] (0.286,0.881) [0.83] (0.614,0.283) [0.91] (0.288,0.850) [0.77] (0.569,0.162) [0.92] (0.694,0.112) [0.93] (0.197,0.273) [0.78] (0.567,0.852) [0.23] (0.499,0.214) [0.91] (0.305,0.342) [0.89] (0.855,0.210) [0.88]}%
\def\realrandP{0.66}\def\realoursP{0.88}%
\def\realrandD{0.44}\def\realoursD{0.46}%
\def\realclass{Pine Warbler}%
\def\realrandcomp{0.450/0.300/0.250}%
\def\realourscomp{0.540/0.220/0.240}%
\def\realrandcalls{rand_2/b/0.532/0.970/0.130, rand_0/n/0.164/0.496/0.856, rand_1/n/0.195/0.399/0.854}%
\def\realourscalls{ours_0/n/0.871/0.428/0.826, ours_1/n/0.801/0.373/0.949, ours_2/n/0.694/0.112/0.926}%
\pgfplotsset{colormap={tzryg}{color=(tzbad) color=(tzmid) color=(tzgood)}}%
\tikzset{tzlabel/.style={anchor=base, inner sep=0pt, font=\rmfamily\footnotesize},
  tzsmall/.style={inner sep=0pt, font=\rmfamily\fontsize{6.5}{7}\selectfont},
  tzbadb/.pic={\fill[tzbad] (0,0) circle (0.11); \draw[white, line width=0.8pt, line cap=round] (-0.044,-0.044) -- (0.044,0.044) (-0.044,0.044) -- (0.044,-0.044);}}%
\def\mw{4.40}\def\mh{2.50}\def\mb{0.70}%
\pgfplotsset{tzmap/.style={anchor=south west, scale only axis, width=\mw cm, height=\mh cm, xmin=0, xmax=1, ymin=0, ymax=1,
  hide axis, point meta min=0, point meta max=1, colormap name=tzryg,
  every axis plot/.append style={scatter, only marks, mark=*, point meta=explicit}}}%
\newcommand{\tzthumb}[9]{%
  \def\ts{0.80}%
  \node[inner sep=0pt, anchor=south west] at (#1,#2) {\includegraphics[width=\ts cm,height=\ts cm]{\realdir/#3}};
  \pgfmathsetmacro{\tzc}{#9}%
  \ifdim\tzc pt<0.5pt\pgfmathsetmacro{\tzp}{200*\tzc}\colorlet{tzfr}{tzmid!\tzp!tzbad}%
  \else\pgfmathsetmacro{\tzp}{200*(\tzc-0.5)}\colorlet{tzfr}{tzgood!\tzp!tzmid}\fi
  \draw[white, line width=0.5pt] ({#1+0.03},{#2+0.03}) rectangle ({#1+\ts-0.03},{#2+\ts-0.03});
  \draw[tzfr, line width=0.9pt] (#1,#2) rectangle ({#1+\ts},{#2+\ts});
  \coordinate (dot) at ({#7+#5*\mw},{\mb+#6*\mh});
  \ifx e#8\draw[black!35, line width=0.4pt, shorten >=0.13cm] ({#1+\ts},{#2+\ts/2}) -- (dot);\else\draw[black!35, line width=0.4pt, shorten >=0.13cm] (#1,{#2+\ts/2}) -- (dot);\fi
  \draw[black!60, line width=0.45pt] (dot) circle (0.12);
}%
\def\tzsplit#1,#2\relax{\def\tzx{#1}\def\tzy{#2}}%
\begin{tikzpicture}[font=\rmfamily\scriptsize, >={Stealth[length=4pt]}]
\useasboundingbox (0,0) rectangle (17.45,3.55);
\def\xr{1.00}\def\xo{5.80}\def\xt{10.40}%
\foreach \sub/\px/\hd/\hc/\hf in {rand/\xr/Random/black!65/\mdseries, ours/\xo/Ours/black/\bfseries} {
  \fill[black!3, rounded corners=3pt] ({\px-0.04},{\mb-0.04}) rectangle ({\px+\mw+0.04},{\mb+\mh+0.04});
  \begin{axis}[tzmap, at={(\px cm,\mb cm)}]
  \addplot[mark size=0.85pt, scatter/use mapped color={draw=mapped color, fill=mapped color}, opacity=0.17] coordinates {\realpool};
  \addplot[mark size=2.05pt, scatter/use mapped color={draw=white, fill=mapped color}, line width=0.45pt] coordinates {\csname real\sub\endcsname};
  \end{axis}
}
\node[anchor=base, inner sep=0pt, text=black!70] at ({\xr+\mw/2},{\mb+\mh+0.14}) {{\scriptsize\color{black!65}Random}};
\node[anchor=base, inner sep=0pt, text=black!70] at ({\xo+\mw/2},{\mb+\mh+0.14}) {{\scriptsize\bfseries\color{black}Ours}};
\foreach \f/\m/\dx/\dy/\dc [count=\i from 0] in \realrandcalls {\edef\tmp{\noexpand\tzthumb{0}{\mb+\mh-0.80-\i*0.85}{\f}{\m}{\dx}{\dy}{\xr}{e}{\dc}}\tmp}
\foreach \f/\m/\dx/\dy/\dc [count=\i from 0] in \realourscalls {\edef\tmp{\noexpand\tzthumb{\xt}{\mb+\mh-0.80-\i*0.85}{\f}{\m}{\dx}{\dy}{\xo}{w}{\dc}}\tmp}
\pgfmathsetmacro{\mx}{(\xr+\mw+\xo)/2}\pgfmathsetmacro{\ky}{\mb-0.18}%
\node[tzsmall, anchor=center, text=black!70] (kp) at ({\mx-1.45},\ky) {\tikz[baseline=-0.6ex]\fill[black!50, opacity=0.35] (0,0) circle (0.035);\,generated pool\hspace{0.30cm}\tikz[baseline=-0.6ex]\draw[white, fill=black!55, line width=0.45pt] (0,0) circle (0.072);\,subset};
\node[tzsmall, anchor=west, text=tzbad] (ke) at ([xshift=0.40cm]kp.east) {error};
\shade[left color=tzbad, right color=tzgood, middle color=tzmid] ([xshift=0.06cm, yshift=-0.04cm]ke.east) rectangle ([xshift=0.86cm, yshift=0.04cm]ke.east);
\node[tzsmall, anchor=west, text=tzgood] at ([xshift=0.92cm]ke.east) {correct};
\node[tzlabel] at ({(\xt+0.80)/2},0.08) {(a) Selection};
\node[tzlabel] at ({(12.35+17.20)/2},0.08) {(b) Top-1 accuracy gain over random selection};
\begin{axis}[at={(13.05cm,\mb cm)}, anchor=south west, scale only axis, width=4.15cm, height=\mh cm,
  ybar=4pt, bar width=0.24cm, xmin=0.45, xmax=3.55, xtick={1,2,3}, xticklabels={$K{=}2$,5,10},
  ymin=0, ymax=3.6, ytick={0,1,2,3}, axis lines*=left, axis line style={black!45}, major tick length=2pt, tick style={black!45},
  tick label style={font=\rmfamily\fontsize{6.5}{7}\selectfont}, label style={font=\rmfamily\scriptsize},
  ylabel={top-1 acc.\ gain (points)}, ylabel style={yshift=-1pt},
  nodes near coords, every node near coord/.append style={font=\rmfamily\fontsize{6.5}{7}\selectfont, yshift=-0.5pt},
  point meta=explicit symbolic,
  legend style={draw=none, fill=none, at={(1.0,1.0)}, anchor=north east, font=\rmfamily\fontsize{6.5}{7}\selectfont, inner sep=0pt, row sep=1pt},
  legend columns=1, legend image code/.code={\fill[#1] (0cm,-0.07cm) rectangle (0.24cm,0.09cm);}, legend cell align=left]
\addplot[fill=tzblue, draw=none, every node near coord/.append style={text=tzblue}] coordinates {(1,3.1) [+3.1] (2,1.5) [+1.5] (3,0.8) [+0.8]};
\addlegendentry{ResNet-50}
\addplot[fill=tzbluel, draw=none, every node near coord/.append style={text=tzblue!80!black}] coordinates {(1,2.7) [+2.7] (2,0.6) [+0.6] (3,0.2) [+0.2]};
\addlegendentry{Qwen2.5-VL-7B}
\end{axis}
\end{tikzpicture}%

\vspace{-0.6em}
\captionof{figure}{\textbf{Judge before you train.} From the same generated pool, our selection prefers images that are probably label-correct while still spreading over the whole pool, and improves the classifiers trained on it together with the few real shots. (a)~Faint dots are 500 generated images for the class Pine Warbler (t-SNE of DINOv2 features), colored by our VLM score. Solid dots are two subsets of 100, a random one (left) and ours (right). (b)~Accuracy gain of a classifier, ResNet-50 or fine-tuned Qwen2.5-VL-7B, trained on the $K$ real shots plus 100 synthetic images per class chosen by \ours rather than by random selection, averaged over four fine-grained datasets.}
\label{fig:teaser}
\end{center}%
\vspace{0.6em}
}]
\iftoggle{cvprfinal}{\def\thefootnote{$\dagger$}\footnotetext{Work was done during an internship at Amazon}}{}

\begin{abstract}

Image generation models are increasingly used to produce training data for classification tasks in which real data is scarce. Yet generated images do not always show the class they were generated for, and a classifier trained on them learns from the wrong examples. Such failures are common in fine-grained recognition, where classes differ by subtle cues and only a few real shots are available. Existing methods improve the generator or its prompts, but train on every image they sample. We instead select which generated images to train on. We sample a pool larger than the training budget, and greedily select the subset that jointly maximizes label correctness and visual diversity. To judge label correctness without a classifier of the target classes, which is the model we aim to train, we leverage vision-language models (VLMs), which bring broad prior knowledge. An off-the-shelf VLM is already a strong judge, and contrasting in-context examples drawn from the few real shots make it stronger. We show that a classifier trained with our selected images outperforms one trained on a random selection of generated images. On top of two few-shot generators, our selection improves the mean accuracy of three classification backbones in every setting, by 0.4--2.0 points with 5 real shots, and by 3.1 points with 2 for a ResNet-50. It also improves VLMs fine-tuned as the classifiers, by up to 4.7 points. The fewer the real shots, the more selection helps, and a selected subset often outperforms larger pools.

\end{abstract}

\section{Introduction} \label{sec:intro}

Image generation models now produce images realistic enough to serve as training data for recognition models~\cite{azizi2023synthetic,hammoud2024synthclip}. Yet, synthetic data has clear limits. Its benefit diminishes as more of it is added and, beyond a certain amount, it even hurts performance~\cite{azizi2023synthetic,wang2026difficulty}. Newer generators that produce more photorealistic and aesthetic images do not yield better training data either~\cite{adamkiewicz2026pretty}. What matters is thus not how much synthetic data we train on, nor how good it looks, but its quality as training data. We study this question in few-shot fine-grained classification, where real images are scarce and synthetic data is needed most.

Prior work improves synthetic data by targeting specific properties, such as its diversity~\cite{dunlap2023diversify,yang2026beyond}, its gap from the real data~\cite{kim2024datadream,yuan2023realfake, wang2025inversion}, the difficulty of its samples~\cite{wang2026difficulty}, or the preservation of the structure of real images~\cite{trabucco2024effective,michaeli2024advancing}. However, \emph{label correctness}, \ie whether a generated image actually depicts its intended class, has received less attention, especially as a criterion for choosing which generated images to train on. Existing methods encourage it only indirectly, by adapting the generator to the real shots~\cite{kim2024datadream,wang2025inversion,yang2026beyond,yuan2023realfake} or steering it with CLIP's zero-shot predictions~\cite{zhang2023expanding}, or verify it only coarsely, with filters based on CLIP or on a classifier trained on a few shots~\cite{he2023synthetic,michaeli2024advancing,dunlap2023diversify}.

Label correctness is particularly hard to achieve in fine-grained classification, where classes differ by subtle cues. With only a few shots per class, \eg rare species or industrial model types, generators often fail to render these cues and produce images with mixed inter-class characteristics or no identifiable instances (\cref{fig:failures}). Classifiers trained on the full real data indeed often fail to recognize the intended class in the images of a recent state-of-the-art few-shot generator~\cite{yang2026beyond} (\cref{sec:motivation}). Each such image enters training with a wrong label, which deep networks fit rather than ignore~\cite{zhang2017understanding,arpit2017closer}. Our goal is therefore to train on images that depict their intended class, without losing the diversity of the training set.

Here, we sample a pool larger than the training budget and select from it the subset that jointly maximizes label correctness and diversity (\cref{fig:teaser}). Unlike prior work, which pursues these properties through the generation itself, we enforce them after generation. This allows a stricter control of label correctness, while keeping the training set diverse. Since the selection treats the generator as a black box, it builds on existing methods that already target properties such as diversity or closeness to real data~\cite{kim2024datadream,yang2026beyond}.

The key to our approach is the judge of label correctness. A classifier trained on the few shots is not reliable for this task (see~\cref{sec:experiments}). It is the very model we seek to improve. We instead turn to vision-language models (VLMs), which have broad world knowledge. On their own, however, they struggle to tell fine-grained classes apart~\cite{zhang2024why,lawrence2026freely}. Judging is easier, since the VLM only verifies a given class, and even without examples it beats the judges of prior filters (\cref{subsec:exp-ablations}). We make it a stronger judge with in-context learning~\cite{alayrac2022flamingo,awadalla2023openflamingo}. We show the VLM a real shot of the intended class and a real shot of a competing class, and read off the likelihood it assigns to the intended class name. This requires no training and uses only the few real shots that are available anyway.

We apply our selection on top of two recent few-shot generation methods, DataDream~\cite{kim2024datadream} and BOB~\cite{yang2026beyond}, across four fine-grained benchmarks and three classification backbones and improve the mean accuracy in every setting. We find that the fewer the real shots, the more selection helps. For ResNet-50, it adds 3.1 points with 2 real shots per class, and 1.5 points with 5 (\cref{fig:curation}). Beyond standard classifiers, our selection also improves VLMs, when these are used as the classifier itself. For a fine-tuned Qwen2.5-VL-7B, it adds 2.7 and 0.6 points with 2 and 5 shots. Pushed further, to a single real shot per class, the gain grows to 4.7 points, from 76.4\% with random synthetic images to 81.1\%, and to 4.0 and 3.3 points for Gemma~3 12B and Ministral~3 8B (\cref{tab:vlm-cls}). Moreover, we show that selection can replace, or even outperform, training on larger, uncurated volumes. With 2 shots, 200 selected images outperform 400 random ones, and on CUB and Pets, 100 selected images can outperform the whole pool of 500 (\cref{fig:curation}). Our contributions are thus as follows:
\begin{itemize}[topsep=2pt,itemsep=1pt,parsep=0pt]
  \item \textbf{Label correctness as a selection criterion.} We show that a state-of-the-art few-shot generator does not ensure label correctness on fine-grained datasets, and propose to select the synthetic training images by their label correctness.
  \item \textbf{VLM as a judge.} We propose judging synthetic images for label correctness with a VLM and show its gains.
  \item \textbf{Balancing correctness and diversity.} We select the training subset by jointly maximizing label correctness and diversity, and show that both are needed.
  \item \textbf{Consistent improvements.} Our selection improves the training data of two generators on four fine-grained benchmarks, for three standard backbones and three VLM classifiers.
\end{itemize}

\begin{figure}[!t]
\centering
\newcommand{\flabr}[1]{\rotatebox{90}{\parbox[b]{\ffh}{\centering\scriptsize #1}}}
\ifdefined\ffh\else\newlength{\ffh}\fi\ifdefined\flw\else\newlength{\flw}\fi\ifdefined\fft\else\newlength{\fft}\fi
\newcommand{\fsetup}{\setlength{\ffh}{2cm}\settowidth{\flw}{\flabr{Real:\\intended class}}\setlength{\fft}{\dimexpr(\linewidth-\flw-10pt)*92/400\relax}\setlength{\ffh}{0.75\fft}}
\newcommand{\flab}[1]{\makebox[\flw][c]{\flabr{#1}}}
\newcommand{\fpic}[2][]{\tikz[baseline=0pt]{\node[inner sep=0,anchor=south west] (i) at (0,0) {\includegraphics[width=\fft]{figs/failures/#2.jpg}};\begin{scope}[x={(i.south east)},y={(i.north west)}]#1\end{scope}}}
\newcommand{\fhl}[4]{\draw[yellow!90!orange, line width=0.6pt] (#1,{1-#4}) rectangle (#3,{1-#2});}
\newcommand{\fname}[1]{\makebox[\fft][c]{\fontsize{5.8}{7}\selectfont #1}}
\newcommand{\fnameb}[1]{\makebox[\fft][c]{\fontsize{5.8}{7}\selectfont #1}}
\newcommand{\frow}[2]{{\setlength{\fboxsep}{2pt}\colorbox{#1}{#2}}}
\newcommand{\fplain}[1]{\frow{white}{#1}}
\newcommand{\fsp}{\hspace{1.5pt}}
\setlength{\lineskip}{0pt}
\fsetup
\makebox[\linewidth][l]{\footnotesize\textbf{(a)} Wrong class}\\[2pt]
\makebox[\linewidth][c]{\hspace{\dimexpr\flw+3.5pt\relax}\fname{Newfoundland}\fsp\fname{Chestnut-sided Warbler}\fsp\fname{Falcon 900}\fsp\fname{Hyundai Veracruz}}\\[1pt]
\fplain{\flab{Real:\\intended class}\fsp\fpic{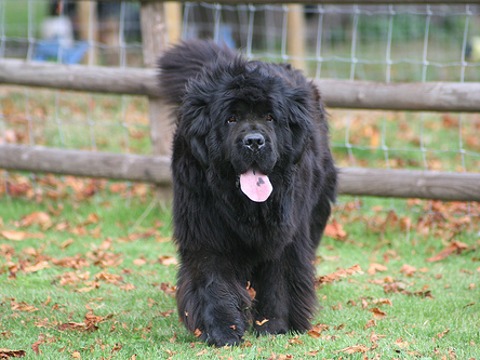}\fsp\fpic[\fhl{0.43}{0.31}{0.59}{0.55}]{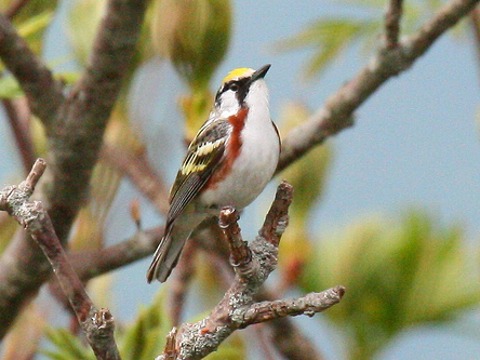}\fsp\fpic[\fhl{0.57}{0.32}{0.81}{0.50}]{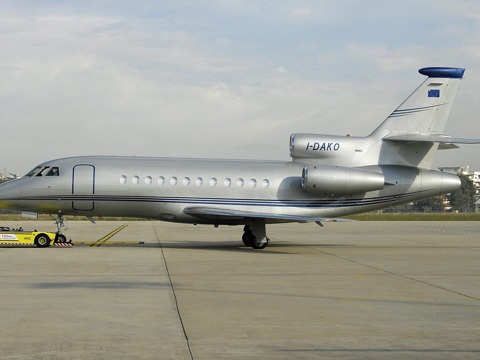}\fsp\fpic[\fhl{0.08}{0.32}{0.44}{0.48}]{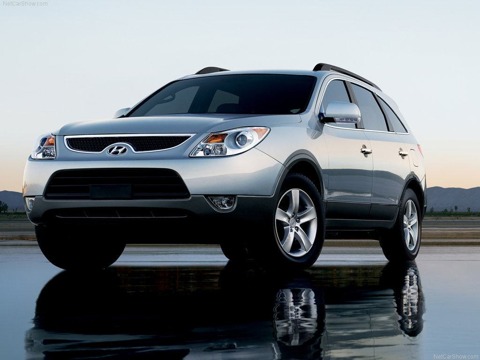}}\\[1pt]
\frow{black!28}{\flab{\textbf{Generated}}\fsp\fpic{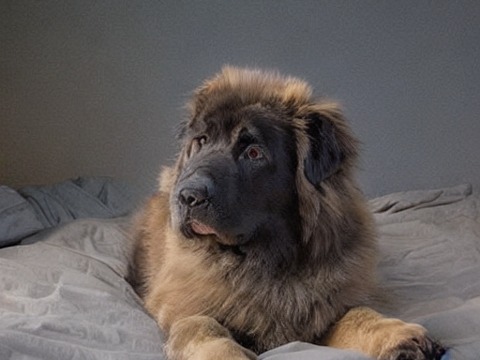}\fsp\fpic[\fhl{0.54}{0.25}{0.68}{0.50}]{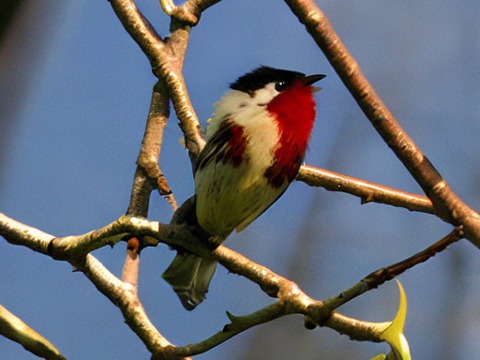}\fsp\fpic[\fhl{0.66}{0.24}{0.94}{0.44}]{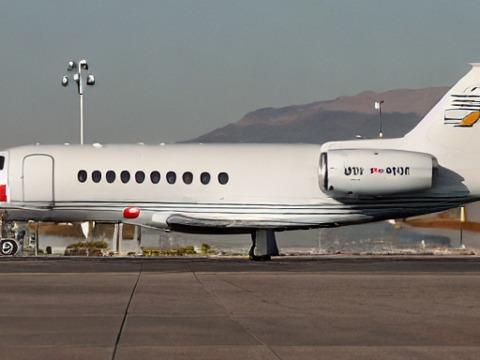}\fsp\fpic[\fhl{0.00}{0.47}{0.29}{0.67}]{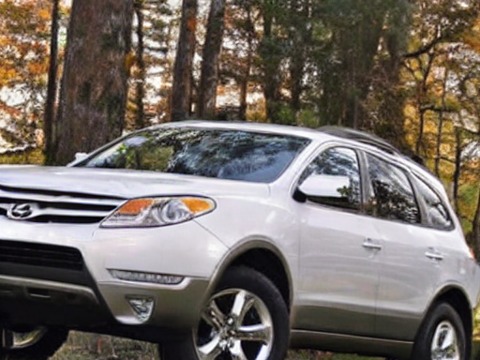}}\\[1pt]
\fplain{\flab{Real:\\depicted class}\fsp\fpic{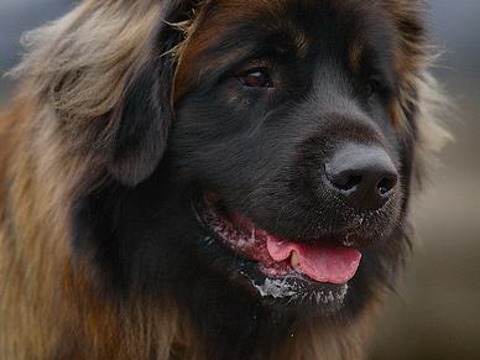}\fsp\fpic[\fhl{0.37}{0.18}{0.51}{0.44}]{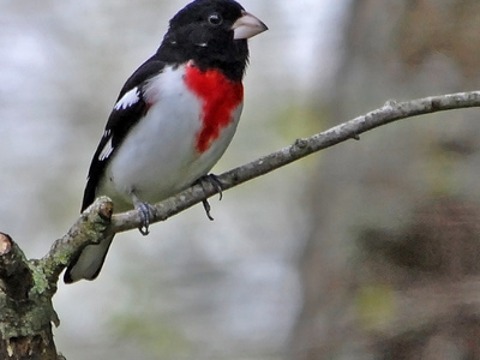}\fsp\fpic{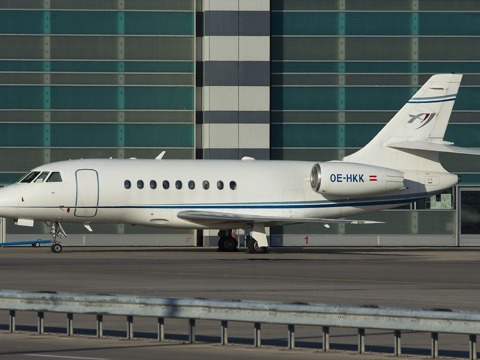}\fsp\fpic[\fhl{0.07}{0.42}{0.36}{0.64}]{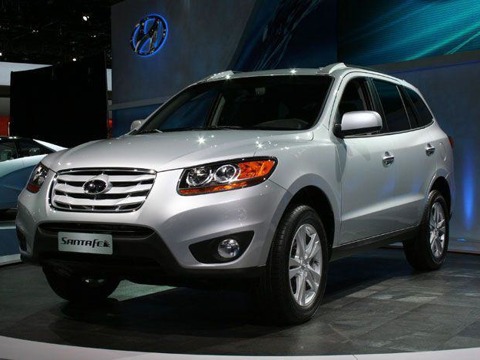}}\\[-6pt]
\makebox[\linewidth][c]{\hspace{\dimexpr\flw+3.5pt\relax}\fnameb{Leonberger}\fsp\fnameb{Rose-breasted Grosbeak}\fsp\fnameb{Falcon 2000}\fsp\fnameb{Hyundai Santa Fe}}\\[6pt]
\makebox[\linewidth][l]{\footnotesize\textbf{(b)} No identifiable instance}\\[2pt]
\makebox[\linewidth][c]{\hspace{\dimexpr\flw+3.5pt\relax}\fname{Scottish Terrier}\fsp\fname{Slaty-backed Gull}\fsp\fname{Ford Ranger SuperCab}\fsp\fname{Panavia Tornado}}\\[1pt]
\fplain{\flab{Real:\\intended class}\fsp\fpic{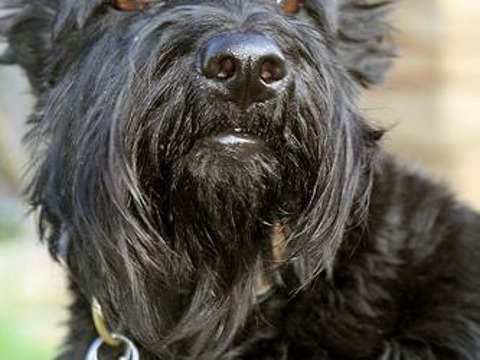}\fsp\fpic{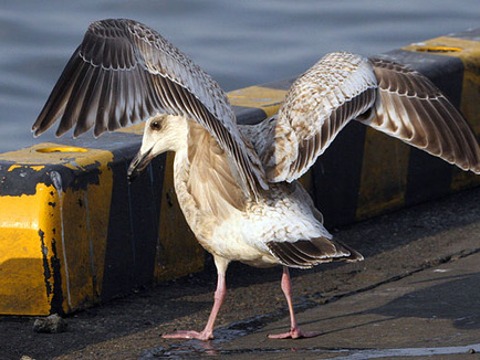}\fsp\fpic{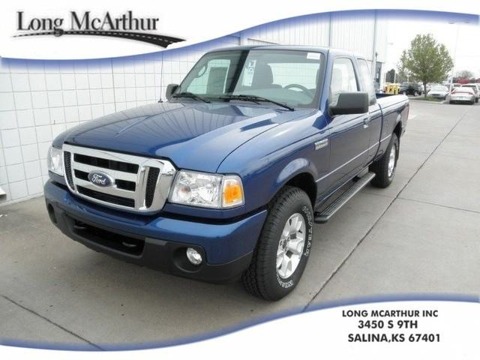}\fsp\fpic{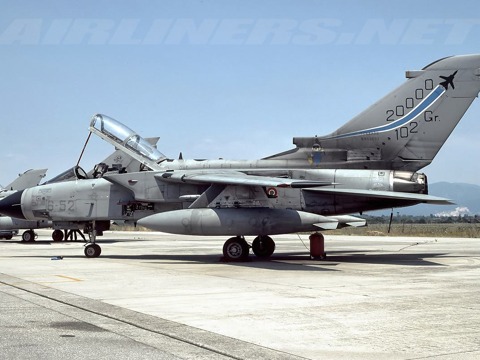}}\\[1pt]
\frow{black!28}{\flab{\textbf{Generated}}\fsp\fpic{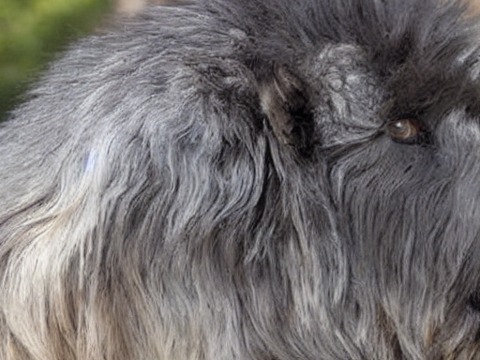}\fsp\fpic{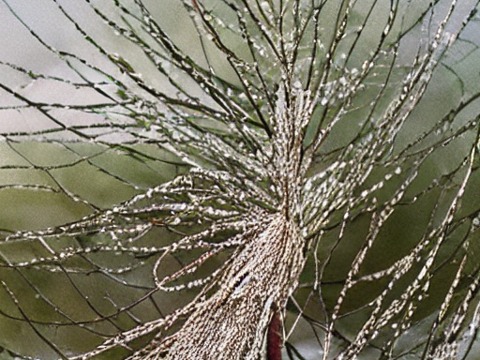}\fsp\fpic{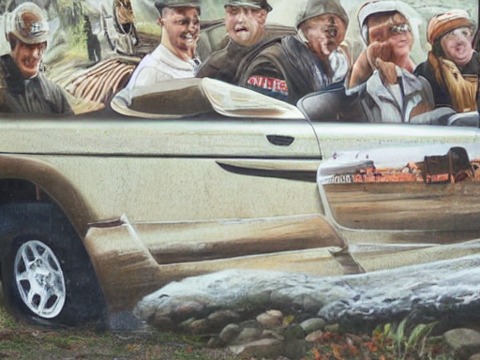}\fsp\fpic{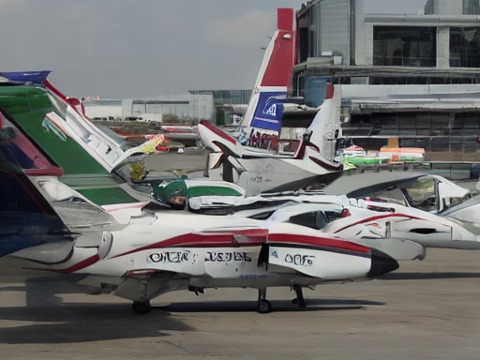}}
\caption{\textbf{Synthetic images are not always of the class they were generated for.} Each column shows a real image of the intended class (top) and an image \emph{generated} for that class using BOB~\cite{yang2026beyond} (shaded). \textbf{(a)} The generated image shows a similar class, shown by a real image of that class below. \textbf{(b)} The generated image shows no recognizable instance of its class.}
\label{fig:failures}
\end{figure}

\section{Related Work}
\label{sec:related}

\paragraph{Synthetic training data.}
Text-to-image models now generate realistic images under fine control~\cite{zhang2023adding}, and are increasingly used to produce training data for recognition models~\cite{azizi2023synthetic, hammoud2024synthclip, yang2023freemask, li2023synthetic, trabucco2024effective, michaeli2024advancing}. In the few-shot setting, several works adapt the generator to the available real images. DataDream~\cite{kim2024datadream} fine-tunes low-rank adapters~\cite{hu2022lora} on the few shots of each class to capture its fine-grained cues, and BOB~\cite{yang2026beyond} conditions generation on the backgrounds and poses of the real shots and varies them to increase diversity. These methods and others~\cite{wang2026difficulty, yuan2023realfake, wang2025inversion} shape what the generator samples, but then train on every image it produces, including those that do not depict their intended class.

\paragraph{Label correctness and diversity.} 
In image generation, label correctness, or condition following, is often tackled at sampling time~\cite{chefer2023attend} or with an external model~\cite{ghosh2023geneval, gilo2026flowbender}. Diversity is also promoted at sampling time~\cite{corso2024particle, sadat2024cads, kynkaanniemi2024applying, dallasen2026increasing} or through prompts~\cite{dunlap2023diversify, fan2024scaling}. With few exceptions~\cite{dallasen2026increasing,wang2025inversion,liu2026hohe}, the two, however, are addressed separately. Other works filter the images after generation. \citet{he2023synthetic} and SaSPA~\cite{michaeli2024advancing} discard low-confidence images, scored by CLIP or by a classifier trained on the available real data, and DISEF~\cite{dacosta2023diversified} keeps images whose CLIP zero-shot prediction matches the intended class. Such filters catch gross failures, \eg a missing object, but not inter-class confusions. ALIA~\cite{dunlap2023diversify} also removes edits that such a classifier predicts with high confidence, as unchanged or as resembling another class, but a classifier trained on a few real shots is itself unreliable. CoDA~\cite{zhou2025coda} verifies generated images with a VLM, discarding those that lack any of a list of class features, but compares each image with textual features rather than with real images, and does not consider the diversity of the kept set. \citet{liu2026hohe} select a subset of a generated pool by a weighted sum of fidelity and diversity, but measure both by embedding similarity to the full real training set, which is unavailable in the few-shot setting. More broadly, subset selection has been studied through coresets~\cite{sener2018coreset,mirzasoleiman2020craig}, data pruning~\cite{paul2021datadiet,sorscher2022beyond}, and objectives that trade the quality of each item against the diversity of the set~\cite{kulesza2012dpp,carbonell1998mmr}, as our joint score does, but none of them targets the label correctness of generated images. We instead select for label correctness and diversity jointly, with a judge that needs no classifier of the target classes.

\paragraph{VLMs for fine-grained recognition and as judges.}
VLMs know the names of many fine-grained classes, but struggle to visually tell them apart~\cite{zhang2024why, lawrence2026freely}. In-context examples, interleaved with the query~\cite{alayrac2022flamingo} and retrieved by image similarity~\cite{yang2022empirical,awadalla2023openflamingo}, adapt them to a task without training. VQAScore~\cite{lin2024vqascore} scores a generated image by the likelihood of a positive answer to whether it matches its prompt, and VIEScore~\cite{ku2024viescore} and DreamBench++~\cite{peng2025dreambenchpp} prompt a VLM to rate it. These judges evaluate generators rather than select training data. Methods for learning with noisy labels detect mislabeled samples from the training dynamics of the classifier itself~\cite{han2018coteaching,li2020dividemix,northcutt2021confident}, which is unreliable with only a few real shots. NoiseGPT~\cite{wang2024noisegpt} detects noisy labels in real datasets by prompting a VLM with an exemplar of the labeled class and one of another class, and scores the label by how much the answer changes under feature perturbations. We instead judge synthetic images against their nearest real shots of the intended class and of the class they most resemble, and use the scores to select a diverse training subset.

\section{Label Errors in Synthetic Data} 
\label{sec:motivation}

\begin{figure}[t]
\centering
\definecolor{pgcorrect}{HTML}{DADADA}\definecolor{pgconf}{HTML}{D55E00}\definecolor{pgnone}{HTML}{7FB8E0}
\begin{tikzpicture}
\begin{axis}[xbar stacked, bar width=7.5pt, scale only axis, width=0.315\linewidth, height=2.1cm,
  xmin=0, xmax=100, ymin=0.4, ymax=4.6, y dir=reverse, ytick=\empty,
  axis x line*=bottom, axis y line=none, xtick={0,25,50,75,100}, xticklabels={0,,50,,100\%},
  tick label style={font=\scriptsize}, major tick length=0pt, clip=false,
  title={5 shots}, title style={font=\scriptsize, yshift=-4pt}]
\addplot[fill=pgcorrect, draw=white, line width=0.5pt] coordinates {(53.2,1) (63.7,2) (82.5,3) (85.2,4)};
\addplot[fill=pgconf, draw=white, line width=0.5pt, point meta=explicit symbolic, nodes near coords, nodes near coords style={font=\tiny, color=white, anchor=center}] coordinates {(29.1,1)[29] (18.9,2)[19] (10.8,3)[11] (12.8,4)[13]};
\addplot[fill=pgnone, draw=white, line width=0.5pt] coordinates {(17.7,1) (17.4,2) (6.7,3) (2.0,4)};
\node[font=\scriptsize, anchor=east] at (axis cs:-2,1) {Aircraft};
\node[font=\scriptsize, anchor=east] at (axis cs:-2,2) {CUB};
\node[font=\scriptsize, anchor=east] at (axis cs:-2,3) {Cars};
\node[font=\scriptsize, anchor=east] at (axis cs:-2,4) {Pets};
\node[font=\scriptsize\bfseries, color=pgconf, anchor=west] at (axis cs:101,1) {47\%};
\node[font=\scriptsize\bfseries, color=pgconf, anchor=west] at (axis cs:101,2) {36\%};
\node[font=\scriptsize\bfseries, color=pgconf, anchor=west] at (axis cs:101,3) {18\%};
\node[font=\scriptsize\bfseries, color=pgconf, anchor=west] at (axis cs:101,4) {15\%};
\end{axis}
\begin{axis}[xbar stacked, bar width=7.5pt, scale only axis, width=0.315\linewidth, height=2.1cm,
  xmin=0, xmax=100, ymin=0.4, ymax=4.6, y dir=reverse, ytick=\empty,
  axis x line*=bottom, axis y line=none, xtick={0,25,50,75,100}, xticklabels={0,,50,,100\%},
  tick label style={font=\scriptsize}, major tick length=0pt, clip=false,
  title={10 shots}, title style={font=\scriptsize, yshift=-4pt}, xshift=0.46\linewidth]
\addplot[fill=pgcorrect, draw=white, line width=0.5pt] coordinates {(59.4,1) (67.3,2) (86.2,3) (85.4,4)};
\addplot[fill=pgconf, draw=white, line width=0.5pt, point meta=explicit symbolic, nodes near coords, nodes near coords style={font=\tiny, color=white, anchor=center}] coordinates {(25.8,1)[26] (17.1,2)[17] (8.5,3)[9] (12.6,4)[13]};
\addplot[fill=pgnone, draw=white, line width=0.5pt] coordinates {(14.8,1) (15.6,2) (5.3,3) (2.0,4)};
\node[font=\scriptsize\bfseries, color=pgconf, anchor=west] at (axis cs:101,1) {41\%};
\node[font=\scriptsize\bfseries, color=pgconf, anchor=west] at (axis cs:101,2) {33\%};
\node[font=\scriptsize\bfseries, color=pgconf, anchor=west] at (axis cs:101,3) {14\%};
\node[font=\scriptsize\bfseries, color=pgconf, anchor=west] at (axis cs:101,4) {15\%};
\end{axis}
\node[anchor=north, font=\scriptsize, inner sep=0pt] at ([yshift=-4pt]current bounding box.south) {%
  \textcolor{pgcorrect}{\rule{1.6ex}{1.6ex}}\,correct\hspace{7pt}%
  \textcolor{pgconf}{\rule{1.6ex}{1.6ex}}\,confused\hspace{7pt}%
  \textcolor{pgnone}{\rule{1.6ex}{1.6ex}}\,no agreement\hspace{7pt}%
  \textcolor{pgconf}{\textbf{\%}}\,incorrect};
\end{tikzpicture}
\vspace{-4pt}
\caption{\textbf{A committee of real-data classifiers rejects many generated images.} We use three classifiers as a committee to label the 500 synthetic images per class that BOB~\cite{yang2026beyond} generates from 5 (left) or 10 (right) real shots per class. A synthetic image is \emph{correct} if at least two classifiers predict its intended class, \emph{confused} if at least two agree on the same other class, and \emph{no agreement} otherwise. As the classifiers never saw synthetic images in training, the shares are only a qualitative indication (\cref{sec:suppl-correct}).}
\label{fig:pool-labels}
\end{figure}

\begin{figure*}[t]
\centering
\includegraphics[width=\textwidth]{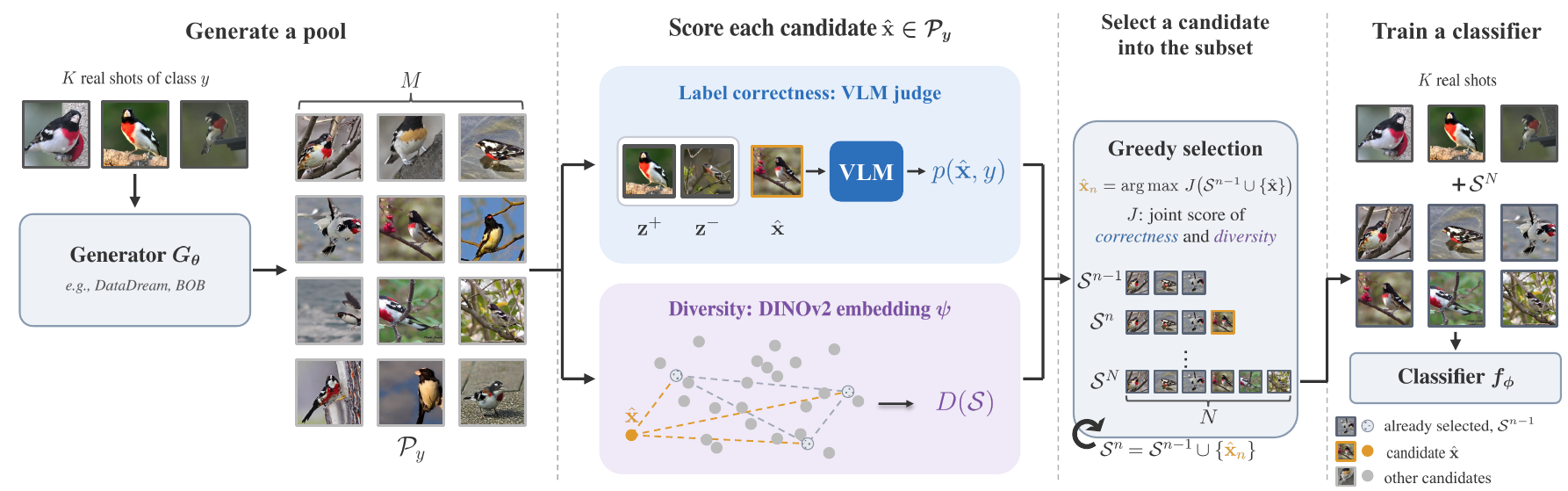}
\caption{\textbf{Our Method.} An existing few-shot generator $G_\theta$ samples a pool of $M$ candidate images $\mathcal{P}_y$ of class $y$. Each candidate $\hat{\rvx}$ is scored once. A frozen VLM (blue, top) scores its label correctness $p(\hat{\rvx},y)$, given the real shot of $y$ ($\rvz^{+}$) and of another class ($\rvz^{-}$) nearest to $\hat{\rvx}$. DINOv2 (purple, bottom) gives its distances to the other images, shown here to the already selected ones (dotted). Selection is then greedy. Step $n$ adds the candidate $\hat{\rvx}_n$ that maximizes the joint score $J(\mathcal{S}^{n-1}\cup\{\hat{\rvx}\})$, where $J=P^wD$ is the weighted product of the mean score $P$ and the mean pairwise distance $D$ of the set. This step repeats ($\circlearrowright$) until $|\mathcal{S}|=N$. The selection is run independently for every class, and the classifier is trained on the $K$ real shots and the selected $\mathcal{S}^N$ of all classes. This figure shows a genuine example of a single class $y$, a ``Rose-breasted Grosbeak'', from CUB-200~\cite{wah2011caltech}.}
  \label{fig:method}
\end{figure*}

Fine-grained classes are separated by subtle visual cues, and a generator adapted to only a few real shots~\cite{kim2024datadream, yang2026beyond} may not always render them correctly. The result is either an image that resembles a neighboring class (\cref{fig:failures}a) or one in which no instance of the intended class can be identified (\cref{fig:failures}b). To estimate how frequent such failures are, we generate $M = 500$ images per class with BOB~\cite{yang2026beyond}, a state-of-the-art generator of synthetic training data. Synthetic images come with no ground-truth labels, and annotating fine-grained classes by hand requires experts. We therefore label each image with a committee of three classifiers, trained on the full real data and applied to the synthetic images (\cref{fig:pool-labels}). The committee is imperfect, as its classifiers are not fully accurate and synthetic images differ from real ones, but its agreement still gives a coarse view of label correctness  (\cref{sec:suppl-correct}). The shares of \cref{fig:pool-labels} are therefore only a qualitative indication. They show, however, that on every dataset a sizable part of the pool is not recognized as its intended class, often because it is taken for another class, and that this changes only moderately from 5 to 10 real shots. Such images provide supervision that conflicts with the correctly labeled real data. 

Domain adaptation theory provides an additional view of this problem. \citet{bendavid2010theory} showed that when training jointly on two distributions, the error on one distribution is bounded in part by the disagreement between the labels of the two distributions, which mislabeled synthetic images raise. Further details are in~\cref{sec:suppl-da}.

\section{Method} \label{sec:method}

Suppose we are given $K$ real images of each of $C$ classes, and a classifier $f_\phi : \mathcal{X} \to \mathcal{Y}$ to be trained on them, where $\mathcal{X}$ is the image space and $\mathcal{Y} = \{1, \dots, C\}$ is the set of classes. Our goal is to maximize the accuracy of $f_\phi$ on real test images.
To this end, we use a generator $G_\theta$ adapted to the real images by an existing few-shot generation method (\eg \cite{kim2024datadream,yang2026beyond}). We treat $G_\theta$ as a black box, and make no assumption on how it was adapted. For each class $y$, it generates a pool  $\mathcal{P}_y = \{\hat\rvx_m\}_{m=1}^{M}$ of $M$ synthetic images $\hat\rvx \sim G_\theta(y)$, where the hat marks that $\hat\rvx$ may not depict its intended class. Since many of them indeed do not (\cref{sec:motivation}), we do not train on the entire pool. Instead, we select from it a subset  $\mathcal{S}_y^N \subset \mathcal{P}_y$ of $N < M$ images, and train $f_\phi$ on the $K$ real images and the $N$ selected images of every class, as in prior work~\cite{kim2024datadream,yang2026beyond}. This pipeline is illustrated in \cref{fig:method}.

In \cref{sec:selection}, we select the subset by maximizing a joint objective of label correctness and diversity, and in \cref{subsec:vlm}, we describe how we judge label correctness with a VLM. Hereafter, we drop the subscript $y$.

\subsection{Selection for Label Correctness and Diversity}
\label{sec:selection}

\subsubsection{Selection objective}
Our selection objective jointly maximizes correctness and diversity. In generation, stronger guidance or truncation makes images more faithful to their class but less varied~\cite{fan2024scaling,sariyildiz2023fake,ravuri2019classification}. Selection faces the same trade-off. In the extreme, keeping only the images the judge is most confident about yields the most typical images of the class, which resemble each other. We therefore score each property and combine the two scores into a joint objective.

\paragraph{Label correctness.} 
We assume a judge that assigns every synthetic image $\hat\rvx$ a score $p(\hat\rvx, y) \in [0,1]$, higher when $\hat\rvx$ is more likely to depict its intended class $y$. A natural judge would be a classifier, scoring $\hat\rvx$ by the probability it assigns to $y$. In our setting, however, a classifier trained on few shots is the very one we seek to improve, and a reliable one would require additional data. \Cref{subsec:vlm} builds the judge from a VLM instead. The score need not be a probability, since it is only compared within a class, where rescaling it does not change the selection. The label correctness $P(\mathcal{S})$ of a set $\mathcal{S}$ is the mean score of its images (\cref{eq:P}).

\paragraph{Diversity.}  In contrast, diversity is a property of a set rather than of an individual image. Within each class, we measure the visual diversity of the images. We use a vision embedding model $\psi : \mathcal{X} \to \mathbb{R}^{m}$ that extracts a visual descriptor $\psi(\rvx)$ of any image, real or synthetic, together with a distance $d(\cdot, \cdot)$ in the embedding space. The diversity $D(\mathcal{S})$ of a set is the mean pairwise distance between the images of the set (\cref{eq:D}). In practice, we use DINOv2~\cite{oquab2023dinov2} as the embedding model and the cosine distance $d(\mathbf{u}, \mathbf{v}) = 1 - \mathbf{u}^{\top}\mathbf{v} / (\|\mathbf{u}\|\,\|\mathbf{v}\|)$.

\paragraph{Joint score.}
For a set $\mathcal{S} = \{\hat\rvx_1, \dots, \hat\rvx_n\}$, the two scores are therefore
\begin{align}
P(\mathcal{S}) &= \frac{1}{n} \sum_{i=1}^{n} p(\hat\rvx_i, y), \label{eq:P} \\
D(\mathcal{S}) &= \frac{2}{n(n-1)} \sum_{1 \le i < j \le n} d\big(\psi(\hat\rvx_i), \psi(\hat\rvx_j)\big), \label{eq:D}
\end{align}
with $D(\mathcal{S}) = 0$ for $n < 2$. We combine them into the joint score
\begin{equation}
J(\mathcal{S}) = P(\mathcal{S})^{w}\, D(\mathcal{S}),
\label{eq:objective}
\end{equation}
where the exponent $w > 0$ sets the weight of label correctness relative to diversity. A larger $w$ favors label correctness, and a smaller one favors diversity. The product rewards sets that are good in both. 

\subsubsection{Greedy selection} \label{subsubsec:greedy}

Maximizing \cref{eq:objective} exactly over all $\binom{M}{N}$ subsets is intractable, so we build $\mathcal{S}^N$ greedily. Starting from $\mathcal{S}^0 = \emptyset$, step $n = 1,\dots,N$ adds the candidate that maximizes the joint score of the enlarged set,
\begin{equation}
\hat\rvx_n = \argmax_{\hat\rvx \in \mathcal{P} \setminus \mathcal{S}^{n-1}}
J\big(\mathcal{S}^{n-1} \cup \{\hat\rvx\}\big),
\quad \mathcal{S}^n = \mathcal{S}^{n-1} \cup \{\hat\rvx_n\}.
\label{eq:greedy}
\end{equation}
Each step thus adds the image that best balances being label-correct and being different from the images already selected. Since $D$ vanishes for a single image, all candidates tie at the
first step. Ties are broken in favor of the higher score $p$, so the first image selected is
the most label-correct one. After $N$ steps, $\mathcal{S}^N$ holds the $N$ images we train on. The score $p$ of each candidate is computed once, before selection starts.

\begin{table*}[t]
	\centering
	\footnotesize
	\setlength{\tabcolsep}{2.9pt}
	\begin{tabular}{@{}c@{\hspace{6pt}}lcccccccccc@{\hspace{6pt}}cccccccccc@{}}
		\toprule
		& & \multicolumn{10}{c}{5 shots} & \multicolumn{10}{c}{10 shots} \\
		\cmidrule(lr){3-12} \cmidrule(l){13-22}
		& & \multicolumn{2}{c}{Aircraft} & \multicolumn{2}{c}{CUB} & \multicolumn{2}{c}{Cars} & \multicolumn{2}{c}{Pets} & \multicolumn{2}{c}{Mean} & \multicolumn{2}{c}{Aircraft} & \multicolumn{2}{c}{CUB} & \multicolumn{2}{c}{Cars} & \multicolumn{2}{c}{Pets} & \multicolumn{2}{c}{Mean} \\
		\cmidrule(lr){3-4} \cmidrule(lr){5-6} \cmidrule(lr){7-8} \cmidrule(lr){9-10} \cmidrule(lr){11-12} \cmidrule(lr){13-14} \cmidrule(lr){15-16} \cmidrule(lr){17-18} \cmidrule(lr){19-20} \cmidrule(lr){21-22}
		& Method & 1.5 & 2.1 & 1.5 & 2.1 & 1.5 & 2.1 & 1.5 & 2.1 & 1.5 & 2.1 & 1.5 & 2.1 & 1.5 & 2.1 & 1.5 & 2.1 & 1.5 & 2.1 & 1.5 & 2.1 \\
		\midrule
		 & \textit{real only} & \multicolumn{2}{c}{\textit{38.2}} & \multicolumn{2}{c}{\textit{49.2}} & \multicolumn{2}{c}{\textit{57.3}} & \multicolumn{2}{c}{\textit{86.2}} & \multicolumn{2}{c}{\textit{57.7}} & \multicolumn{2}{c}{\textit{54.4}} & \multicolumn{2}{c}{\textit{65.3}} & \multicolumn{2}{c}{\textit{80.1}} & \multicolumn{2}{c}{\textit{89.3}} & \multicolumn{2}{c}{\textit{72.3}} \\
		\palerulefrom{2-22}
		 & DataDream~\citep{kim2024datadream} & 53.9 & 54.4 & 65.4 & 67.5 & 85.4 & 86.7 & 86.3 & 86.3 & 72.8 & 73.7 & 69.7 & 69.4 & 76.4 & 77.7 & 90.7 & 91.0 & 88.7 & 88.0 & 81.4 & 81.5 \\
		 & DataDream $+$ \ours & 55.8 & 54.6 & 67.9 & 69.7 & 87.7 & 88.5 & 86.7 & 86.6 & 74.5 & 74.8 & 69.7 & 70.2 & 77.9 & 78.5 & \underline{92.0} & 92.1 & \underline{89.4} & 88.3 & 82.2 & 82.3 \\
		\oraclerow \cellcolor{white} & \quad \textit{oracle selection} & \textit{56.1} & \textit{55.9} & \textit{69.1} & \textit{71.0} & \textit{88.5} & \textit{88.8} & \textit{87.3} & \textit{86.4} & \textit{75.2} & \textit{75.5} & \textit{70.0} & \textit{70.5} & \textit{79.1} & \textit{79.7} & \textit{92.3} & \textit{92.4} & \textit{88.9} & \textit{88.7} & \textit{82.6} & \textit{82.8} \\
		\palerulefrom{2-22}
		 & BOB~\citep{yang2026beyond} & \underline{59.3} & \underline{59.1} & \underline{70.2} & \underline{71.5} & \underline{89.0} & \underline{89.2} & \underline{87.4} & \underline{87.2} & \underline{76.5} & \underline{76.8} & \underline{72.7} & \underline{73.1} & \underline{79.2} & \underline{78.8} & 91.9 & \underline{92.5} & 88.7 & \underline{88.8} & \underline{83.1} & \underline{83.3} \\
		 & BOB $+$ \ours & \textbf{60.9} & \textbf{60.3} & \textbf{72.5} & \textbf{73.2} & \textbf{90.0} & \textbf{90.3} & \textbf{88.8} & \textbf{88.7} & \textbf{78.0} & \textbf{78.1} & \textbf{73.1} & \textbf{74.5} & \textbf{79.8} & \textbf{80.0} & \textbf{92.5} & \textbf{93.2} & \textbf{90.2} & \textbf{89.8} & \textbf{83.9} & \textbf{84.4} \\
		\oraclerow \cellcolor{white}\multirow{-7}{*}{\rotatebox[origin=c]{90}{\textit{ResNet-50}}} & \quad \textit{oracle selection} & \textit{62.9} & \textit{61.0} & \textit{73.7} & \textit{74.7} & \textit{90.6} & \textit{90.9} & \textit{88.3} & \textit{89.1} & \textit{78.9} & \textit{78.9} & \textit{74.0} & \textit{74.0} & \textit{81.0} & \textit{81.0} & \textit{92.8} & \textit{93.4} & \textit{89.2} & \textit{90.1} & \textit{84.3} & \textit{84.6} \\
		\midrule
		 & \textit{real only} & \multicolumn{2}{c}{\textit{41.7}} & \multicolumn{2}{c}{\textit{68.0}} & \multicolumn{2}{c}{\textit{79.9}} & \multicolumn{2}{c}{\textit{92.8}} & \multicolumn{2}{c}{\textit{70.6}} & \multicolumn{2}{c}{\textit{54.9}} & \multicolumn{2}{c}{\textit{72.5}} & \multicolumn{2}{c}{\textit{83.7}} & \multicolumn{2}{c}{\textit{93.3}} & \multicolumn{2}{c}{\textit{76.1}} \\
		\palerulefrom{2-22}
		 & DataDream~\citep{kim2024datadream} & 51.4 & 51.2 & 70.7 & 71.7 & 84.7 & 84.7 & 91.8 & 92.0 & 74.7 & 74.9 & 64.5 & 65.5 & 78.4 & 78.2 & 90.1 & 90.1 & \textbf{93.5} & 92.4 & 81.6 & 81.5 \\
		 & DataDream $+$ \ours & 53.0 & 50.6 & 72.1 & 72.2 & 85.9 & 86.1 & \underline{92.3} & 92.1 & 75.8 & 75.3 & 65.9 & 65.2 & 78.9 & 79.6 & 91.2 & 91.1 & \underline{93.4} & \underline{93.1} & 82.3 & 82.3 \\
		\oraclerow \cellcolor{white} & \quad \textit{oracle selection} & \textit{53.9} & \textit{51.9} & \textit{71.9} & \textit{73.1} & \textit{87.2} & \textit{86.8} & \textit{92.1} & \textit{91.5} & \textit{76.3} & \textit{75.8} & \textit{66.5} & \textit{66.4} & \textit{80.0} & \textit{80.0} & \textit{91.1} & \textit{91.1} & \textit{93.3} & \textit{93.2} & \textit{82.7} & \textit{82.7} \\
		\palerulefrom{2-22}
		 & BOB~\citep{yang2026beyond} & \underline{56.7} & \underline{56.2} & \underline{75.2} & \underline{75.9} & \underline{88.4} & \underline{88.7} & \textbf{92.5} & \underline{92.6} & \underline{78.2} & \underline{78.4} & \underline{69.5} & \underline{67.8} & \underline{81.0} & \underline{80.0} & \underline{91.5} & \underline{91.9} & 93.2 & 92.8 & \underline{83.8} & \underline{83.1} \\
		 & BOB $+$ \ours & \textbf{58.1} & \textbf{57.6} & \textbf{76.5} & \textbf{77.1} & \textbf{88.8} & \textbf{89.4} & \underline{92.3} & \textbf{92.7} & \textbf{78.9} & \textbf{79.2} & \textbf{69.9} & \textbf{69.0} & \textbf{82.2} & \textbf{81.7} & \textbf{91.7} & \textbf{92.5} & \underline{93.4} & \textbf{93.2} & \textbf{84.3} & \textbf{84.1} \\
		\oraclerow \cellcolor{white}\multirow{-7}{*}{\rotatebox[origin=c]{90}{\textit{CLIP ViT-B/16}}} & \quad \textit{oracle selection} & \textit{60.0} & \textit{59.8} & \textit{77.0} & \textit{78.1} & \textit{89.6} & \textit{89.9} & \textit{92.3} & \textit{92.9} & \textit{79.7} & \textit{80.1} & \textit{70.5} & \textit{70.8} & \textit{82.7} & \textit{82.7} & \textit{92.2} & \textit{92.4} & \textit{93.4} & \textit{93.3} & \textit{84.7} & \textit{84.8} \\
		\midrule
		 & \textit{real only} & \multicolumn{2}{c}{\textit{40.6}} & \multicolumn{2}{c}{\textit{38.3}} & \multicolumn{2}{c}{\textit{52.2}} & \multicolumn{2}{c}{\textit{77.1}} & \multicolumn{2}{c}{\textit{52.0}} & \multicolumn{2}{c}{\textit{58.8}} & \multicolumn{2}{c}{\textit{64.4}} & \multicolumn{2}{c}{\textit{81.2}} & \multicolumn{2}{c}{\textit{84.6}} & \multicolumn{2}{c}{\textit{72.3}} \\
		\palerulefrom{2-22}
		 & DataDream~\citep{kim2024datadream} & 56.7 & 53.8 & 67.1 & 66.0 & 85.8 & 86.4 & 82.0 & 78.9 & 72.9 & 71.3 & 71.3 & 70.6 & 79.4 & 80.3 & 91.8 & 92.3 & 85.2 & 85.8 & 81.9 & 82.2 \\
		 & DataDream $+$ \ours & 59.3 & 56.0 & 68.9 & 66.9 & 87.8 & 88.6 & 83.5 & 80.1 & 74.9 & 72.9 & 72.2 & 72.0 & 80.0 & 80.5 & \underline{92.8} & 92.9 & 86.7 & 86.3 & 82.9 & 82.9 \\
		\oraclerow \cellcolor{white} & \quad \textit{oracle selection} & \textit{59.4} & \textit{56.5} & \textit{69.3} & \textit{67.3} & \textit{87.9} & \textit{88.8} & \textit{83.3} & \textit{80.3} & \textit{75.0} & \textit{73.2} & \textit{72.8} & \textit{72.1} & \textit{80.8} & \textit{81.2} & \textit{92.9} & \textit{93.0} & \textit{85.6} & \textit{85.9} & \textit{83.0} & \textit{83.0} \\
		\palerulefrom{2-22}
		 & BOB~\citep{yang2026beyond} & \underline{62.0} & \underline{61.6} & \underline{71.3} & \underline{71.1} & \underline{88.0} & \underline{89.2} & \underline{86.6} & \underline{86.5} & \underline{77.0} & \underline{77.1} & \textbf{75.5} & \underline{74.2} & \underline{81.8} & \underline{81.2} & 92.7 & \underline{93.4} & \underline{87.4} & \underline{89.3} & \underline{84.3} & \underline{84.5} \\
		 & BOB $+$ \ours & \textbf{63.1} & \textbf{62.5} & \textbf{73.4} & \textbf{72.4} & \textbf{89.0} & \textbf{90.1} & \textbf{88.5} & \textbf{87.8} & \textbf{78.5} & \textbf{78.2} & \underline{75.1} & \textbf{75.6} & \textbf{82.4} & \textbf{82.2} & \textbf{93.4} & \textbf{93.9} & \textbf{89.5} & \textbf{89.9} & \textbf{85.1} & \textbf{85.4} \\
		\oraclerow \cellcolor{white}\multirow{-7}{*}{\rotatebox[origin=c]{90}{\textit{MAE ViT-B/16}}} & \quad \textit{oracle selection} & \textit{63.8} & \textit{63.5} & \textit{74.2} & \textit{73.1} & \textit{89.8} & \textit{90.4} & \textit{88.3} & \textit{88.6} & \textit{79.0} & \textit{78.9} & \textit{76.5} & \textit{76.1} & \textit{82.5} & \textit{82.7} & \textit{93.4} & \textit{93.8} & \textit{89.5} & \textit{90.1} & \textit{85.5} & \textit{85.7} \\
		\bottomrule
	\end{tabular}
    \caption{\textbf{Selection improves classifiers across generators, backbones and datasets.} Test top-1 (\%), mean over three training seeds; 1.5/2.1: Stable Diffusion version. Each classifier trains on the $K$ real shots and $N=100$ synthetic images per class, chosen by random selection from the generator's pool (baselines: the first 100 by file name, a random sample since every image is generated independently, \cref{sec:suppl-impl}) or selected by \ours from $M=500$ with Qwen2.5-VL-7B. \textit{Oracle selection} uses a judge fine-tuned on full real data, showing what is lost with only $K$ shots. \textbf{Bold}/\underline{underline}: best/second best per backbone and column, excluding italic rows.}
	\label{tab:main}
\end{table*}

\subsection{Judging label correctness via a VLM} \label{subsec:vlm}

Our selection requires a label correctness score $p(\hat\rvx, y)$ (\cref{sec:selection}). The model that computes it must tell visually similar classes apart, yet stay reliable on synthetic images it is applied to. We build it on a VLM, which brings broad world knowledge and can learn from examples given in context, and adapt it to the few-shot fine-grained setting through in-context examples alone, without training.

\begin{figure}[t]
\centering
\newcommand{\pimg}[1]{\raisebox{-.5\height}{\includegraphics[height=1.0cm]{figs/prompt/#1}}}
\newcommand{\who}[1]{\textsf{\textbf{#1}}}
\newlength{\promptlabw}%
\begin{tcolorbox}[enhanced, colback=black!2, colframe=black!45, boxrule=0.5pt, arc=2pt,
  left=3pt, right=3pt, top=2pt, bottom=2pt, fontupper=\scriptsize]
\renewcommand{\arraystretch}{1.15}
\settowidth{\promptlabw}{\who{System}}
\begin{tabular}{@{}l@{\hspace{4pt}}c@{\hspace{5pt}}m{\dimexpr\linewidth-\promptlabw-1.0cm-9pt\relax}@{}}
\who{System} & & You are a helpful assistant. \\[2pt]
\who{User} & \pimg{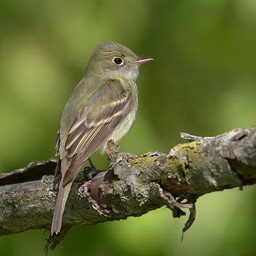} & $\rvz^{+}(\hat\rvx)$\newline What is the species of bird in this image? Answer with species only. \\
\who{VLM} & & Acadian Flycatcher \\[2pt]
\who{User} & \pimg{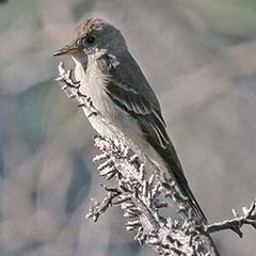} & $\rvz^{-}(\hat\rvx)$\newline What is the species of bird in this image? Answer with species only. \\
\who{VLM} & & Western Wood Pewee \\[2pt]
\who{User} & \pimg{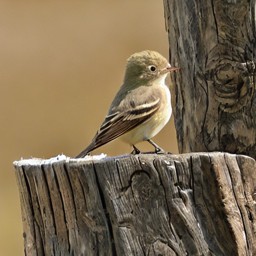} & $\hat\rvx$\newline What is the species of bird in this image? Answer with species only. \\
\who{VLM} & & \colorbox{cvprblue!15}{Acadian Flycatcher}\hfill $\to\ p(\hat\rvx, y) = 0.76$ \\
\end{tabular}
\end{tcolorbox}
\caption{\textbf{The VLM prompt for scoring a synthetic image.} An example from our pipeline, an image generated for the class $y=$ \emph{Acadian Flycatcher}, scored by Qwen2.5-VL-7B. The two in-context turns show the contrastive real shots $\rvz^{+}$ and $\rvz^{-}$, each answered with its true label. The length-normalized likelihood of the intended class name tokens is the score (\cref{eq:vlmscore}).}
\label{fig:prompt}
\end{figure}

\paragraph{Contrastive in-context examples.}
Without context, VLMs may know the class names, but they struggle to tell fine-grained classes apart~\cite{zhang2024why,lawrence2026freely}. We therefore show the VLM labeled real shots as in-context examples, in a simulated multi-turn conversation (\cref{fig:prompt}), in which the examples appear as earlier turns, interleaved with the query~\cite{alayrac2022flamingo}. The last turn asks a question $q$ about the class of a query image $\rvx$. Each earlier turn asks the same question about a real shot, and answers it with its true label. We use two such turns, a positive shot $\rvz^{+}$ and a negative shot $\rvz^{-}$, retrieved from the set $\mathcal{R}$ of all $CK$ real shots by their proximity to $\rvx$, as in RICES~\cite{yang2022empirical,awadalla2023openflamingo}. Proximity is measured in the embedding $\psi$ with the cosine distance $d$. When judging a synthetic image $\hat\rvx$, its intended class $y$ is known, and the two shots are
\begin{equation}
\begin{aligned}
\rvz^{+} &= \argmin_{\rvz \in \mathcal{R}_y} d\big(\psi(\hat\rvx), \psi(\rvz)\big), \\
\rvz^{-} &= \argmin_{\rvz \in \mathcal{R} \setminus \mathcal{R}_y} d\big(\psi(\hat\rvx), \psi(\rvz)\big),
\end{aligned}
\label{eq:context}
\end{equation}
where $\mathcal{R}_y \subset \mathcal{R}$ denotes the $K$ shots of class $y$. The positive shot is the real image of $y$ closest to $\hat\rvx$, and the negative shot is the closest real image of any other class, \ie of the class that $\hat\rvx$ is closest to among the real shots. Seeing both, the VLM judges whether $\hat\rvx$ shows the cues that separate its intended class from that class.

\paragraph{Label correctness score.}
We read the score off the VLM without decoding. The name of the intended class is split into $L$ tokens $(t_1, \dots, t_L)$ which are appended as the answer to the question about $\hat\rvx$, and a single forward pass gives the probability of each of its tokens. The score is then the geometric mean of these probabilities,

\begin{equation}
p(\hat\rvx, y) = \Big( \prod_{l=1}^{L} \text{VLM}\big(t_l \mid \hat\rvx, \rvz^{+}, \rvz^{-}, q, t_{<l}\big) \Big)^{1/L},
\label{eq:vlmscore}
\end{equation}
where $t_{<l}$ denotes the tokens preceding $t_l$. This per-token average makes the score independent of the length of the class name. Since only the intended class name is scored, a single forward pass per image suffices, regardless of the number of classes. The score can be computed with either a VLM fine-tuned on the $K$ shots or an off-the-shelf one. We use the latter. Additional details are in \cref{sec:suppl-method,sec:suppl-abl}.

\paragraph{Why select rather than relabel?} An image that resembles another class could instead be relabeled as that class~\cite{li2023synthetic,wang2024enhance}. Relabeling, however, requires comparing every class against every other, \ie a strong classifier, which is precisely the model we aim to train. Our approach sidesteps this, as the score is only compared between images of the same intended class (\cref{sec:selection}), and needs to be neither calibrated across classes nor correct about which other class an image shows.

\section{Experiments} \label{sec:experiments}

\paragraph{Setup.}
We build on two few-shot generation methods, DataDream~\citep{kim2024datadream} and BOB~\citep{yang2026beyond}, and use their generators, fine-tuning code and downstream training recipes as released by BOB~\cite{yang2026beyond}. Both generators are built on Stable Diffusion v1.5 and v2.1, fine-tuned with LoRA~\cite{hu2022lora} on the $K$ real images per class, and sampled with 50 steps and a classifier-free guidance scale of 2. We evaluate on four fine-grained classification benchmarks: FGVC-Aircraft with 100 aircraft variants~\citep{maji2013fine}, CUB-200 with 200 bird species~\citep{wah2011caltech}, Stanford Cars with 196 car models~\citep{krause20133d} and Oxford-IIIT Pet with 37 cat and dog breeds~\citep{parkhi2012cats}, using the few-shot, validation and test splits released with BOB~\citep{yang2026beyond}.

\paragraph{Overview of our experiments.}
For each dataset, we generate $M=500$ images per class and select $N$ of them for training, using an off-the-shelf Qwen2.5-VL-7B as the judge, with two contrastive in-context examples, and $w = 4$ in \cref{eq:objective}. Unless stated otherwise, $N=100$, following the protocol of BOB~\cite{yang2026beyond}. We apply our selection to train standard classifiers with $K\in\{5,10\}$ real shots in \cref{subsec:exp-few-shot-results}, and VLM classifiers with $K\in\{1,2,5,10\}$ in \cref{subsec:exp-vlm-as-a-classifier}. \Cref{subsec:exp-volume} varies $N$ up to the whole pool, and \cref{subsec:exp-ablations} ablates our design choices. \Cref{sec:suppl-impl} details the recipes of the generators, the classifiers and the VLMs.

\paragraph{Oracle selector.}
Judging label correctness poses a circular problem: improving classifiers requires better data, but selecting better data requires better classifiers. To measure how much a stronger judge would help, we also select with an oracle judge, a VLM fine-tuned with LoRA on the full training and validation splits of each dataset. Since it violates the few-shot assumption and has seen the validation split used for model selection, we report it only as a reference for what a stronger judge could reach, and thus for what is lost by having only $K$ shots.

\begin{table*}[t]
	\centering
	\footnotesize
	\setlength{\tabcolsep}{2.4pt}
	\begin{tabular}{@{}clccccc@{\hspace{6pt}}ccccc@{\hspace{6pt}}ccccc@{}}
		\toprule
		& & \multicolumn{5}{c}{Qwen2.5-VL-7B~\citep{bai2025qwen25vl}} & \multicolumn{5}{c}{Gemma~3 12B~\citep{gemma2025gemma3}} & \multicolumn{5}{c}{Ministral~3 8B~\citep{liu2026ministral3}} \\
		\cmidrule(lr){3-7} \cmidrule(lr){8-12} \cmidrule(l){13-17}
		$K$ & Training data & Aircraft & CUB & Cars & Pets & Mean & Aircraft & CUB & Cars & Pets & Mean & Aircraft & CUB & Cars & Pets & Mean \\
		\midrule
		0 & \textit{none (zero-shot)} & \textit{60.07} & \textit{37.16} & \textit{69.51} & \textit{75.88} & \textit{60.66} & \textit{33.30} & \textit{17.79} & \textit{55.11} & \textit{72.74} & \textit{44.74} & \textit{28.50} & \textit{19.18} & \textit{51.50} & \textit{62.12} & \textit{40.33} \\
		\midrule
		\multirow{4}{*}{1} & \textit{none, in-context examples} & \textit{61.24} & \textit{59.86} & \textit{76.87} & \textit{84.44} & \textit{70.60} & \textit{43.44} & \textit{39.80} & \textit{72.68} & \textit{76.64} & \textit{58.14} & \textit{31.62} & \textit{34.81} & \textit{56.82} & \textit{62.06} & \textit{46.33} \\
		\palerulefrom{2-17}
		 & $K$ real shots & \textbf{66.01} & 39.70 & 81.66 & 84.57 & 67.98 & 48.27 & 17.35 & 76.81 & 70.40 & 53.21 & \textbf{49.83} & 11.53 & 64.16 & 56.91 & 45.61 \\
		 & $K$ real shots $+$ BOB & 52.48 & 72.45 & 89.86 & 90.68 & 76.37 & 46.14 & 61.30 & 90.70 & 89.32 & 71.87 & 43.47 & 59.80 & 87.79 & 86.24 & 69.33 \\
		 & $K$ real shots $+$ BOB $+$ \ours & 65.41 & \textbf{77.08} & \textbf{90.56} & \textbf{91.39} & \textbf{81.11} & \textbf{53.83} & \textbf{66.47} & \textbf{91.34} & \textbf{91.91} & \textbf{75.89} & 49.74 & \textbf{64.12} & \textbf{88.51} & \textbf{87.95} & \textbf{72.58} \\
		\midrule
		\multirow{4}{*}{2} & \textit{none, in-context examples} & \textit{62.11} & \textit{63.26} & \textit{78.05} & \textit{85.53} & \textit{72.24} & \textit{44.31} & \textit{44.68} & \textit{73.24} & \textit{77.05} & \textit{59.82} & \textit{32.64} & \textit{36.85} & \textit{57.82} & \textit{62.61} & \textit{47.48} \\
		\palerulefrom{2-17}
		 & $K$ real shots & 67.84 & 77.51 & 84.85 & 91.82 & 80.51 & 55.03 & 72.01 & 81.91 & 90.98 & 74.98 & 53.44 & 71.87 & 74.05 & 87.03 & 71.60 \\
		 & $K$ real shots $+$ BOB & 61.33 & 79.70 & 91.78 & \textbf{93.16} & 81.49 & 57.16 & 74.54 & \textbf{92.90} & 93.46 & 79.52 & 52.30 & 70.85 & 91.05 & 90.98 & 76.30 \\
		 & $K$ real shots $+$ BOB $+$ \ours & \textbf{68.86} & \textbf{82.76} & \textbf{91.90} & \textbf{93.16} & \textbf{84.17} & \textbf{62.29} & \textbf{76.03} & 92.34 & \textbf{93.81} & \textbf{81.12} & \textbf{57.73} & \textbf{73.80} & \textbf{91.16} & \textbf{91.22} & \textbf{78.48} \\
		\midrule
		\multirow{4}{*}{5} & \textit{none, in-context examples} & \textit{62.80} & \textit{67.17} & \textit{79.85} & \textit{86.97} & \textit{74.20} & \textit{46.86} & \textit{47.98} & \textit{75.45} & \textit{78.33} & \textit{62.16} & \textit{32.97} & \textit{39.99} & \textit{60.64} & \textit{63.64} & \textit{49.31} \\
		\palerulefrom{2-17}
		 & $K$ real shots & 72.82 & 84.47 & 87.92 & 93.38 & 84.65 & 61.60 & 80.43 & 87.38 & 93.00 & 80.60 & 63.07 & 78.82 & 82.73 & 91.39 & 79.00 \\
		 & $K$ real shots $+$ BOB & 75.07 & 86.61 & \textbf{93.47} & 93.21 & 87.09 & 69.04 & \textbf{81.96} & \textbf{94.29} & 92.89 & 84.55 & 73.27 & 81.20 & \textbf{93.05} & 92.50 & 85.01 \\
		 & $K$ real shots $+$ BOB $+$ \ours & \textbf{76.93} & \textbf{86.76} & 93.17 & \textbf{93.95} & \textbf{87.70} & \textbf{72.55} & 78.32 & 94.09 & \textbf{94.49} & \textbf{84.86} & \textbf{74.20} & \textbf{82.10} & 92.91 & \textbf{93.02} & \textbf{85.56} \\
		\midrule
		\multirow{4}{*}{10} & \textit{none, in-context examples} & \textit{63.40} & \textit{68.10} & \textit{80.71} & \textit{88.42} & \textit{75.16} & \textit{47.94} & \textit{50.69} & \textit{76.97} & \textit{79.23} & \textit{63.71} & \textit{33.72} & \textit{40.96} & \textit{62.60} & \textit{63.75} & \textit{50.26} \\
		\palerulefrom{2-17}
		 & $K$ real shots & 74.23 & 86.38 & 90.32 & 94.25 & 86.30 & 65.89 & 82.81 & 89.98 & 93.81 & 83.12 & 70.09 & 81.07 & 87.84 & 90.16 & 82.29 \\
		 & $K$ real shots $+$ BOB & 78.64 & 88.49 & \textbf{94.28} & 94.11 & 88.88 & 77.74 & \textbf{85.93} & \textbf{95.08} & 94.39 & 88.29 & 79.81 & \textbf{84.62} & 94.07 & 93.05 & 87.89 \\
		 & $K$ real shots $+$ BOB $+$ \ours & \textbf{78.97} & \textbf{89.01} & 93.94 & \textbf{94.60} & \textbf{89.13} & \textbf{78.13} & 85.71 & 94.83 & \textbf{94.77} & \textbf{88.36} & \textbf{80.41} & 84.09 & \textbf{94.30} & \textbf{93.57} & \textbf{88.09} \\
		\bottomrule
	\end{tabular}
    \caption{\textbf{Selection improves VLM classifiers.} Test top-1 (\%) of three VLMs with $K$ real shots per class. \textit{Italic}: untrained, zero-shot or with two label-blind in-context examples. Others: fine-tuned on the $K$ shots, alone or with $N=100$ BOB images per class, random or selected by \ours. \textbf{Bold}: best fine-tuned row per VLM, $K$ and column. \Cref{sec:suppl-results} adds two more VLMs.}
	\label{tab:vlm-cls}
\end{table*}

\subsection{Classification with Standard Classifiers} \label{subsec:exp-few-shot-results}

We replace the $N=100$ synthetic images per class that each baseline takes by random selection with the $N$ images selected by \ours. Following BOB~\citep{yang2026beyond}, we train three backbones, an ImageNet-pretrained ResNet-50, CLIP ViT-B/16 and MAE ViT-B/16, on these images together with the $K\in\{5,10\}$ real shots, using the same recipe for all whether the synthetic images are random or selected (\cref{sec:suppl-impl}). Accuracy is averaged over three seeds.

\Cref{tab:main} shows that our selection improves the mean accuracy for every generator, backbone, number of shots and Stable Diffusion version. The gain is larger with 5 shots than with 10 (1.2 vs.\ 0.8 points on average). Oracle selection is less than 1 point above our method on the means. \Cref{sec:suppl-results} gives the standard deviations and applies our selection to a third generator, Diff-II~\citep{wang2025inversion}.

\subsection{Classification with VLMs} \label{subsec:exp-vlm-as-a-classifier}

Beyond judging synthetic images, VLMs can also serve as the classifier itself. We evaluate three VLMs as classifiers, Qwen2.5-VL-7B~\citep{bai2025qwen25vl}, Gemma~3 12B~\citep{gemma2025gemma3} and Ministral~3 8B~\citep{liu2026ministral3}, and keep Qwen2.5-VL-7B as the judge for selection. The three differ in their vision and language towers and in their pretraining. Two additional VLMs, InternVL3-8B~\citep{zhu2025internvl3} and Idefics3-8B~\citep{laurencon2024building}, are evaluated in \cref{sec:suppl-results}.

To classify a real test image, the VLM is given the prompt of \cref{subsec:vlm} with label-blind in-context examples, the DINOv2-nearest shots of two different classes, so that the correct class may be missing from the context, and its answer is decoded, constrained to the class names~\cite{lawrence2026freely}.

Each VLM is evaluated untrained, zero-shot and with the in-context examples, and fine-tuned on the $K$ shots, alone or with $N=100$ random or selected synthetic images per class (\cref{sec:suppl-impl}). Beyond the 5 and 10 of the standard protocol~\cite{yang2026beyond}, we also evaluate 1 and 2 shots, since selection helps more as real data becomes scarcer (\cref{subsec:exp-volume}).

\Cref{tab:vlm-cls} shows that in-context examples alone improve the untrained VLMs, \eg Qwen2.5-VL-7B from 60.7\% to 72.2\% with 2 shots. With a single shot, fine-tuning on the real shot does not even reach this, and only synthetic data makes the VLMs strong classifiers. From 2 shots on, fine-tuning surpasses in-context examples, and synthetic data improves it further. Our selection adds to the mean gain of synthetic data in every setting, most where real data is scarcest. For Qwen2.5-VL-7B it adds 4.7, 2.7, 0.6 and 0.2 points with 1, 2, 5 and 10 shots, and with a single shot it adds 4.0 for Gemma~3 12B and 3.3 for Ministral~3 8B. Since Qwen2.5-VL-7B selects the data for all three, the gains of the other two show that this is not the judge agreeing with itself. With random selection, synthetic data can even hurt. On Aircraft with 1 or 2 shots, unselected images fall below the real shots alone in five cases, and our selection recovers nearly all of the loss in each.

\subsection{Selection across synthetic volume} \label{subsec:exp-volume}
\begin{figure}[t]
	\centering
	\input{figs/fig_curation_col}
	\caption{\textbf{Selection across synthetic volume.} Test top-1 accuracy (\%) of ResNet-50
	against the number $N$ of synthetic images per class added to the $K = 2$, 5 or 10 real
	shots (rows), with BOB's 500-image pools. Each curve takes $N$ images from the same pool, either by random selection, the $N$ chosen by \ours, or the $N$ chosen with the oracle score of a VLM fine-tuned on the full real data (oracle selection). The dotted line shows the accuracy with the full pool ($N = 500$). Mean over 3 seeds,
	with the STDs shaded.}
	\label{fig:curation}
\end{figure}

\Cref{fig:curation} extends the comparison of \cref{tab:main} to $N \in \{100, 200, 300, 400, 500\}$ synthetic images per class, up to the whole pool, for ResNet-50 with 2, 5 and 10 real shots and BOB's pools. First, more synthetic data is not always better. With our selection, a subset of $N < 500$ images outperforms the whole pool in 7 of the 12 settings (9 with oracle selection, and only 2 with random selection), \eg on Aircraft with 2 shots at $N = 400$, on CUB with 5 shots at $N = 400$ and on Pets with 10 shots at $N = 200$. Second, selection mitigates the drop in accuracy as the volume decreases, a useful property when the training budget is limited. \Cref{sec:suppl-abl} further shows that accuracy improves steadily with the pool size $M$, as more candidates become available for selection.

\subsection{Ablations} \label{subsec:exp-ablations}

The ablations use BOB with Stable Diffusion 1.5 and a ResNet-50 trained on 5 real shots and 100 synthetic images per class selected from $M=500$ (\cref{subsec:exp-few-shot-results}). \Cref{sec:suppl-abl} adds further ablations on our design choices, including one of the objective, which shows that both terms of \cref{eq:objective} are needed, as keeping only one of them lowers accuracy. \Cref{sec:suppl-results} gives the standard deviations.

\paragraph{Different scorers.}
We compare two ways of using a judge (\cref{tab:abl-scorer}, details in \cref{sec:suppl-abl}). \emph{Random selection} recovers BOB~\cite{yang2026beyond}. \emph{Hard filters} accept images and then take 100 of them at random. The $K$-shot classifier, a ResNet-50 trained on the $K$ shots as in ALIA~\cite{dunlap2023diversify} and SaSPA~\cite{michaeli2024advancing}, and CLIP ViT-B/16 zero-shot, as in \citet{he2023synthetic} and DISEF~\cite{dacosta2023diversified}, accept an image if their top-1 class is the intended one, and fill a class with fewer than 100 accepted images with the rejected ones of highest confidence. With our score, which is not normalized across classes, we accept the top 20\% of each class.  \emph{Soft filters} use the judge's confidence in the intended class as $p$ in our objective, each judge with its own $w$. We also test a DINOv2 margin between the two real shots of our prompt, which checks whether the VLM merely copies the nearer in-context label, Gemma~3 12B as the judge, and both VLMs without in-context examples. Every hard filter falls below our selection, gaining at most 0.4 points over random selection. As soft filters, the $K$-shot classifier and the DINOv2 margin fall below random selection, so the VLM's judgment is not reducible to nearest-shot matching. Without in-context examples, Qwen2.5-VL-7B already beats CLIP and the $K$-shot classifier. The examples add 0.4 points for both VLMs, and Gemma~3 12B as the judge is 1.0 point below Qwen2.5-VL-7B.

\begin{table}[t]
	\centering
	\footnotesize
	\setlength{\tabcolsep}{3pt}
\begin{tabular}{@{}lccccc@{}}
        \toprule
        Selection & Aircraft & CUB & Cars & Pets & Mean \\
        \midrule
        random selection & 59.32 & 70.25 & 89.04 & 87.44 & 76.51 \\
        \midrule
        \multicolumn{6}{@{}l}{\textit{Hard filters: accept, then random}} \\
        $K$-shot classifier & 54.33 & 68.92 & 83.83 & 87.51 & 73.65 \\
        VLM judge: CLIP zero-shot & 59.47 & 71.32 & 88.88 & 88.00 & 76.92 \\
        VLM judge: Qwen, top 20\% & 60.30 & 71.90 & 87.92 & 87.55 & 76.92 \\
        \midrule
        \multicolumn{6}{@{}l}{\textit{Soft filters: score in our objective}} \\
        $K$-shot classifier & 53.69 & 66.60 & 82.95 & 86.62 & 72.47 \\
        DINOv2 margin & 55.20 & 71.99 & 83.24 & 87.67 & 74.52 \\
        VLM judge: CLIP zero-shot & 59.62 & 72.02 & 88.95 & 88.78 & 77.34 \\
        VLM judge: Gemma, no in-context & 59.40 & 70.40 & 89.27 & 87.31 & 76.60 \\
        VLM judge: Gemma~3 12B & 60.85 & 71.35 & 88.76 & 87.23 & 77.05 \\
        VLM judge: Qwen, no in-context & 60.55 & 72.29 & 89.51 & 88.07 & 77.61 \\
        VLM judge: Qwen (\ours) & \textbf{60.88} & \textbf{72.51} & \textbf{89.99} & \textbf{88.80} & \textbf{78.05} \\
        \bottomrule
    \end{tabular}
	\caption{\textbf{The VLM judge performs best as the label correctness scorer.} Judges are used as hard filters, keeping 100 of the images they accept at random, topped up with the most confident rejected ones where fewer are accepted, or as soft filters, with their score in our objective. Test top-1 (\%) of ResNet-50 with $K=5$ real shots and 100 synthetic images per class from BOB's 500-image pool, mean over three seeds. Qwen denotes Qwen2.5-VL-7B.}
	\label{tab:abl-scorer}
\end{table}

\section{Conclusion} \label{sec:conclusion}

Synthetic training data from state-of-the-art few-shot generators often does not depict the class it was generated for, especially on fine-grained benchmarks. We showed that much of this can be fixed after generation, without access to the generator, by selecting the training images from a larger pool. Our selection scores each image with an off-the-shelf VLM conditioned on contrasting real shots, and greedily maximizes a joint objective of label correctness and diversity, both of which are needed. On four fine-grained benchmarks, it improves the mean accuracy of three backbones in every setting under the same training budget, and it also improves VLM classifiers. The gain grows as real data becomes scarcer, up to 4.7 points with a single shot, and a selected subset often outperforms the whole pool.

\paragraph{Limitations and future work.} First, both our judge and the generator are bounded by their fine-grained knowledge, which may be scarce in niche domains such as industrial defect detection or medical imaging. Foundation models adapted to the target domain, and the visual reasoning of stronger VLMs, could extend our selection to such domains. Second, our judge scores discrete class labels. In regression, a generated image instead misses its target by a continuous amount, and adapting the judge to continuous targets is a natural extension.

\section*{LLM Usage Statement}

We used Claude (Anthropic) in this work. It drafted and edited text, generated figures, and wrote and ran code for the implementation, the data preparation and the experiments. It also gave feedback on drafts of the manuscript. All research ideas, the experimental design, the analyses and the conclusions are the authors’ own, and we reviewed and verified all text, code and results.

{
    \small
    \bibliographystyle{ieeenat_fullname}
    \bibliography{references}
}

\ifsuppl  \fi
\fi

\end{document}